\documentclass[11pt,a4paper]{article}
\PassOptionsToPackage{table}{xcolor}
\usepackage[left=46pt,right=46pt,top=70pt,bottom=58pt]{geometry}
\usepackage[T1]{fontenc}
\usepackage[utf8]{inputenc}
\usepackage{mathpazo}
\usepackage{natbib}
\usepackage{amsmath,amssymb,amsfonts,amsthm,mathtools}
\usepackage{booktabs,makecell,multirow,array,graphicx,caption,subcaption,wrapfig,placeins}
\usepackage{enumitem}
\usepackage[normalem]{ulem}
\usepackage{tcolorbox}
\tcbuselibrary{skins,breakable}
\usepackage[framemethod=tikz]{mdframed}
\usepackage{nicefrac,microtype,float,titletoc,titlesec}
\usepackage{needspace}
\usepackage{algpseudocode}
\usepackage{xparse}
\usepackage{xspace}
\usepackage{hyperref,url}
\usepackage[capitalize,nameinlink]{cleveref}

\newcolumntype{C}[1]{>{\centering\arraybackslash}m{#1}}
\newcolumntype{L}[1]{>{\raggedright\arraybackslash}m{#1}}

\floatstyle{ruled}
\newfloat{algorithm}{tbp}{loa}
\floatname{algorithm}{Alg.}

\newcommand{\E}{\mathbb{E}}
\newcommand{\Prob}{\mathbb{P}}

\DeclareMathOperator*{\argmax}{arg\,max}

\definecolor{NRCBrown}{RGB}{112,83,39}
\definecolor{NRCCream}{RGB}{250,246,236}
\definecolor{NRCText}{RGB}{41,37,31}
\color{NRCText}
\hypersetup{colorlinks=true,linkcolor=NRCBrown,citecolor=NRCBrown,urlcolor=NRCBrown,linktoc=all}
\titleformat{\section}{\color{NRCBrown}\normalfont\Large\bfseries}{}{0pt}{}
\titleformat{\subsection}{\color{NRCBrown}\normalfont\large\bfseries}{}{0pt}{}
\titleformat{\subsubsection}{\color{NRCBrown}\normalfont\normalsize\bfseries}{}{0pt}{}
\titlespacing*{\section}{0pt}{17pt plus 3pt minus 2pt}{5pt}
\titlespacing*{\subsection}{0pt}{12pt plus 2pt minus 1pt}{4pt}
\titlespacing*{\subsubsection}{0pt}{9pt plus 2pt minus 1pt}{3pt}

\renewenvironment{abstract}{%
  \begin{tcolorbox}[enhanced,breakable,colback=NRCCream,colframe=NRCCream,
    boxrule=0pt,arc=6pt,left=13pt,right=13pt,top=8pt,bottom=10pt,
    before skip=11pt,after skip=15pt]
  \begin{center}\color{NRCBrown}\large\bfseries Abstract\end{center}\smallskip
}{\end{tcolorbox}}

\newcommand{\NRCemail}[1]{\href{mailto:#1}{\textcolor{NRCBrown}{#1}}}
\newcommand{\NRCaffiliations}{%
  \begin{tcolorbox}[enhanced,colback=white,colframe=NRCBrown!65,
    boxrule=.45pt,arc=5pt,left=9pt,right=9pt,top=7pt,bottom=7pt,
    before skip=9pt,after skip=2pt]
  \small
  \setlength{\parskip}{2pt}
  \textsuperscript{1} School of Computer Science and Technology, University of Chinese Academy of Sciences.\par
  \textsuperscript{2} Alibaba Group.\par
  \textsuperscript{3} State Key Laboratory of AI Safety, Institute of Computing Technology, Chinese Academy of Sciences.\par
  \textsuperscript{4} Beijing Academy of Artificial Intelligence.\par
  \smallskip
  \textit{*Corresponding authors:} \NRCemail{yangzhiyong21@ucas.ac.cn};
  \NRCemail{qmhuang@ucas.ac.cn}.\quad
  \textit{\textsuperscript{\textdagger}Project leader.}\par
  \textit{Code:} \url{https://github.com/Alibaba-VELLDEPTH/CurveK}
  \end{tcolorbox}%
}

\makeatletter
\renewcommand{\maketitle}{%
  \begingroup
  \noindent{\color{NRCBrown}\LARGE\bfseries \@title\par}
  \vspace{7pt}
  \noindent{\normalsize\@author\par}
  \NRCaffiliations
  \endgroup
}
\makeatother
\AtBeginDocument{%
  \setlength{\abovedisplayskip}{7pt plus 2pt minus 3pt}%
  \setlength{\belowdisplayskip}{7pt plus 2pt minus 3pt}%
  \setlength{\abovedisplayshortskip}{2pt plus 1pt}%
  \setlength{\belowdisplayshortskip}{4pt plus 1pt minus 2pt}%
  \setlength{\jot}{3pt}%
}

\theoremstyle{plain}

\theoremstyle{definition}

\theoremstyle{remark}

\definecolor{TheoremBack}{RGB}{235,244,250}
\definecolor{TheoremFrame}{RGB}{142,181,207}
\newmdenv[backgroundcolor=TheoremBack,linecolor=TheoremFrame,
  linewidth=2.2pt,topline=false,rightline=false,bottomline=false,
  innerleftmargin=6pt,innerrightmargin=5pt,
  innertopmargin=5pt,innerbottommargin=5pt,
  skipabove=6pt,skipbelow=6pt]{propositionbox}

\definecolor{RemarkBack}{RGB}{247,247,247}
\definecolor{RemarkFrame}{RGB}{178,178,178}
\definecolor{RemarkText}{RGB}{92,92,92}
\newmdenv[backgroundcolor=RemarkBack,linecolor=RemarkFrame,
  fontcolor=RemarkText,linewidth=2.2pt,
  topline=false,rightline=false,bottomline=false,
  innerleftmargin=6pt,innerrightmargin=5pt,
  innertopmargin=5pt,innerbottommargin=5pt,
  skipabove=6pt,skipbelow=6pt]{remarkbox}

\NewDocumentEnvironment{SoftThm}{m}{%
  \refstepcounter{theorem}%
  \begin{propositionbox}\itshape
  \textbf{\upshape Theorem~\thetheorem\ #1.}\quad
}{%
  \end{propositionbox}%
}

\NewDocumentEnvironment{SoftLemma}{m}{%
  \refstepcounter{lemma}%
  \begin{propositionbox}\itshape
  \textbf{\upshape Lemma~\thelemma\ #1.}\quad
}{%
  \end{propositionbox}%
}

\NewDocumentEnvironment{SoftProp}{m}{%
  \refstepcounter{proposition}%
  \begin{propositionbox}\itshape
  \textbf{\upshape Proposition~\theproposition\ #1.}\quad
}{%
  \end{propositionbox}%
}

\NewDocumentEnvironment{SoftCor}{m}{%
  \refstepcounter{corollary}%
  \begin{propositionbox}\itshape
  \textbf{\upshape Corollary~\thecorollary\ #1.}\quad
}{%
  \end{propositionbox}%
}

\NewDocumentEnvironment{SoftDef}{m}{%
  \refstepcounter{definition}%
  \begin{propositionbox}\itshape
  \textbf{\upshape Definition~\thedefinition\ #1.}\quad
}{%
  \end{propositionbox}%
}

\NewDocumentEnvironment{ObservationBox}{m}{%
  \refstepcounter{observation}%
  \begin{remarkbox}\itshape
  \textbf{\upshape Observation~\theobservation\ #1.}\quad
}{%
  \end{remarkbox}%
}

\newenvironment{qbox}{%
  \begin{tcolorbox}[enhanced,colback=NRCCream,colframe=NRCBrown!55,
    boxrule=.45pt,arc=4pt,width=0.95\linewidth,center,
    left=10pt,right=10pt,top=6pt,bottom=6pt,
    before skip=7pt,after skip=7pt]%
}{\end{tcolorbox}}

\definecolor{CurveKBlue}{RGB}{112,83,39}
\definecolor{app_blue}{RGB}{112,83,39}
\definecolor{CurveKLightBlue}{RGB}{250,246,236}
\definecolor{CurveKLightGray}{HTML}{F4F5F7}
\definecolor{PamiBlueA}{rgb}{.969,.980,.992}
\definecolor{PamiBlueB}{rgb}{.918,.949,.980}
\definecolor{PamiBlueC}{rgb}{.824,.894,.957}
\definecolor{PamiBlueD}{rgb}{.741,.843,.933}
\definecolor{PamiPeachA}{rgb}{1,.976,.961}
\definecolor{PamiPeachB}{rgb}{.996,.941,.906}
\definecolor{PamiPeachC}{rgb}{.988,.890,.827}
\definecolor{PamiPeachD}{rgb}{.973,.796,.678}
\definecolor{PamiSlateA}{HTML}{F3F5F8}
\definecolor{PamiSlateB}{HTML}{E2E8F0}
\definecolor{PamiSlateC}{HTML}{CBD5E1}
\definecolor{PamiVioletA}{HTML}{F4F0F8}
\definecolor{PamiVioletB}{HTML}{E8DFF0}
\definecolor{PamiVioletC}{HTML}{D7C7E2}
\definecolor{GainText}{HTML}{2F5F9E}
\definecolor{LossText}{HTML}{9B5A52}
\colorlet{StaticBestCell}{PamiBlueB}
\colorlet{BestCell}{StaticBestCell}
\colorlet{OursCellLight}{PamiBlueA}
\colorlet{OursCellMid}{PamiBlueC}
\colorlet{OursCell}{PamiBlueD}
\colorlet{CurvekGainA}{PamiBlueA}
\colorlet{CurvekGainB}{PamiBlueB}
\colorlet{CurvekGainC}{PamiBlueC}
\colorlet{CurvekGainD}{PamiBlueD}
\colorlet{DynamicCellA}{PamiPeachA}
\colorlet{DynamicCellB}{PamiPeachB}
\colorlet{DynamicCellC}{PamiPeachC}
\colorlet{DynamicCellD}{PamiPeachD}
\colorlet{DynBest}{PamiBlueB}
\definecolor{SDGray}{gray}{0.4}
\newcommand{\sd}[1]{\textcolor{SDGray}{\ensuremath{_{\pm#1}}}}
\colorlet{DynWeak}{PamiPeachA}
\colorlet{DiagCellA}{PamiVioletA}
\colorlet{DiagCellB}{PamiVioletB}
\colorlet{DiagCellC}{PamiVioletC}
\colorlet{OverheadCell}{PamiSlateB}

\crefname{equation}{Eq.}{Eqs.}
\Crefname{equation}{Eq.}{Eqs.}
\crefname{section}{Sec.}{Secs.}
\Crefname{section}{Sec.}{Secs.}
\crefname{subsection}{Sec.}{Secs.}
\Crefname{subsection}{Sec.}{Secs.}
\crefname{subsubsection}{Sec.}{Secs.}
\Crefname{subsubsection}{Sec.}{Secs.}
\crefname{appendix}{App.}{Apps.}
\Crefname{appendix}{App.}{Apps.}
\crefname{subappendix}{App.}{Apps.}
\Crefname{subappendix}{App.}{Apps.}
\crefname{subsubappendix}{App.}{Apps.}
\Crefname{subsubappendix}{App.}{Apps.}
\crefname{table}{Tab.}{Tabs.}
\Crefname{table}{Tab.}{Tabs.}
\crefname{figure}{Fig.}{Figs.}
\Crefname{figure}{Fig.}{Figs.}
\crefname{proposition}{Prop.}{Props.}
\Crefname{proposition}{Prop.}{Props.}
\crefname{theorem}{Thm.}{Thms.}
\Crefname{theorem}{Thm.}{Thms.}
\crefname{corollary}{Cor.}{Cors.}
\Crefname{corollary}{Cor.}{Cors.}
\crefname{lemma}{Lem.}{Lems.}
\Crefname{lemma}{Lem.}{Lems.}
\crefname{definition}{Def.}{Defs.}
\Crefname{definition}{Def.}{Defs.}
\crefname{assumption}{Assumption}{Assumptions}
\Crefname{assumption}{Assumption}{Assumptions}
\crefname{observation}{Observation}{Observations}
\Crefname{observation}{Observation}{Observations}
\crefname{remark}{Remark}{Remarks}
\Crefname{remark}{Remark}{Remarks}
\crefname{algorithm}{Alg.}{Algs.}
\Crefname{algorithm}{Alg.}{Algs.}

\DeclareRobustCommand{\CurveKMark}{CurveK}
\newcommand{\CurveKName}{CurveK\xspace}

\graphicspath{{figures/}}

\title{CurveK: Throughput-Curve Estimation for\\Batched Speculative Decoding}
\author{Guanghui Wang\textsuperscript{1}\quad Ting Ma\textsuperscript{2}\quad Zhiyong Yang\textsuperscript{1,*}\quad Zitai Wang\textsuperscript{3}\quad Meizhen Liu\textsuperscript{2}\quad Jinfeng Li\textsuperscript{2}\\
  Longtao Huang\textsuperscript{2}\quad Hui Xue\textsuperscript{2}\quad Haiwen Hong\textsuperscript{2,\textdagger}\quad Qianqian Xu\textsuperscript{3,4}\quad Qingming Huang\textsuperscript{1,3,*}}
\hypersetup{
  pdftitle={CurveK: Throughput-Curve Estimation for Batched Speculative Decoding},
  pdfauthor={Guanghui Wang, Ting Ma, Zhiyong Yang, Zitai Wang, Meizhen Liu, Jinfeng Li, Longtao Huang, Hui Xue, Haiwen Hong, Qianqian Xu, Qingming Huang}
}

\begin{document}
\maketitle

\begin{abstract}
Speculative decoding accelerates large language model inference by drafting multiple tokens and verifying them simultaneously, but its efficiency critically depends on selecting an appropriate draft length \(k\). This choice is particularly challenging in batched serving environments, where diverse requests share a common draft length but exhibit different acceptance patterns. Existing methods dynamically adjust \(k\) using arm-level rewards, draft-side statistics, or acceptance estimates. However, we theoretically show that these signals remain coarse: they do not directly represent how acceptance changes across draft positions in the current batch. This position-specific view defines a throughput curve over candidate draft lengths, whose maximum gives the draft length selected by our objective. Motivated by this insight, we formulate dynamic draft-length selection as estimating the batch throughput curve and choosing its peak. We propose CurveK, a lightweight and easy-to-implement method that estimates this curve from accepted-token depths \textit{already returned by the verifier}. Importantly, CurveK requires neither additional training nor changes to the verification process. Experiments with 8B and 70B models in vLLM show throughput improvements over baselines across diverse workloads, including mixed-workload settings. Ablation studies validate the design of CurveK, and further analysis shows that its curve estimates consistently select high-throughput draft lengths.
\end{abstract}

\section{Introduction}

Speculative decoding accelerates LLM inference by using a lightweight \emph{draft} model to generate \(k\) future tokens, and then using the stronger \emph{target} model to verify these tokens \emph{in parallel}, within a single forward pass \citep{leviathan2023fast,chen2023accelerating,xia2024unlocking,li2025eagle}. If the target accepts several draft tokens, the system emits them after one target pass instead of generating them one by one. The speedup therefore depends on choosing \(k\): if the draft is too short, the target cannot accept enough tokens during verification because too few were proposed, leaving parallel computation underutilized; if it is too long, draft computation is wasted when tokens are rejected.

\begin{figure}[!t]
  \centering
  \includegraphics[width=0.52\linewidth]{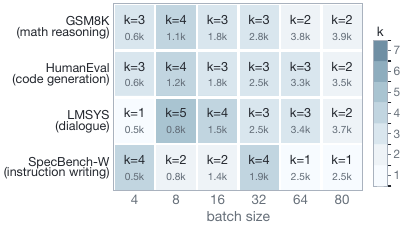}
  \caption{Best fixed draft length from measured end-to-end throughput evaluations across
serving settings (\textbf{details in \cref{app:full-throughput-tables}}).}
  \label{fig:batch-k-drift}
\end{figure}

This tradeoff is more crucial in practical batch-serving scenarios \citep{wu2025tetris, liu2025heterospec, cheng2026dspark, liu2026speculative}, where requests from different workloads, such as mathematical reasoning, code generation, open-ended dialogue, and instruction following, are processed together. These requests can exhibit distinct token-acceptance patterns, making a single fixed draft length inefficient as batch composition changes (see \cref{fig:batch-k-drift}). Effective speculative decoding therefore requires dynamically adapting the draft length to the changing composition of each batch.

Existing adaptive methods select the draft length \(k\) based on
arm-level rewards
\citep{hou2025banditspec,li2026nightjardynamicadaptivespeculative, sridhar2025tapout},
draft-side statistics
\citep{mamou2024dynamic,agrawal2024adaedl,zhang2025draft,huang2026adaspec},
or acceptance estimates
\citep{liu2024turbospec,liu2025drop,huang2025specdecpp}. While these signals facilitate online adjustment, choosing the best shared draft length as batch composition changes remains challenging. This raises a central question:
% This paper addresses a central question:

\begin{qbox}
    \centering\textit{What exactly should an online method estimate to choose the next draft length?}
\end{qbox}

\begin{figure}[!b]
\centering
\includegraphics[width=0.94\linewidth]{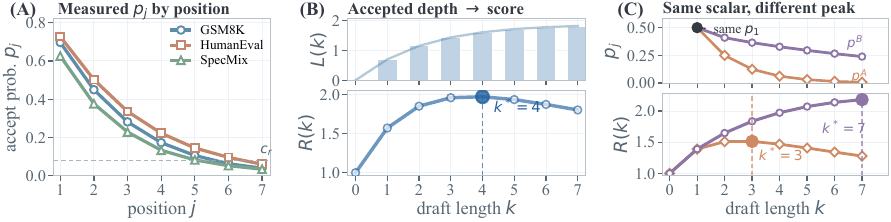}
  \caption{\textbf{Acceptance-probability sequences induce the throughput curve.}
  (A) Measured \(\smash{p_j}\), the probability that the first \(j\) draft tokens are all accepted, for three workloads.
  (B) Given a \(\smash{p_j}\) sequence, the accepted depth is \(\smash{L(k)=\sum_{j=1}^k p_j}\), and the throughput is \(\smash{R(k)=(1+L(k))/(1+k c_r)}\), where \(\smash{c_r}\) is the relative draft cost; the peak is \(\smash{k^*}\).
  (C) Example: two acceptance sequences share the same first-position acceptance \(\smash{p_1}\), but their later-position probabilities yield different throughput peaks.}
  \label{fig:curve-definition}
\end{figure}

Our key insight is that the per-position acceptance probability for the current batch is the critical quantity to estimate. Let \(\smash{p_j}\) denote the batch-average probability that a request accepts all of its first \(j\) draft tokens. The sequence \(\smash{p_1,\ldots,p_k}\) directly determines the expected number of accepted tokens at draft length \(k\). Combining this accepted-token benefit with the draft cost yields a throughput curve whose peak corresponds to the optimal draft length (\cref{fig:curve-definition}). In contrast, we show that scalar acceptance summaries can \textbf{leave different per-position acceptance patterns indistinguishable}, even when those patterns \textbf{imply different optimal draft lengths}.

% Motivated by this insight, we propose \CurveKName, a lightweight method that selects the next draft length by identifying the peak of an estimated throughput curve. To estimate the acceptance probability \(p_j\) at each draft position, CurveK tracks per-request accepted depths and averages the implied acceptance across the batch. These estimates define the throughput curve used to select the next draft length. Importantly, \CurveKName requires no additional training or changes to the verification procedure, \textbf{\textit{which keeps the method simple and efficient}}.

Motivated by this observation, we propose \CurveKName, a lightweight method that selects the next draft length by identifying the peak of an estimated throughput curve. It uses the accepted depths \textit{already returned} by the verifier for each request to estimate the position-wise acceptance probabilities \(\smash{p_j}\), and hence the expected number of accepted tokens at each candidate draft-length. Combining this expected benefit with the corresponding draft cost then gives the throughput curve used for selection. Importantly, \CurveKName requires neither additional training nor changes to the verification procedure, keeping the method simple, efficient, and easy to integrate into existing serving systems.

We implement \CurveKName in vLLM \citep{kwon2023efficient} and evaluate it against prior dynamic draft-length baselines. Our experiments span LLaMA and Qwen models (8B and 70B), greedy and stochastic decoding, multiple batch sizes, and mixed-workload settings. The results show throughput gains across model scales and hardware platforms, including when the workload mixture changes during serving. Ablation studies support both the acceptance estimator and the use of throughput scoring to select draft lengths. Further analyses show that verifier feedback helps predict acceptance at the next step and that the estimated curves guide selection toward high-throughput draft lengths.

\section{Related Work}
\label{sec:prior-art}

\noindent\textbf{Online draft-length adaptation.}
Prior work adjusts the draft length using runtime feedback. BanditSpec \citep{hou2025banditspec} and Nightjar \citep{li2026nightjardynamicadaptivespeculative} treat candidate lengths as arms and update their rewards or losses after execution. TurboSpec \citep{liu2024turbospec} and OTF \citep{liu2025drop} instead estimate acceptance from recent verification outcomes and combine it with execution costs to choose a length. These approaches establish the value of adapting draft length online. Our work focuses on how acceptance varies across draft positions within a heterogeneous batch, and how to use this information to estimate its throughput curve.

\noindent\textbf{Acceptance prediction and throughput-based selection.}
Another line of work uses predictive signals to guide speculation. DISCO \citep{mamou2024dynamic} learns when to stop drafting from draft-model statistics, while AdaEDL \citep{agrawal2024adaedl} uses an entropy-based acceptance bound. SVIP \citep{zhang2025draft} uses draft-side confidence to allocate verification effort; SpecDec++ \citep{huang2025specdecpp} and Speculative Verification \citep{kim2025speculative} use an acceptance-prediction head and a companion model, respectively. Closely related, AdaSpec \citep{huang2026adaspec} estimates acceptance from draft confidences and updates its length decision during drafting using a throughput objective. DSpark \citep{cheng2026dspark} combines a trained confidence head with hardware throughput profiles to choose per-request verification lengths. 
CurveK estimates the throughput curve from accepted depths returned by earlier verification steps to select the next shared draft length, without training an acceptance predictor. Our draft-confidence ablation compares confidence-based and accepted-depth estimation under the same cost model and selection rule (\cref{app:adaspec}).

\noindent\textbf{Complementary optimizations.}
Other methods improve speculative decoding by changing how drafts are generated or executed. DFlash \citep{chen2026dflash} generates draft blocks in parallel with a lightweight diffusion model. HeteroSpec \citep{liu2025heterospec} assigns request-specific draft lengths, TETRIS \citep{wu2025tetris} selects draft tokens for verification, and AdaServe \citep{li2026adaserve} allocates speculative work under latency constraints. DSDE \citep{yang2025dsde} mitigates per-sequence stragglers, PEARL \citep{liu2025pearl} overlaps drafting and verification, and Kangaroo \citep{liu2024kangaroo} uses early exits for self-speculation. These methods address allocation and execution choices beyond the shared batch-length decision studied here. Theoretical work also analyzes the role of draft--target distributional alignment \citep{yin2024theoretical}. Further discussion appears in \cref{app:related-details}.

\section{Preliminaries}
\label{sec:preliminaries}

Speculative decoding uses a draft model to propose \(k\) future tokens and a target model to verify these tokens simultaneously within one pass \citep{leviathan2023fast,chen2023accelerating}. Verification proceeds from left to right, accepting the longest draft prefix up to the first rejection. Therefore, the throughput improvement critically depends on two key factors: how many draft tokens are successfully verified and the computational overhead introduced by increasing the draft length \(k\).

To compare candidate draft lengths, we use a normalized cost model with unit verification cost and draft cost \(\smash{kc_r}\) \citep{leviathan2023fast,chen2023accelerating,liu2024turbospec}. Let \(\smash{c_r=c_{\mathrm{draft}}/c_{\mathrm{verify}}}\) denote the relative draft cost per token, measured in units of one target-model verification pass. We measure \(\smash{c_r}\) once using forward-time profiling for the given models, hardware, data type, and serving setup, as described in \cref{app:cr}; the same objective also accepts a measured per-length step-cost table in place of \(\smash{1+kc_r}\) (\cref{app:measured-cost}). This model gives a lightweight throughput estimate for online length selection; end-to-end throughput is measured separately in our serving experiments.

To further clarify this relationship, we first consider throughput from the perspective of a single request. Let \(Z \in \{0,1,2,\ldots\}\) denote the number of consecutive tokens that would be accepted if the draft continued without a length limit. When a finite draft length \(k\) is chosen, the number of accepted tokens is \(\min(Z,k)\). The verification pass also determines the next token after the accepted prefix, so each speculative step produces, on average, \(1+\mathbb{E}[\min(Z,k)]\) output tokens.

Thus, the normalized throughput for a single request distribution is
\[
R_{\mathrm{single}}(k)
=
\frac{\text{expected tokens per step}}{\text{normalized cost per step}}
=
\frac{1+\mathbb{E}[\min(Z,k)]}{1+c_r k},
\qquad k\in\{0,1,\ldots,K\},
\]
where \(K\) is the maximum draft length and \(k=0\) gives standard decoding, so \(\smash{R_{\mathrm{single}}(0)=1}\).

These definitions capture throughput at the single-request level. In practice, however, serving systems process batches of requests with different acceptance behaviors. This naturally leads to the question: how does batch composition affect the optimal draft length? We explore this next.

\section{\texorpdfstring{Acceptance-Probability Sequence and the Throughput Curve}{Acceptance-Probability Sequence and the Throughput Curve}}
\label{sec:curve}

To answer this question, consider \(B\) active requests in the current batch, where the method chooses a shared draft length \(k\). The cost side follows the same normalization as in \cref{sec:preliminaries}: one target-model verification pass plus \(k\) draft-token costs gives a normalized cost of \(\smash{1+kc_r}\). What changes with batch composition is the expected number of accepted draft tokens. Let \(\smash{Z_i}\) denote the accepted-depth random variable for request \(i\). We define the batch-average accepted depth as
\[
L(k)
=\frac{1}{B}\sum_{i=1}^{B}\E[\min(Z_i,k)]
=\sum_{j=1}^{k}p_j,
\]
where \(\smash{p_j:=\frac{1}{B}\sum_{i=1}^{B}\Prob(Z_i\ge j)}\) is the batch-average probability of accepting all of the first \(j\) draft tokens. The last equality follows from the tail-sum formula for nonnegative integer-valued random variables \citep{breiman1992probability}. Thus, the sequence \(\smash{p_1,\ldots,p_K}\) determines the expected number of accepted draft tokens per request at each candidate length. Combining this expected count with the normalized cost gives the \emph{batch throughput curve}:

\begin{SoftDef}{(Batch throughput curve)}
Given a batch acceptance-probability sequence \(\smash{(p_1,\ldots,p_K)}\) and relative draft cost \(\smash{c_r}\), the batch throughput curve plots throughput against \(k\):
\begin{equation}
R(k):=\frac{1+L(k)}{1+k c_r}.
\label{eq:score}
\end{equation}
Here, \(L(k)\) is the cumulative sum of the acceptance-probability sequence, with \(L(0)=0\), while \(\smash{1+k c_r}\) is the normalized cost. Thus \(R(0)=1\), corresponding to standard decoding. The curve is defined over \(k\in\{0,1,\ldots,K\}\). Under this normalized throughput objective, the batch's best shared draft length is the peak of this curve.
\end{SoftDef}

With this definition, selecting the next batch draft length becomes a finite search over the throughput values. The next proposition records a useful structural property of this target: for any valid acceptance-probability sequence, the maximizers form one contiguous peak region.

\begin{SoftProp}{(Unimodality of \(R(k)\))}
\label{lem:unimodal}
Under this cost model, \(R(k)\) increases to a single peak region and then decreases. The rightmost maximizer is
\[
k^*=\max\bigl(\{0\}\cup\{k\in[K]: p_k\ge c_rR(k-1)\}\bigr).
\]
Equivalently, the adjacent change is \(\smash{R(k)-R(k-1)=\bigl(p_k-c_rR(k-1)\bigr)/(1+kc_r)}\), so the curve rises exactly while the marginal acceptance probability \(\smash{p_k}\) exceeds the cost threshold \(\smash{c_rR(k-1)}\). The proof is in \cref{app:subsec_proof_unimodality_property}.
\end{SoftProp}

\Cref{fig:curve-definition} also illustrates this result. Panel (A) shows measured acceptance probabilities \(\smash{p_j}\) across draft positions; Panel (B) accumulates these probabilities into \(L(k)\), applies cost normalization to obtain the throughput curve \(R(k)\), and identifies the peak \(\smash{k^*}\). Consistent with this analysis, our experiments show nearly unimodal throughput curves, \textbf{with gaps of up to \(38.8\%\) between the best and worst fixed draft lengths} (see \cref{app:full-throughput-tables,fig:mean-static-comparison}), highlighting the importance of choosing a proper \(k\).

Importantly, the optimal draft length \textbf{\textit{depends on how acceptance varies across draft positions}}. A single acceptance statistic can \textit{hide these differences and lead to a suboptimal choice}. \Cref{fig:curve-definition}(C) illustrates this limitation: two acceptance sequences with identical first-position acceptance \(\smash{p_1}\) lead to different throughput peaks. The next proposition further formalizes this ambiguity.

\begin{SoftProp}{(Limits of scalar acceptance summaries)}
\label{prop:summary-collision}
In general, neither the first-position acceptance probability \(\smash{p_1}\) nor the mean accepted depth \(L(K)\) alone uniquely determines the throughput-maximizing draft length. Consequently, a controller relying only on either scalar summary cannot always select the optimal draft length.
\end{SoftProp}

% \begin{SoftProp}{(Summary collisions)}
% \label{prop:summary-collision}
% For \(K=7\) and \(c_r=0.08\), there exist valid nonincreasing acceptance-probability sequences such that two sequences share the same first-position acceptance probability \(p_1\) but peak at draft lengths \(1\) and \(K\), and two sequences share the same total expected accepted depth \(L(K)\) but peak at draft lengths \(2\) and \(7\). Under an equal mixture of either pair, any length-selection rule whose decision distribution depends only on the shared scalar summary incurs at least a \(9.8\%\) oracle-relative throughput gap.
% \end{SoftProp}

% \Cref{app:summary-collisions} gives explicit examples with \(K=7\) and \(c_r=0.08\), where any controller using only the shared scalar summary incurs at least a \(9.8\%\) oracle-relative throughput gap under an equal mixture of the two batches. They motivate estimating how acceptance varies across draft positions, so that candidate lengths can be compared by their expected throughput. If the current curve were known, the optimal choice would be simply \(\arg\max_k R(k)\). The remaining challenge is to approximate this curve online.

% \Cref{app:summary-collisions} gives explicit examples with \(K=7\) and \(\smash{c_r=0.08}\): any controller using only the shared scalar summary incurs at least a \(9.8\%\) oracle-relative throughput gap under an equal mixture of the two batches. 
The proof is in \cref{app:summary-collisions}. To choose the proper draft length, we therefore turn to the throughput curve, which can be constructed from the position-wise acceptance probabilities and the cost model. If this curve were known, the optimal choice would simply be \(\smash{\arg\max_k R(k)}\). The remaining challenge is how to estimate these probabilities \(\smash{(p_1,\ldots,p_K)}\) online and use them to construct the curve.

\section{\texorpdfstring{\CurveKMark}{CurveK}: The Proposed Method}
\label{sec:method}

At first glance, the throughput curve appears unavailable online: before choosing \(k\), we do not know the current batch acceptance-probability sequence, and thus cannot directly compute \(L(k)\) or \(R(k)\). Fortunately, each verification step provides a partial but informative view of the same acceptance behavior: after verifying the chosen draft length, the system observes how many tokens were consecutively accepted, or whether the entire proposed prefix was accepted.

Motivated by this, we introduce \CurveKName, which uses verifier feedback to maintain an accepted-depth estimate for each request and estimate the position-wise acceptance probabilities \(\smash{p_j}\). Summing these probabilities gives an estimate of \(L(k)\) (\cref{sec:estimator}). \CurveKName combines this estimate with the cost model to construct the throughput curve and selects the draft length at its peak (\cref{sec:selection}). The details of the implementation and the pseudocode appear in \cref{sec:efficiency} and \cref{app:algorithm}. Finally, we analyze the estimation error in \cref{sec:theory} and evaluate throughput, design choices, and draft-length decisions in \cref{sec:experiments}.

\subsection{Estimating the Throughput Curve from Accepted Depths}
\label{sec:estimator}

We first describe how CurveK updates its depth estimates from verifier
feedback. At each update-and-decision iteration \(t\), CurveK incorporates
feedback from the preceding verification step before selecting the next
draft length. For each request \(i\) with feedback, let \(Z_{t,i}\) denote
how many consecutive draft tokens it would have accepted had drafting
continued. If the preceding step used draft length \(k_{t-1}>0\), the
observed accepted depth is
\(\smash{Y_{t,i}=\min(k_{t-1},Z_{t,i})}\).

When all proposed tokens are accepted and \(0<k_{t-1}<K\), we set
\(\smash{\widetilde Y_{t,i}=k_{t-1}+1}\) to account for the possibility that acceptance may continue beyond the proposed prefix; otherwise, we use \(\smash{\widetilde Y_{t,i}=Y_{t,i}}\).
Since accepted depths fluctuate between steps, \CurveKName initializes each request's estimate from its first verified observation (\(\smash{\mu_i^{(t)}=\widetilde Y_{t,i}}\)) and smooths subsequent updates using an exponentially weighted moving average (EWMA):
\[
\widehat Z_{t,i}
=
\mu_i^{(t)}
=
(1-\beta)\mu_i^{(t-1)}+\beta\widetilde Y_{t,i}.
\]
Before any active request in the batch has received verifier feedback, \CurveKName falls back to the configured default draft length \(\smash{k_{\mathrm{default}}=7}\); once feedback is available, the curve is averaged over all active requests with initialized estimates. We use \(\beta\in(0,1]\) to control how strongly each update changes the estimate: larger values track changes faster, while smaller values provide stronger smoothing. We evaluate the effect of \(\beta\) in \cref{tab:prediction-smoothing-main,app:beta-sensitivity}.
% For a new request, we initialize \(\mu_i\) to the configured default draft length \(\smash{k_{\mathrm{default}}}\) (\(7\) in our experiments) before its first verifier update. Here, \(\beta\in(0,1]\) controls the weight given to the latest update: larger values respond faster, while smaller values provide stronger smoothing. We examine its effect in \cref{tab:prediction-smoothing-main,app:beta-sensitivity}.

To estimate position-wise acceptance probabilities \(p_j\), \CurveKName uses \(\smash{\min(k,\widehat Z_{t,i})}\) as the estimated number of tokens accepted by request \(i\) at draft length \(k\). The increase from length \(j-1\) to \(j\) then estimates the probability that the request accepts all of its first \(j\) draft tokens. Averaging these estimates across the \(B\) active requests gives
\[
\widehat p_{t,j}
=
\frac{1}{B}\sum_{i=1}^{B}
\left[
\min(j,\widehat Z_{t,i})-\min(j-1,\widehat Z_{t,i})
\right],
\qquad j=1,\ldots,K.
\]
Summing over positions gives the estimated accepted-token count per request at length \(k\):
\[
\widehat L_t(k)
=
\sum_{j=1}^{k}\widehat p_{t,j}
=
\frac{1}{B}\sum_{i=1}^{B}\min(k,\widehat Z_{t,i}),
\qquad k=0,1,\ldots,K.
\]
The sum telescopes, so \CurveKName computes \(\widehat L_t(k)\) directly from the smoothed depths.

% Combined with the cost model, this estimate defines the throughput curve used to select the next draft length (\cref{sec:selection}). 

% CurveK uses the smoothed depths as a compact approximation of position-wise acceptance; \cref{sec:theory} analyzes how this approximation affects draft-length selection.

\subsection{Selecting the Next Draft Length}
\label{sec:selection}

With \(\widehat L_t(k)\) in hand, \CurveKName combines it with the normalized cost model to estimate the throughput curve and selects the draft length at its peak:
\[
\widehat R_t(k)
:=
\frac{1+\sum_{j=1}^{k}\widehat p_{t,j}}{1+k c_r}
=
\frac{1+\widehat L_t(k)}{1+k c_r},
\quad
\widehat k_t
=
\argmax_{k\in\{0,1,\ldots,K\}}\widehat R_t(k).
\]

The relative cost \(\smash{c_r}\) is profiled once per serving configuration and held fixed during inference (\cref{app:cr}), and the implementation also supports substituting a measured per-length cost table in the denominator when verification time grows strongly with \(k\) at large batch sizes (\cref{app:measured-cost}). The next step uses this length; \(k=0\) denotes standard decoding.

\subsection{Implementation Details and Efficiency}
\label{sec:efficiency}

In practice, we implement curve estimation and length selection using simple
arithmetic on the stored depth estimates, with no additional model
calls. Evaluating all candidate lengths takes \(O(BK)\) operations,
with \(O(B)\) storage for the request states and \(O(K)\) additional
storage for the throughput estimates. The measured decision overhead
is small relative to target verification
(\cref{app:decision-overhead}).
When \(k=0\) is selected repeatedly, verifier feedback is temporarily
unavailable, so we periodically run a short draft to obtain fresh
acceptance observations (\cref{app:algorithm}).

% In practice, \CurveKName stores one accepted-depth estimate per active request. If the curve repeatedly favors standard decoding, \CurveKName periodically runs a short draft to obtain fresh acceptance feedback (\cref{app:algorithm}).

% These depth estimates are reused across all candidate lengths to construct the throughput curve at each decision step, requiring only simple arithmetic on the stored request states and no additional model calls. Maintaining the request states requires \(O(B)\) storage. Evaluating all candidate lengths takes \(O(BK)\) arithmetic operations, with \(O(K)\) additional storage for their throughput estimates. The measured overhead of draft-length selection is small relative to target verification (\cref{app:decision-overhead}).

\subsection{Estimator Error Decomposition}
\label{sec:theory}

Next, we analyze how throughput-curve estimation errors affect the throughput of the selected draft length under the normalized cost model. 
The following bound relates the throughput lost through length selection to three sources of curve-estimation error.
% The following bound separates estimation noise, depth-compression bias, and mismatch between past feedback and current acceptance.

% We analyze how errors in accepted-depth estimation affect length selection under the same cost model. The bound separates estimation fluctuations, depth-compression bias, and mismatch between past feedback and current acceptance.

\begin{SoftProp}{(Estimator error decomposition)}
\label{prop:estimator-error-decomposition}
For a decision at step \(t\), let \(R_t(k)\) be the current batch throughput curve, with \(\smash{k_t^*=\argmax_k R_t(k)}\) and \(\smash{\widehat k_t=\argmax_k \widehat R_t(k)}\). Under the reference concentration condition in \cref{app:estimator-error-decomposition}, with probability at least \(1-\delta\),
\[
R_t(k_t^*)-R_t(\widehat k_t)
\le
2\Big(
\underbrace{\varepsilon_t(\delta)}_{\text{finite-sample error}}
+
\underbrace{J_t}_{\text{Jensen gap}}
+
\underbrace{\Omega_t}_{\text{online mismatch}}
\Big).
\]
\end{SoftProp}

We interpret each component below; formal definitions are in \cref{app:estimator-error-decomposition}.

\noindent\textbf{Finite-sample error (\(\smash{\varepsilon_t}\)).}
This term captures fluctuations in the estimated curve under the reference concentration condition. In the sub-batch study (\cref{app:subbatch-sensitivity}), recomputing the curve from subsets of \(B=64\) request states shows rapid convergence: on GSM8K, the maximum curve discrepancy drops from \(0.214\) to \(0.142\), \(0.082\), and \(0.047\) as the subset grows from \(8\) to \(16\), \(32\), and \(48\) requests, while selection-score loss across all three workloads falls from \(0.034\)--\(0.039\) at \(4\) requests to \(0.0002\)--\(0.001\) at \(48\).

\noindent\textbf{Jensen gap (\(\smash{J_t}\)).}
This term captures the compression from truncating a request's mean accepted depth rather than averaging its truncated accepted depths. \Cref{app:estimator-error-decomposition} separates the two Jensen gaps: truncating each request before averaging eliminates the across-request gap (reversing this order in MeanDepth-K reduces throughput, with CurveK \(6.8\%\) higher on average in \cref{tab:estimator-input-main}), while the remaining within-request gap equals \(\frac{1}{2}(\E|X-k|-|m-k|)\) with \(m=\E X\), which vanishes when a request stays on one side of \(k\) and is at most half its standard deviation. In practice, a per-position history that avoids scalar truncation yields lower throughput, with CurveK \(9.6\%\)--\(16.0\%\) higher across the six settings (\cref{tab:estimator-input-main}).

\noindent\textbf{Online mismatch (\(\smash{\Omega_t}\)).}
This term captures the remaining mismatch between the maintained depth states and the current acceptance distributions, including smoothing lag, feedback censored to the chosen draft length, and changing requests. Empirically, under deployed feedback, next-step prediction MAE is \(0.312\)--\(0.404\) tokens across four workloads (\cref{fig:next-step-mae-main,app:next-step-prediction}), throughput remains stable around the default update rate \(\beta=0.5\) (\cref{tab:prediction-smoothing-main,app:beta-sensitivity}), and under paired censored-feedback oracle replay CurveK retains \(93.9\%\)--\(96.7\%\) of the oracle-best score (\cref{sec:oracle-evidence,app:censored-oracle-replay}).

This analysis highlights the decision stability of CurveK. Errors in the estimated curve need not lead to a large throughput loss: when the best length has a clear throughput advantage, moderate errors leave the selected length unchanged, and when several lengths offer similar throughput, switching among them incurs little loss. \Cref{sec:experiments} evaluates both end-to-end throughput and oracle decision quality.

% This analysis highlights a decision-stability property of \CurveKName. The estimated curve affects throughput through the argmax decision over draft lengths. If the true maximizer has a clear margin over alternatives, moderate pointwise errors do not change the selected length. If estimation noise moves the selected length within a high-scoring region of the true curve, the resulting regret remains small because those candidate lengths have similar \(R_t\) values. The oracle and sub-batch evaluations in \cref{sec:experiments,tab:true-l-bscale-full,app:subbatch-sensitivity} evaluate this stability empirically.

\section{Experiments}
\label{sec:experiments}

We evaluate CurveK's throughput gains, adaptation to changing workloads and arrival rates, SLO attainment, and draft-length decision quality. Across the main text and \cref{app:empirical-results}, our evaluation spans GSM8K (math), HumanEval (code), AlpacaEval (instructions), SpecBench-Mix (eight task groups: coding, math, QA, dialogue, RAG, summarization, translation, and writing), LMSYS-Chat-1M (dialogue), and a multi-phase mixed-workload trace (adding CNN/DailyMail summarization and Natural Questions/DPR retrieval QA), covering 8B and 70B targets, A100 and H20 GPUs, EAGLE-3 and Medusa drafters, greedy and stochastic decoding, batch sizes \(B=4\)--\(128\), maximum draft lengths \(K=3\)--\(12\), and stochastic request arrivals at \(3\)--\(14\)\,req/s.

We implement CurveK in vLLM \citep{kwon2023efficient} and evaluate batched speculative decoding under a common serving path for all methods. This follows recent evidence that speculative-decoding conclusions depend strongly on serving implementation and measurement conditions \citep{liu2026speculative}. Throughput is measured in generated tokens per second. Unless otherwise stated, 8B evaluations use A100 GPUs, \(K=7\), and \(\smash{c_r=0.08}\). We evaluate greedy decoding \((T=0)\) and stochastic sampling \((T=1.0)\) across batch sizes \(B\) (active requests per batch) on LLaMA-3.1-8B \citep{grattafiori2024llama} and Qwen3-8B \citep{yang2025qwen3}. \Cref{app:serving-setup} details the common serving protocol, model--drafter pairs, workload sizes, and timing. We additionally evaluate LLaMA-3.3-70B with its EAGLE-3 drafter on A100 and H20 using tensor parallelism (TP=4).

Our primary throughput evaluation uses GSM8K \citep{cobbe2021training}, HumanEval \citep{chen2021evaluating}, SpecBench-Mix \citep{xia2024unlocking}, and AlpacaEval \citep{dubois2023alpacafarm}. \Cref{app:lmsys-dialogue} reports results on LMSYS-Chat-1M dialogue \citep{zheng2023lmsys}. We also evaluate a mixed-workload serving trace composed of GSM8K, HumanEval, LMSYS-Chat-1M, CNN/DailyMail \citep{nallapati2016abstractive}, retrieval QA from Natural Questions/DPR \citep{kwiatkowski2019natural,karpukhin2020dense}, and instruction-following prompts, both under controlled concurrency and under random streaming arrivals with latency SLOs.

Baselines include vanilla decoding, fixed-\(k\) speculative decoding, and four adaptive draft-length controllers: BanditSpec (UCBSpec) \citep{hou2025banditspec}, TurboSpec \citep{liu2024turbospec}, OTF \citep{liu2025drop}, and Nightjar \citep{li2026nightjardynamicadaptivespeculative}. All controllers are integrated into the same vLLM V1 serving pipeline and share the same profiled step-cost model \(\smash{1+kc_r}\), so differences isolate how each controller estimates acceptance or arm quality. Each baseline is tuned on the mixed-workload trace by measured end-to-end throughput, and the selected configuration is held fixed across all single-benchmark evaluations (\cref{app:baselines}).

\subsection{Cross-Workload Throughput Comparison}
\begin{figure}[t]
\centering
  \includegraphics[width=\linewidth]{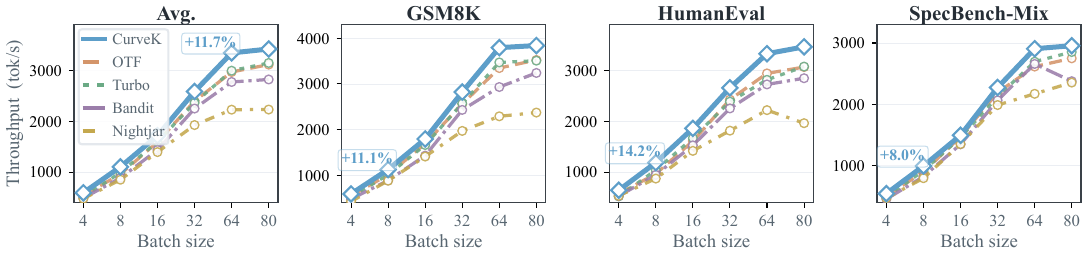}
  \caption{\textbf{Dynamic-\(k\) scaling under greedy decoding.}
  Each panel shows throughput as batch size varies on LLaMA-3.1-8B; Avg. averages the three workloads. CurveK uses the same verifier feedback as the baselines and keeps request-level accepted depths to estimate the throughput curve.}
  \label{fig:dynamic-baseline-strip}
\end{figure}

\noindent\textbf{Dynamic-\(k\) comparison.} \Cref{tab:dynamic-main} reports repeated-run comparisons for 8B and 70B targets. CurveK achieves the highest mean throughput in every reported 8B comparison, outperforming OTF and TurboSpec by \(8.5\%\) and \(9.9\%\) on average across the six 8B settings. At the 70B scale, it leads on all three workloads in \cref{tab:dynamic-main} on both A100 and H20. \Cref{fig:dynamic-baseline-strip} compares throughput across batch sizes on LLaMA-3.1-8B, where CurveK remains competitive across the full range. Across the 21 single-workload settings per decoding mode in \cref{app:full-throughput-tables}, CurveK improves mean throughput over the best single fixed draft length by \(2.37\%\) under greedy decoding (ahead in 17/21 settings) and \(1.97\%\) under sampling (ahead in 15/21), and stays within \(+0.41\%\) (greedy, 14/21) and \(-0.76\%\) (sampling, 8/21) of the per-setting hindsight-best fixed length chosen after a seven-length sweep---without running any offline sweep. For larger candidate ranges \(K=8,\ldots,12\), CurveK also achieves the highest mean throughput among the dynamic methods compared (\cref{app:kmax-sensitivity}).

\noindent\textbf{Drafter generalization.} We further evaluate a Medusa drafter, where CurveK achieves higher average throughput than all dynamic baselines across both single-benchmark sampling and mixed-arrival panels (\cref{app:medusa-drafter-analysis}).

\begin{table}[t]
\centering
\caption{\textbf{Repeated-run throughput across 8B and 70B targets} (mean\(\pm\)std over three seeds, tok/s). All settings use greedy decoding (\(T=0\)), \(B=32\), \(K=7\), and EAGLE-3 drafters in the same vLLM V1 path. Top: LLaMA-3.1-8B and Qwen3-8B on A100 (\(c_r=0.08\)). Bottom: LLaMA-3.3-70B on A100 and H20 (TP=4). Standard SD uses fixed \(k=5\) for LLaMA and \(k=8\) for Qwen. \textbf{Bold} (blue) marks the highest mean; \underline{underline} marks the second highest.}
\label{tab:dynamic-main}
\footnotesize
\setlength{\tabcolsep}{4.2pt}
\renewcommand{\arraystretch}{1.12}
{%
\begin{tabular}{@{}l|l*{7}{l}@{}}
\toprule
Model & Workload & \multicolumn{1}{c}{Vanilla} & \multicolumn{1}{c}{Standard SD} & \multicolumn{1}{c}{OTF} & \multicolumn{1}{c}{TurboSpec} & \multicolumn{1}{c}{BanditSpec} & \multicolumn{1}{c}{Nightjar} & \multicolumn{1}{c@{}}{CurveK}\\
\midrule
\multirow{3}{*}{\shortstack[l]{LLaMA\\3.1-8B}} & GSM8K & \mbox{1959.8\sd{36.8}} & \mbox{2471.9\sd{44.6}} & \mbox{2562.3\sd{47.4}} & \mbox{\underline{2573.1}\sd{13.0}} & \mbox{2431.2\sd{51.4}} & \mbox{1970.9\sd{34.9}} & \cellcolor{DynBest}\mbox{\textbf{2821.5}\sd{122.6}}\\
 & HumanEval & \mbox{1688.5\sd{126.9}} & \mbox{2416.2\sd{70.5}} & \mbox{\underline{2425.6}\sd{90.4}} & \mbox{2385.5\sd{55.7}} & \mbox{2251.4\sd{200.5}} & \mbox{1814.7\sd{60.7}} & \cellcolor{DynBest}\mbox{\textbf{2656.0}\sd{135.5}}\\
 & SpecMix & \mbox{1732.3\sd{31.4}} & \mbox{2060.1\sd{9.7}} & \mbox{\underline{2194.1}\sd{13.9}} & \mbox{2124.5\sd{54.0}} & \mbox{2066.5\sd{29.7}} & \mbox{1989.4\sd{60.2}} & \cellcolor{DynBest}\mbox{\textbf{2275.1}\sd{11.8}}\\
\midrule
\multirow{3}{*}{Qwen3-8B} & GSM8K & \mbox{2048.2\sd{34.5}} & \mbox{2061.0\sd{45.1}} & \mbox{2745.2\sd{18.1}} & \mbox{2743.7\sd{9.2}} & \mbox{2882.9\sd{18.8}} & \mbox{\underline{3071.0}\sd{49.7}} & \cellcolor{DynBest}\mbox{\textbf{3107.5}\sd{17.1}}\\
 & HumanEval & \mbox{1892.1\sd{39.3}} & \mbox{1752.4\sd{48.3}} & \mbox{2493.6\sd{35.2}} & \mbox{2416.4\sd{42.8}} & \mbox{2475.7\sd{42.0}} & \mbox{\underline{2513.6}\sd{52.2}} & \cellcolor{DynBest}\mbox{\textbf{2672.0}\sd{12.5}}\\
 & SpecMix & \mbox{1911.3\sd{34.3}} & \mbox{1723.9\sd{38.9}} & \mbox{2429.1\sd{65.9}} & \mbox{2424.1\sd{5.0}} & \mbox{\underline{2501.1}\sd{20.2}} & \mbox{2418.4\sd{133.7}} & \cellcolor{DynBest}\mbox{\textbf{2600.8}\sd{8.7}}\\
\bottomrule
\noalign{\vskip 3pt}
\toprule
GPU & Workload & \multicolumn{1}{c}{Vanilla} & \multicolumn{1}{c}{Standard SD} & \multicolumn{1}{c}{OTF} & \multicolumn{1}{c}{TurboSpec} & \multicolumn{1}{c}{BanditSpec} & \multicolumn{1}{c}{Nightjar} & \multicolumn{1}{c@{}}{CurveK}\\
\midrule
\multirow{3}{*}{A100} & GSM8K & \mbox{817.1\sd{21.0}} & \mbox{1204.1\sd{15.5}} & \mbox{1222.6\sd{5.0}} & \mbox{1223.2\sd{8.4}} & \mbox{\underline{1262.3}\sd{10.0}} & \mbox{1229.8\sd{112.4}} & \cellcolor{DynBest}\mbox{\textbf{1377.2}\sd{7.2}}\\
 & HumanEval & \mbox{712.2\sd{43.8}} & \mbox{1199.5\sd{17.2}} & \mbox{1206.9\sd{30.6}} & \mbox{1205.2\sd{34.8}} & \mbox{\underline{1262.7}\sd{14.6}} & \mbox{1071.8\sd{69.3}} & \cellcolor{DynBest}\mbox{\textbf{1315.6}\sd{31.5}}\\
 & SpecMix & \mbox{732.2\sd{14.2}} & \mbox{958.4\sd{2.0}} & \mbox{1006.2\sd{8.4}} & \mbox{980.2\sd{10.9}} & \mbox{\underline{1026.9}\sd{26.1}} & \mbox{1002.0\sd{56.7}} & \cellcolor{DynBest}\mbox{\textbf{1088.7}\sd{10.4}}\\
\midrule
\multirow{3}{*}{H20} & GSM8K & \mbox{957.5\sd{4.6}} & \mbox{1076.0\sd{3.1}} & \mbox{\underline{1372.4}\sd{18.5}} & \mbox{1128.7\sd{26.7}} & \mbox{1319.2\sd{20.3}} & \mbox{1292.4\sd{7.4}} & \cellcolor{DynBest}\mbox{\textbf{1526.5}\sd{18.3}}\\
 & HumanEval & \mbox{897.6\sd{45.5}} & \mbox{1124.5\sd{16.4}} & \mbox{\underline{1379.3}\sd{35.3}} & \mbox{1275.4\sd{38.4}} & \mbox{1356.6\sd{52.9}} & \mbox{1169.1\sd{45.3}} & \cellcolor{DynBest}\mbox{\textbf{1472.5}\sd{65.9}}\\
 & SpecMix & \mbox{912.6\sd{16.8}} & \mbox{868.4\sd{3.4}} & \mbox{\underline{1117.9}\sd{15.4}} & \mbox{1087.2\sd{51.2}} & \mbox{1111.4\sd{48.6}} & \mbox{1068.2\sd{9.3}} & \cellcolor{DynBest}\mbox{\textbf{1180.8}\sd{64.0}}\\
\bottomrule
\end{tabular}}
\end{table}

\FloatBarrier
\subsection{Mixed-Workload Serving Trace}

Single-benchmark evaluations keep the request family fixed. In deployed batched serving, however, math, code, dialogue, summarization, and RAG-style requests can arrive in the same stream. We therefore construct a mixed-workload serving trace, organized into consecutive workload phases: math-heavy, code-heavy, dialogue-heavy, long-context-heavy, balanced, math-code mixed, dialogue-long mixed, and a repeated balanced phase. Over the full trace, the request families are math (20.9\%), code (20.9\%), dialogue (19.5\%), summarization (14.6\%), RAG (12.2\%), and instruction following (11.9\%). \Cref{tab:mixed-workload} reports the results. CurveK achieves higher mean throughput than the dynamic baselines at \(B=32,64,128\), whereas TurboSpec has a slightly higher mean at \(B=16\).

% Single-benchmark evaluations hold the request family fixed. In deployed batched serving, however, math, code, dialogue, summarization, and RAG-style requests can arrive in the same stream. We therefore build a mixed-workload serving trace with 4,080 prompts arranged as consecutive workload phases: math-heavy, code-heavy, dialogue-heavy, long-context-heavy, balanced, math-code mixed, dialogue-long mixed, and a repeated balanced phase. Across the full trace, the request families are math (20.9\%), code (20.9\%), dialogue (19.5\%), summarization (14.6\%), RAG (12.2\%), and instruction following (11.9\%). We replay this trace through the same batched vLLM path. \Cref{tab:mixed-workload} reports the trace results. CurveK has higher mean throughput than the dynamic baselines at \(B=32,64,128\), while TurboSpec has a slightly higher mean at \(B=16\).

\begin{table}[!h]
\centering
\caption{\textbf{Mixed-workload serving trace under controlled concurrency.} LLaMA-3.1-8B + EAGLE-3 on one A100 GPU, greedy decoding (\(T=0\)), \(K=7\), \(c_r=0.08\); mean\(\pm\)std throughput over three seeds (tok/s). Standard SD uses fixed \(k=5\). \textbf{Bold} (blue) marks the highest mean; \underline{underline} marks the second highest.}
\label{tab:mixed-workload}
\footnotesize
\setlength{\tabcolsep}{2pt}
\resizebox{0.95\linewidth}{!}{%
\begin{tabular}{@{}l|*{7}{l}@{}}
\toprule
\multicolumn{1}{c}{Batch size $(B)$} & \multicolumn{1}{c}{Vanilla} & \multicolumn{1}{c}{Standard SD} & \multicolumn{1}{c}{OTF} & \multicolumn{1}{c}{TurboSpec} & \multicolumn{1}{c}{BanditSpec} & \multicolumn{1}{c}{Nightjar} & \multicolumn{1}{c@{}}{CurveK}\\
\midrule
16 & \mbox{1100.57\sd{40.23}} & \mbox{1452.98\sd{31.52}} & \mbox{1481.36\sd{25.21}} & \cellcolor{DynBest}\mbox{\textbf{1508.05}\sd{20.21}} & \mbox{1323.87\sd{62.13}} & \mbox{1337.46\sd{11.64}} & \mbox{\underline{1501.66}\sd{6.76}}\\
32 & \mbox{1820.57\sd{26.12}} & \mbox{2098.34\sd{52.16}} & \mbox{\underline{2231.58}\sd{35.94}} & \mbox{2185.65\sd{17.23}} & \mbox{1994.00\sd{31.42}} & \mbox{2170.43\sd{62.13}} & \cellcolor{DynBest}\mbox{\textbf{2336.40}\sd{16.25}}\\
64 & \mbox{2569.37\sd{19.52}} & \mbox{2713.00\sd{17.62}} & \mbox{\underline{2876.12}\sd{36.28}} & \mbox{2790.58\sd{26.18}} & \mbox{2709.13\sd{19.63}} & \mbox{2006.01\sd{14.67}} & \cellcolor{DynBest}\mbox{\textbf{3027.86}\sd{35.01}}\\
128 & \mbox{\underline{3246.23}\sd{25.61}} & \mbox{2911.19\sd{11.42}} & \mbox{3156.26\sd{19.62}} & \mbox{3202.44\sd{20.44}} & \mbox{3025.38\sd{27.71}} & \mbox{3151.06\sd{26.71}} & \cellcolor{DynBest}\mbox{\textbf{3360.04}\sd{12.19}}\\
\bottomrule
\end{tabular}}
\end{table}

To examine how CurveK adapts to changing workload composition, we inspect its selected draft lengths across the trace phases (\cref{fig:mixed-phase-boundary,app:mixed-phase-diagnostic}). It selects longer drafts during math- and code-heavy phases and shorter drafts during dialogue- and long-context-heavy phases, mirroring the differences in accepted depth across these phases.

\noindent\textbf{Online arrival-rate and SLO evaluation.}
Beyond controlled concurrency, practical serving faces fluctuating request arrival rates and per-request latency SLOs. Because CurveK maintains one state per active request, evicts completed requests, and recomputes its curve from the currently active set at every step, it tracks changing load without resetting a batch-level history. We replay the mixed-workload trace on LLaMA-3.1-8B + EAGLE-3 (one A100 GPU per method, up to 128 concurrent requests) under random streaming arrivals across nine rates from \(3\) to \(14\)\,req/s, keeping CurveK's default controller settings unchanged. From streaming responses, we measure time to first token (TTFT) and each request's average time per output token (TPOT), and require a request to satisfy both bounds under a \emph{Tight} SLO (\(\text{TTFT}\le 1\text{\,s}\), \(\text{TPOT}\le 2t_0\approx 22.8\text{\,ms}\)) or a \emph{Loose} SLO (\(\text{TTFT}\le 2\text{\,s}\), \(\text{TPOT}\le 4t_0\approx 45.5\text{\,ms}\)), where \(t_0\) is the median single-request vanilla TPOT. \Cref{tab:slo-summary} summarizes the results (full nine-rate sweep in \cref{app:slo-evaluation}). Under the Tight SLO, CurveK sustains \(\ge 90\%\) attainment up to \(10\)\,req/s (versus \(7.5\)\,req/s for vanilla and fixed \(k=5\), and \(9\)\,req/s for OTF, TurboSpec, and Nightjar, tying BanditSpec), and achieves the highest Tight-SLO attainment at \(12\)\,req/s (\(61.7\%\) versus \(53.7\%\) for the next best method, OTF). Under the Loose SLO, CurveK sustains \(\ge 90\%\) attainment up to \(12\)\,req/s, ahead of all four adaptive baselines (\(11\)\,req/s) and matching vanilla.

\begin{table}[!htbp]
\centering
\caption{\textbf{Online arrival-rate and SLO summary on the mixed-workload serving trace.} LLaMA-3.1-8B + EAGLE-3 on a single A100 GPU with up to 128 concurrent requests under random arrivals (3--14\,req/s); CurveK keeps its default controller settings (\(\beta=0.5\), \(c_r=0.08\), \(K=7\)). Tight SLO requires \(\text{TTFT}\le 1\text{\,s}\) and \(\text{TPOT}\le 2t_0\) (\(\approx 22.8\text{\,ms}\)); Loose SLO requires \(\text{TTFT}\le 2\text{\,s}\) and \(\text{TPOT}\le 4t_0\) (\(\approx 45.5\text{\,ms}\)), where \(t_0\) is the median single-request vanilla TPOT. Highest-rate rows require \(\ge 90\%\) attainment at that rate and all lower tested rates. \textbf{Bold} marks the best value (including ties); \underline{underline} marks the second best. Full 9-rate sweep in \cref{tab:slo-full-sweep}.}
\label{tab:slo-summary}
\footnotesize
\setlength{\tabcolsep}{4pt}
\renewcommand{\arraystretch}{1.12}
\resizebox{\linewidth}{!}{%
\begin{tabular}{@{}llrrrrrrr@{}}
\toprule
Measure & SLO & Vanilla & Fixed \(k{=}5\) & OTF & TurboSpec & BanditSpec & Nightjar & CurveK\\
\midrule
Highest rate (req/s), \(\ge 90\%\) attainment & Tight & 7.5 & 7.5 & \underline{9} & \underline{9} & \textbf{10} & \underline{9} & \cellcolor{DynBest}\textbf{10}\\
Highest rate (req/s), \(\ge 90\%\) attainment & Loose & \textbf{12} & 10 & \underline{11} & \underline{11} & \underline{11} & \underline{11} & \cellcolor{DynBest}\textbf{12}\\
Attainment at 12\,req/s (\%) & Tight & 27.5 & 17.5 & \underline{53.7} & 48.9 & 32.6 & 18.6 & \cellcolor{DynBest}\textbf{61.7}\\
Attainment at 12\,req/s (\%) & Loose & \cellcolor{DynBest}\textbf{92.2} & 47.8 & 89.3 & 86.3 & 76.8 & 64.9 & \underline{91.4}\\
\bottomrule
\end{tabular}}
\end{table}

\subsection{Mechanism and Estimator Evidence}

\begin{table}[!thbp]
\centering
\caption{\textbf{Length-selection and estimator ablations.} LLaMA-3.1-8B (L-) and Qwen3-8B (Q-) with EAGLE-3 drafters on A100 at \(B=32\), \(K=7\), greedy decoding (\(T=0\)), and \(c_r=0.08\); mean\(\pm\)std throughput over three seeds (tok/s). Group (a) compares length-selection and acceptance-estimation signals (controlled estimator ablation with the cost model and selection rule held fixed); group (b) ablates the estimator form. The CurveK column is shared by both groups. \textbf{Bold} (blue) marks the highest mean; \underline{underline} marks the best alternative within each group.}
\label{tab:estimator-input-main}
\scriptsize
\setlength{\tabcolsep}{2.5pt}
\renewcommand{\arraystretch}{1.12}
\resizebox{0.95\linewidth}{!}{%
\begin{tabular}{@{}l*{3}{C{62pt}}|*{2}{C{62pt}}|C{56pt}@{}}
\toprule
\multirow{2}{*}{Setting} & \multicolumn{3}{c|}{\textbf{(a) Length selection and acceptance estimation}} & \multicolumn{2}{c|}{\textbf{(b) Estimator form}} & \multirow{2}{*}{CurveK}\\
\cmidrule(lr){2-4}\cmidrule(lr){5-6}
 & DirectDepth & Confidence & MeanDepth-K & History seq. & w/o continuation & \\
\midrule
L-GSM8K & \mbox{2627.2\sd{20.8}} & \mbox{2445.7\sd{123.8}} & \mbox{\underline{2674.2}\sd{53.7}} & \mbox{2478.1\sd{7.0}} & \mbox{\underline{2573.6}\sd{83.1}} & \cellcolor{DynBest}\mbox{\textbf{2821.5}\sd{122.6}}\\
L-HumanEval & \mbox{2416.6\sd{76.9}} & \mbox{2118.1\sd{63.2}} & \mbox{\underline{2483.8}\sd{68.0}} & \mbox{2378.0\sd{62.7}} & \mbox{\underline{2403.9}\sd{170.2}} & \cellcolor{DynBest}\mbox{\textbf{2656.0}\sd{135.5}}\\
L-SpecMix & \mbox{2109.3\sd{29.6}} & \mbox{1964.0\sd{99.5}} & \mbox{\underline{2139.1}\sd{31.3}} & \mbox{2075.0\sd{7.3}} & \mbox{\underline{2080.2}\sd{73.5}} & \cellcolor{DynBest}\mbox{\textbf{2275.1}\sd{11.8}}\\
Q-GSM8K & \mbox{\underline{2836.6}\sd{7.2}} & \mbox{2735.5\sd{97.9}} & \mbox{2820.3\sd{9.4}} & \mbox{2679.8\sd{10.2}} & \mbox{\underline{2839.2}\sd{96.8}} & \cellcolor{DynBest}\mbox{\textbf{3107.5}\sd{17.1}}\\
Q-HumanEval & \mbox{\underline{2538.0}\sd{10.1}} & \mbox{2345.3\sd{54.2}} & \mbox{2521.1\sd{33.6}} & \mbox{2380.1\sd{7.6}} & \mbox{\underline{2427.3}\sd{19.7}} & \cellcolor{DynBest}\mbox{\textbf{2672.0}\sd{12.5}}\\
Q-SpecMix & \mbox{2430.4\sd{7.1}} & \mbox{2347.3\sd{11.4}} & \mbox{\underline{2456.4}\sd{23.5}} & \mbox{2341.0\sd{3.5}} & \mbox{\underline{2379.9}\sd{12.9}} & \cellcolor{DynBest}\mbox{\textbf{2600.8}\sd{8.7}}\\
\bottomrule
\end{tabular}}
\end{table}

\noindent\textbf{Throughput-based selection.}
We first test whether estimating the throughput curve improves upon selecting directly from the average accepted depth. DirectDepth shares CurveK's depth updates but chooses a length based on their mean, whereas CurveK instead estimates the throughput curve and selects its peak. CurveK achieves higher mean throughput across all six settings in \cref{tab:estimator-input-main}(a) and in both additional comparisons in \cref{app:direct-depth}, supporting our claim about curve-based length selection.

\noindent\textbf{Controlled acceptance-estimator ablation.}
\Cref{tab:estimator-input-main}(a) also isolates how the acceptance signal affects throughput while keeping the cost model and selection rule fixed. The \emph{Confidence} variant is a controlled estimator ablation that forms per-position acceptance products from draft-model softmax confidences as in AdaSpec \citep{huang2026adaspec}; unlike a full AdaSpec deployment---which stops during drafting and couples length control to SLO-aware scheduling, making it complementary to CurveK's pre-draft shared-length decision---this ablation isolates the acceptance signal itself (\cref{app:adaspec}). \emph{MeanDepth-K} uses the same verifier feedback and depth states as CurveK, but averages request depths before truncating at each candidate length. CurveK outperforms MeanDepth-K by \(6.8\%\) and the confidence-product estimator by \(15.8\%\) on average across all six settings, showing the value of candidate-specific aggregation of request-level verifier feedback.

\noindent\textbf{Estimator design.}
We next examine how CurveK updates the accepted depths used to construct the throughput curve. In \cref{tab:estimator-input-main}(b), keeping a per-position acceptance history (\emph{History seq.}) reduces throughput by \(12.4\%\) on average relative to CurveK's scalar EWMA depth state. Removing the one-step continuation update (\emph{w/o continuation}) lowers throughput in all six settings, with CurveK \(9.7\%\) higher on average (\cref{app:estimator-form-ablation}). A per-request censored geometric model also underperforms CurveK across all three LLaMA workloads, where CurveK is \(11.3\%\) higher on average (\cref{app:censored-estimator}). Together, these results support the simple smoothed depth with the one-step continuation update.

\begin{figure}[!htbp]
\centering
\includegraphics[width=0.45\linewidth,trim=0 8bp 0 0,clip]{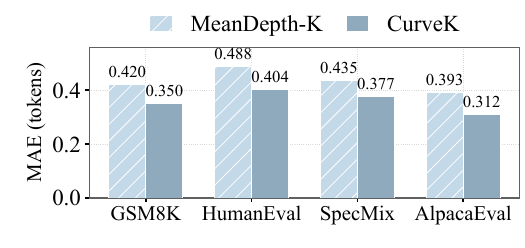}
\caption{\textbf{Next-step accepted-depth mean absolute error (MAE).} LLaMA-3.3-70B + EAGLE-3 on A100 at \(B=32\), greedy decoding (\(T=0\)), \(c_r=0.1\), and \(\beta=0.5\); lower is better (\cref{tab:next-step-prediction}).}
\label{fig:next-step-mae-main}
\end{figure}

\noindent\textbf{Next-step prediction.}
We then test whether past verifier feedback helps predict acceptance in the next step. Before verification, CurveK predicts the average number of draft tokens that will be accepted at the chosen length; we compare this prediction with the subsequently observed count. \Cref{fig:next-step-mae-main} shows lower mean absolute error than MeanDepth-K on all four workloads, supporting the use of past feedback to predict next-step acceptance (\cref{app:next-step-prediction}).

\noindent\textbf{Smoothing.}
Finally, we vary the EWMA coefficient \(\beta\), which controls how strongly each depth update responds to the latest verifier feedback. \Cref{tab:prediction-smoothing-main} shows that the best coefficient varies across settings, while the default \(\beta=0.5\) remains competitive.

\begin{table}[!htbp]
\centering
\caption{\textbf{EWMA \(\beta\) sensitivity.} LLaMA-3.1-8B (L-) and Qwen3-8B (Q-) with EAGLE-3 on A100 at \(B=32\), \(K=7\), greedy decoding (\(T=0\)), and \(c_r=0.08\); mean\(\pm\)std throughput over three seeds (tok/s). \textbf{Bold} (shaded) marks the highest mean per row.}
\label{tab:prediction-smoothing-main}
\footnotesize
\setlength{\tabcolsep}{6pt}
\renewcommand{\arraystretch}{1.12}
\begin{tabular}{@{}l*{5}{c}@{}}
\toprule
Setting & \(\beta=0.1\) & \(\beta=0.3\) & \(\beta=0.5\) & \(\beta=0.7\) & \(\beta=0.9\)\\
\midrule
L-GSM8K & \mbox{2794.41\sd{72.5}} & \mbox{2846.13\sd{78.7}} & \mbox{2821.5\sd{122.6}} & \cellcolor{DiagCellB}\mbox{\textbf{2923.30}\sd{118.51}} & \mbox{2721.04\sd{124.1}} \\
L-HumanEval & \mbox{2315.92\sd{109.7}} & \cellcolor{DiagCellB}\mbox{\textbf{2698.75}\sd{89.2}} & \mbox{2656.0\sd{135.5}} & \mbox{2662.25\sd{98.6}} & \mbox{2535.30\sd{100.9}} \\
L-SpecMix & \mbox{2108.46\sd{27.6}} & \mbox{2136.58\sd{16.1}} & \cellcolor{DiagCellB}\mbox{\textbf{2275.1}\sd{11.8}} & \mbox{2154.99\sd{21.3}} & \mbox{2093.43\sd{16.1}} \\
Q-GSM8K & \mbox{2914.53\sd{17.2}} & \mbox{3009.56\sd{15.0}} & \cellcolor{DiagCellB}\mbox{\textbf{3107.5}\sd{17.1}} & \mbox{3048.92\sd{21.3}} & \mbox{2867.97\sd{19.8}} \\
Q-HumanEval & \mbox{2620.71\sd{21.6}} & \mbox{2656.47\sd{53.1}} & \mbox{2672.0\sd{12.5}} & \cellcolor{DiagCellB}\mbox{\textbf{2710.16}\sd{57.8}} & \mbox{2561.98\sd{36.5}} \\
Q-SpecMix & \mbox{2450.93\sd{22.2}} & \mbox{2491.81\sd{10.1}} & \cellcolor{DiagCellB}\mbox{\textbf{2600.8}\sd{8.7}} & \mbox{2581.38\sd{14.2}} & \mbox{2426.82\sd{36.1}} \\
\bottomrule
\end{tabular}
\end{table}
\FloatBarrier

\subsection{Throughput Quality of Draft-Length Decisions}
\label{sec:oracle-evidence}
\begin{figure}[!t]
\centering
  \includegraphics[width=0.96\linewidth]{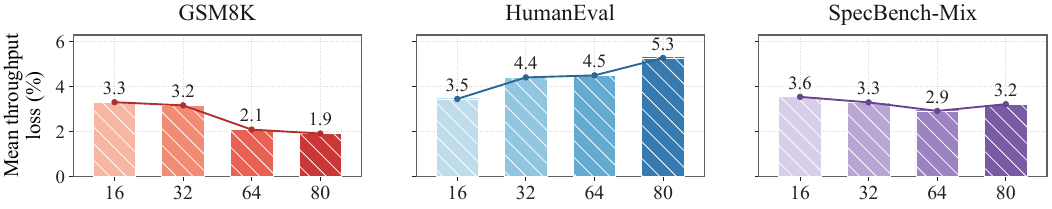}
  \caption{\textbf{Throughput quality of CurveK's draft-length decisions.}
  LLaMA-3.1-8B + EAGLE-3 on A100 (\(T=0\), \(K=7\), \(c_r=0.08\), \(\beta=0.5\)). Oracle-relative throughput loss, \(\smash{1-R_{\mathrm{oracle}}(k_{\mathrm{CurveK}})/\max_k R_{\mathrm{oracle}}(k)}\), averaged over steps for each workload--batch setting (\cref{tab:true-l-bscale-full}).}
  \label{fig:verifier-throughput-curve-evidence}
\end{figure}

The next-step analysis shows that past verifier feedback helps predict acceptance, but prediction errors need not lead to poor draft-length choices. We therefore evaluate how much modeled throughput is lost when CurveK selects a length using its estimated curve. At each step, we first record the length selected by CurveK from preceding feedback, then verify a full draft of length \(K=7\). The observed accepted depths let us compute throughput across all candidate lengths under the profiled cost model and compare CurveK's selection with the best candidate (\cref{app:verifier-throughput-curve-evaluation}). Across three workloads and four batch sizes (\(B\in\{16,32,64,80\}\)), the selected lengths retain \(94.7\%\)--\(98.1\%\) of the oracle-best throughput on average within each setting (\cref{fig:verifier-throughput-curve-evidence}). Additional censored-feedback replay and measured step-cost validation appear in \cref{app:censored-oracle-replay,app:measured-cost}.

\begin{figure}[!t]
\centering
\includegraphics[width=0.42\linewidth]{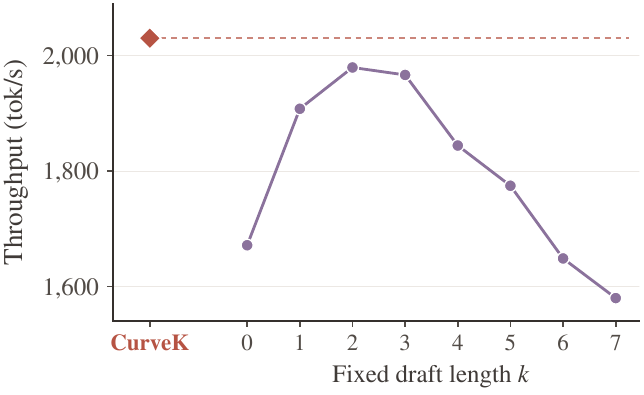}
\caption{\textbf{Mean end-to-end throughput across the 42 settings in \cref{tab:main-t0,tab:main-t1}.} LLaMA-3.1-8B + EAGLE-3 on A100 across greedy and sampling decoding; \(k=0\) denotes vanilla decoding.}
\label{fig:mean-static-comparison}
\end{figure}

We also compare measured end-to-end throughput against every fixed draft length across the 42 greedy and sampling settings in \cref{app:full-throughput-tables} (\cref{fig:mean-static-comparison}). Although the best fixed length varies with workload, batch size, and decoding mode and cannot be known in advance for an unseen serving setting, CurveK achieves higher average throughput than every fixed draft length across the evaluated settings.

We then examine two situations that can make length selection more difficult. First, when the best length offers a larger throughput advantage over the alternatives, choosing another length incurs a greater loss. CurveK retains high throughput on these steps, with a larger advantage over a rule based only on the first-position acceptance rate than across all steps (\cref{app:oracle-peak-margin}). Second, changes in the best length may make past feedback less useful for the next decision. On steps where the best length changes, CurveK retains \(96.21\%\) of the oracle-best throughput on average, compared with \(97.68\%\) when it stays unchanged (\cref{app:oracle-tracking}). Selection therefore remains effective on these steps, although retained throughput is slightly lower.

\section{Conclusion}
\label{sec:conclusion}

In this work, we studied online draft-length selection for batched speculative decoding. We showed that scalar acceptance summaries can render different throughput curves and preferred draft lengths indistinguishable, which motivates estimating the batch throughput curve to guide length selection. \CurveKName estimates this curve from the accepted depths returned by the verifier, thereby preserving request-level information while keeping the drafter and verifier unchanged. Together, throughput comparisons, ablations, and verifier-trace analyses indicate that candidate-specific curve estimation provides an effective basis for online draft-length control.

% Conference statements are outside the main-text page limit.
% \clearpage
\subsection*{AI use statement}
Generative AI tools were used to assist with literature search, drafting and revising portions of the manuscript, and formatting. The authors take responsibility for the final content of the paper.

\subsection*{Ethics statement}
This work studies inference scheduling using public benchmarks and publicly available models and drafters. It does not involve human-subject studies, private data collection, or decisions about individuals. Improving inference efficiency can reduce serving costs, including the costs of undesirable downstream uses. The work does not introduce new generative capabilities or release a new model or dataset.

\subsection*{Reproducibility statement}
The method and evaluation protocol are described in \cref{sec:method,sec:experiments}. Formal assumptions and proofs are provided in \cref{app:curve-proofs,app:theory-details}. Algorithm pseudocode and implementation details appear in \cref{app:algorithm,app:deployment-details}; the serving setup, cost-ratio calibration, baseline configurations, and oracle-evaluation protocol are documented in \cref{app:serving-setup,app:cr,app:baselines,app:verifier-throughput-curve-evaluation}. Code is publicly available at \url{https://github.com/Alibaba-VELLDEPTH/CurveK}.

\bibliographystyle{iclr2027_conference}
\bibliography{references}

\clearpage
\appendix
\crefalias{section}{appendix}
\crefalias{subsection}{appendix}
\crefalias{subsubsection}{appendix}
\startcontents[appendices]
\section*{Appendix Contents}
\begingroup
\titlecontents{section}[2.0em]{\vspace{0.18em}\color{NRCBrown}\small\bfseries}{\contentslabel{2.0em}}{}{\hfill\contentspage}
\titlecontents{subsection}[4.4em]{\vspace{0.01em}\color{NRCBrown}\footnotesize}{\contentslabel{2.4em}}{}{\titlerule*[0.5pc]{.}\contentspage}
\titlecontents{subsubsection}[7.0em]{\vspace{0.01em}\color{NRCBrown}\scriptsize}{\contentslabel{2.8em}}{}{\titlerule*[0.5pc]{.}\contentspage}
\printcontents[appendices]{}{1}{\setcounter{tocdepth}{3}}
\endgroup
\clearpage

\section{Additional Empirical Results}
\label{app:empirical-results}

\subsection{Serving and Measurement Setup}
\label{app:serving-setup}

All speculative-decoding methods use the same vLLM V1 batched serving path, with the draft-length rule as the changing component. Vanilla uses the target model without speculation. For the references in \cref{tab:dynamic-main}, Standard SD uses a fixed draft length of \(k=5\) for the LLaMA targets and \(k=8\) for Qwen. \Cref{tab:serving-setup} summarizes the 8B serving setup. The 70B extension uses LLaMA-3.3-70B with its EAGLE-3 drafter, \(B=32\), \(K=7\), greedy decoding, and TP=4 for both target and drafter on A100 and H20. Within each platform, all methods share the target--drafter pair, batch size, maximum draft length, temperature, workloads, seeds, and timing boundary; independently tuned configurations are fixed across workloads.

\begin{table}[!htbp]
\centering
\caption{Serving and measurement setup for the 8B evaluations.}
\label{tab:serving-setup}
\small
\setlength{\tabcolsep}{5pt}
\renewcommand{\arraystretch}{1.08}
\begin{tabular}{p{0.24\linewidth}p{0.68\linewidth}}
\toprule
Item & Setting \\
\midrule
Serving engine & vLLM V1, version 0.11.0, with the same batched serving path for all methods. \\
Hardware & A single A100/H20 GPU for each evaluation. \\
Precision and limits & bfloat16; maximum model length 4096; \(K=7\) for dynamic controllers. Single-workload evaluations use maximum generation length 1024; the mixed-workload trace uses 512. \\
Target and drafter pairs & We use EAGLE-family drafter--target pairs for reproducibility: LLaMA-3.1-8B-Instruct with an EAGLE-3 LLaMA drafter \citep{li2025eagle}, and Qwen3-8B with a Qwen EAGLE-3 drafter. \\
Workload sizes & GSM8K: 1024 prompts; HumanEval: 164 prompts; SpecBench-Mix: 688 prompts; AlpacaEval: 805 prompts; mixed-workload trace: 4,080 prompts. \\
Decoding & Greedy decoding uses \(T=0\); sampling uses \(T=1.0\). \\
Warmup and timing & Throughput is the total output-token count divided by the wall-clock duration of the timed llm.generate() call, including prefill, decoding, and runtime overhead within the call. Model initialization and 16 separate warmup prompts are excluded. \\
Cost profiling & \(c_r=0.08\) is obtained from the forward-time profiling protocol in \cref{app:cr} and is held fixed during online decoding. \\
\bottomrule
\end{tabular}
\end{table}

\paragraph{SpecBench-Mix construction.}
SpecBench-Mix is a mixed serving workload built from Spec-Bench prompts \citep{xia2024unlocking}. We use eight task groups: coding, math reasoning, question answering, dialogue/MT-Bench, retrieval-augmented generation, summarization, translation, and writing. The workload balances these task groups with at most 128 prompts per group, then shuffles requests before batched serving.

We additionally report the 70B results on AlpacaEval in \cref{tab:70b-alpacaeval}, using the same serving setup and configurations as the corresponding comparisons in \cref{tab:dynamic-main}. CurveK achieves the highest mean throughput on H20, while TurboSpec performs best on A100.

\begin{table}[tbp]
\centering
\caption{\textbf{AlpacaEval throughput with LLaMA-3.3-70B and EAGLE-3.} TP=4, \(B=32\), \(K=7\), greedy decoding (\(T=0\)); mean\(\pm\)std over three seeds (tok/s). \textbf{Bold} (blue) marks the highest mean; \underline{underline} marks the second highest.}
\label{tab:70b-alpacaeval}
\small
\setlength{\tabcolsep}{4pt}
\begin{tabular}{lccccc}
\toprule
GPU & BanditSpec & TurboSpec & OTF & Nightjar & CurveK\\
\midrule
A100 & \mbox{1184.61\sd{14.79}} & \cellcolor{DynBest}\mbox{\textbf{1272.96}\sd{11.72}} & \mbox{1211.99\sd{17.93}} & \mbox{1211.39\sd{103.97}} & \mbox{\underline{1240.54}\sd{6.50}}\\
H20 & \mbox{1459.80\sd{48.10}} & \mbox{1351.24\sd{17.60}} & \mbox{\underline{1478.30}\sd{31.70}} & \mbox{1407.35\sd{15.35}} & \cellcolor{DynBest}\mbox{\textbf{1642.00}\sd{41.20}}\\
\bottomrule
\end{tabular}
\end{table}

\subsection{Full Main Throughput Tables}
\label{app:full-throughput-tables}

\Cref{tab:main-t0,tab:main-t1} provide the full greedy and sampling throughput values behind the static-\(k\) reference in \cref{fig:batch-k-drift} (21 workload--batch settings per decoding mode). The \(\smash{k^\star}\) column is a \textit{hindsight} reference: it picks the best fixed depth after a full seven-length sweep for each workload, batch size, and decoding setting.

Across the 21 settings per decoding mode, CurveK matches the per-setting hindsight-best fixed length closely without running any offline sweep: mean throughput is \(+0.41\%\) relative to the per-setting best fixed length under greedy decoding (ahead in \(14/21\) settings) and \(-0.76\%\) under sampling (ahead in \(8/21\)). Compared against the best single fixed length across all evaluated settings (\(k=3\) under greedy decoding and \(k=2\) under sampling), CurveK improves mean throughput by \(2.37\%\) (ahead in \(17/21\) settings) and \(1.97\%\) (ahead in \(15/21\) settings), respectively.

These evaluations also \textbf{show the throughput cost of an unsuitable draft length}. Because the best fixed length shifts across settings (for example, on GSM8K under greedy decoding it is \(k=4\) at \(B=8\) and \(k=2\) at \(B=64\), and using either at the other batch size loses \(9\)--\(10\%\)), the worst fixed length reduces throughput by a median of \(17.7\%\) under greedy decoding and \(18.5\%\) under sampling relative to the per-setting best. Even the best global fixed lengths incur losses of up to \(6.9\%\) and \(9.3\%\) in individual settings.

\begin{table}[tbp]
\centering
\caption{\textbf{Full LLaMA-3.1-8B + EAGLE-3 greedy-decoding (\(T=0\)) throughput across fixed \(k\in\{1,\ldots,7\}\) and CurveK.} Single A100 GPU, \(K=7\), \(c_r=0.08\), mean\(\pm\)std over three seeds (tok/s). Bold blue highlights the per-setting hindsight-best fixed length \(k^\star\); \(\Delta\%\) reports CurveK relative to \(k^\star\) (blue: CurveK \(\ge k^\star\); muted red: CurveK \(< k^\star\)).}
\label{tab:main-t0}
\fontsize{7.8}{9.8}\selectfont
\setlength{\tabcolsep}{2.2pt}
\renewcommand{\arraystretch}{1.16}
\renewcommand{\sd}[1]{\textcolor{SDGray}{\raisebox{-0.5pt}{\fontsize{5.6}{6}\selectfont\(\pm\)#1}}}
\begin{tabular}{@{}l|lrrrrrrrrrcl@{}}
\toprule
 &  & \multicolumn{9}{c}{Throughput (tokens/sec)} & \multicolumn{2}{c}{}\\
\cmidrule(lr){3-11}
\multicolumn{1}{c}{Workload} & \multicolumn{1}{c}{$B$} & \multicolumn{1}{c}{Vanilla} & \multicolumn{1}{c}{$k{=}1$} & \multicolumn{1}{c}{$k{=}2$} & \multicolumn{1}{c}{$k{=}3$} & \multicolumn{1}{c}{$k{=}4$} & \multicolumn{1}{c}{$k{=}5$} & \multicolumn{1}{c}{$k{=}6$} & \multicolumn{1}{c}{$k{=}7$} & \multicolumn{1}{c}{\textbf{CurveK}} & \multicolumn{1}{c}{$k^{\star}$} & \multicolumn{1}{c}{{\mathversion{normal}$\Delta$}\%}\\
\midrule
GSM8K & 4 & \mbox{343.0\sd{0.3}} & \mbox{504.9\sd{1.9}} & \mbox{554.4\sd{1.9}} & \cellcolor{StaticBestCell}\mbox{\textbf{586.8}\sd{0.6}} & \mbox{560.6\sd{1.8}} & \mbox{555.2\sd{2.4}} & \mbox{541.6\sd{2.4}} & \mbox{516.6\sd{2.4}} & \cellcolor{CurvekGainA}\mbox{\textbf{590.4}\sd{2.1}} & 3 & \textcolor{GainText}{\textbf{+0.6\%}} \\
GSM8K & 8 & \mbox{665.2\sd{0.2}} & \mbox{947.1\sd{2.7}} & \mbox{988.9\sd{7.7}} & \mbox{1045.3\sd{3.3}} & \cellcolor{StaticBestCell}\mbox{\textbf{1095.3}\sd{9.1}} & \mbox{988.0\sd{12.8}} & \mbox{954.3\sd{5.8}} & \mbox{925.1\sd{7.0}} & \cellcolor{CurvekGainA}\mbox{\textbf{1125.3}\sd{5.9}} & 4 & \textcolor{GainText}{\textbf{+2.7\%}} \\
GSM8K & 16 & \mbox{1192.3\sd{32.0}} & \mbox{1583.8\sd{12.6}} & \mbox{1684.7\sd{8.6}} & \cellcolor{StaticBestCell}\mbox{\textbf{1761.2}\sd{18.9}} & \mbox{1713.3\sd{33.0}} & \mbox{1705.2\sd{15.1}} & \mbox{1666.1\sd{7.9}} & \mbox{1617.5\sd{17.5}} & \cellcolor{CurvekGainA}\mbox{\textbf{1793.8}\sd{29.2}} & 3 & \textcolor{GainText}{\textbf{+1.9\%}} \\
GSM8K & 32 & \mbox{1959.8\sd{36.8}} & \mbox{2451.4\sd{71.7}} & \mbox{2752.8\sd{44.2}} & \cellcolor{StaticBestCell}\mbox{\textbf{2802.6}\sd{72.4}} & \mbox{2632.6\sd{39.9}} & \mbox{2471.9\sd{44.6}} & \mbox{2380.3\sd{46.7}} & \mbox{2305.9\sd{63.8}} & \cellcolor{CurvekGainA}\mbox{\textbf{2821.5}\sd{122.6}} & 3 & \textcolor{GainText}{\textbf{+0.7\%}} \\
GSM8K & 64 & \mbox{3019.3\sd{193.0}} & \mbox{3654.7\sd{94.7}} & \cellcolor{StaticBestCell}\mbox{\textbf{3771.3}\sd{11.9}} & \mbox{3641.3\sd{141.3}} & \mbox{3428.0\sd{66.3}} & \mbox{3203.4\sd{52.0}} & \mbox{2869.9\sd{66.4}} & \mbox{2669.8\sd{7.5}} & \cellcolor{CurvekGainA}\mbox{\textbf{3794.6}\sd{22.0}} & 2 & \textcolor{GainText}{\textbf{+0.6\%}} \\
GSM8K & 80 & \mbox{3384.0\sd{141.3}} & \mbox{3788.2\sd{190.6}} & \cellcolor{StaticBestCell}\mbox{\textbf{3859.0}\sd{95.8}} & \mbox{3693.5\sd{86.7}} & \mbox{3470.9\sd{106.4}} & \mbox{3290.6\sd{64.4}} & \mbox{2925.8\sd{38.9}} & \mbox{2799.0\sd{74.5}} & \mbox{\textcolor{LossText}{\textbf{3841.6}}\sd{159.0}} & 2 & \textcolor{LossText}{\textbf{-0.5\%}} \\
\addlinespace[2pt]
HumanEval & 4 & \mbox{339.6\sd{2.0}} & \mbox{508.0\sd{2.6}} & \mbox{571.6\sd{1.9}} & \cellcolor{StaticBestCell}\mbox{\textbf{616.7}\sd{5.8}} & \mbox{598.0\sd{0.9}} & \mbox{595.9\sd{9.8}} & \mbox{588.3\sd{3.1}} & \mbox{570.3\sd{1.7}} & \cellcolor{CurvekGainA}\mbox{\textbf{643.7}\sd{4.1}} & 3 & \textcolor{GainText}{\textbf{+4.4\%}} \\
HumanEval & 8 & \mbox{639.9\sd{6.7}} & \mbox{940.9\sd{7.8}} & \mbox{1005.1\sd{14.1}} & \mbox{1079.0\sd{10.6}} & \cellcolor{StaticBestCell}\mbox{\textbf{1159.5}\sd{8.8}} & \mbox{1057.7\sd{6.4}} & \mbox{1035.5\sd{7.2}} & \mbox{1016.4\sd{13.8}} & \cellcolor{CurvekGainA}\mbox{\textbf{1185.9}\sd{10.8}} & 4 & \textcolor{GainText}{\textbf{+2.3\%}} \\
HumanEval & 16 & \mbox{1097.6\sd{35.5}} & \mbox{1482.4\sd{47.1}} & \mbox{1658.4\sd{43.8}} & \cellcolor{StaticBestCell}\mbox{\textbf{1808.2}\sd{7.7}} & \mbox{1747.1\sd{17.1}} & \mbox{1787.1\sd{11.4}} & \mbox{1736.1\sd{20.7}} & \mbox{1668.3\sd{65.8}} & \cellcolor{CurvekGainA}\mbox{\textbf{1859.2}\sd{49.4}} & 3 & \textcolor{GainText}{\textbf{+2.8\%}} \\
HumanEval & 32 & \mbox{1688.5\sd{126.9}} & \mbox{2105.3\sd{25.6}} & \mbox{2465.9\sd{155.4}} & \cellcolor{StaticBestCell}\mbox{\textbf{2549.6}\sd{83.8}} & \mbox{2497.7\sd{58.2}} & \mbox{2416.2\sd{70.5}} & \mbox{2412.1\sd{118.2}} & \mbox{2400.1\sd{49.1}} & \cellcolor{CurvekGainA}\mbox{\textbf{2656.0}\sd{135.5}} & 3 & \textcolor{GainText}{\textbf{+4.2\%}} \\
HumanEval & 64 & \mbox{2416.7\sd{216.9}} & \mbox{3112.0\sd{62.5}} & \mbox{3228.6\sd{270.3}} & \cellcolor{StaticBestCell}\mbox{\textbf{3319.3}\sd{75.8}} & \mbox{3067.9\sd{84.8}} & \mbox{3155.1\sd{63.5}} & \mbox{2795.8\sd{65.2}} & \mbox{2670.0\sd{56.2}} & \cellcolor{CurvekGainA}\mbox{\textbf{3327.9}\sd{50.0}} & 3 & \textcolor{GainText}{\textbf{+0.3\%}} \\
HumanEval & 80 & \mbox{2578.1\sd{185.7}} & \mbox{2970.3\sd{101.2}} & \cellcolor{StaticBestCell}\mbox{\textbf{3474.8}\sd{221.7}} & \mbox{3355.4\sd{105.3}} & \mbox{3296.8\sd{58.7}} & \mbox{3232.3\sd{103.0}} & \mbox{2856.8\sd{36.1}} & \mbox{2778.9\sd{174.9}} & \mbox{\textcolor{LossText}{\textbf{3462.4}}\sd{415.0}} & 2 & \textcolor{LossText}{\textbf{-0.4\%}} \\
\addlinespace[2pt]
SpecBench-Mix & 4 & \mbox{336.8\sd{0.7}} & \mbox{468.1\sd{2.0}} & \mbox{506.5\sd{1.5}} & \cellcolor{StaticBestCell}\mbox{\textbf{531.9}\sd{2.4}} & \mbox{510.9\sd{2.1}} & \mbox{504.6\sd{3.3}} & \mbox{493.7\sd{3.0}} & \mbox{473.0\sd{3.2}} & \cellcolor{CurvekGainA}\mbox{\textbf{546.7}\sd{0.7}} & 3 & \textcolor{GainText}{\textbf{+2.8\%}} \\
SpecBench-Mix & 8 & \mbox{635.4\sd{3.5}} & \mbox{860.4\sd{3.7}} & \mbox{888.1\sd{5.3}} & \mbox{929.5\sd{4.5}} & \cellcolor{StaticBestCell}\mbox{\textbf{977.0}\sd{5.1}} & \mbox{886.3\sd{3.3}} & \mbox{856.7\sd{2.7}} & \mbox{840.2\sd{3.0}} & \cellcolor{CurvekGainA}\mbox{\textbf{997.5}\sd{2.4}} & 4 & \textcolor{GainText}{\textbf{+2.1\%}} \\
SpecBench-Mix & 16 & \mbox{1128.9\sd{13.6}} & \mbox{1384.1\sd{5.3}} & \mbox{1449.0\sd{6.3}} & \cellcolor{StaticBestCell}\mbox{\textbf{1523.4}\sd{7.8}} & \mbox{1483.5\sd{8.2}} & \mbox{1479.1\sd{2.4}} & \mbox{1438.0\sd{8.9}} & \mbox{1399.3\sd{3.6}} & \mbox{\textcolor{LossText}{\textbf{1496.2}}\sd{9.7}} & 3 & \textcolor{LossText}{\textbf{-1.8\%}} \\
SpecBench-Mix & 32 & \mbox{1732.3\sd{31.4}} & \mbox{2080.0\sd{37.8}} & \mbox{2227.5\sd{47.7}} & \cellcolor{StaticBestCell}\mbox{\textbf{2281.8}\sd{23.9}} & \mbox{2136.9\sd{23.0}} & \mbox{2060.1\sd{9.7}} & \mbox{2034.3\sd{19.7}} & \mbox{1963.1\sd{13.0}} & \mbox{\textcolor{LossText}{\textbf{2275.1}}\sd{11.8}} & 3 & \textcolor{LossText}{\textbf{-0.3\%}} \\
SpecBench-Mix & 64 & \mbox{2462.6\sd{57.1}} & \mbox{2819.4\sd{47.0}} & \cellcolor{StaticBestCell}\mbox{\textbf{2932.2}\sd{41.8}} & \mbox{2906.9\sd{39.3}} & \mbox{2721.7\sd{44.0}} & \mbox{2600.7\sd{24.2}} & \mbox{2393.4\sd{20.6}} & \mbox{2271.5\sd{17.1}} & \mbox{\textcolor{LossText}{\textbf{2906.7}}\sd{35.4}} & 2 & \textcolor{LossText}{\textbf{-0.9\%}} \\
\addlinespace[2pt]
AlpacaEval & 16 & \mbox{1233.2\sd{7.2}} & \mbox{1510.1\sd{8.1}} & \mbox{1540.5\sd{5.2}} & \cellcolor{StaticBestCell}\mbox{\textbf{1609.1}\sd{10.1}} & \mbox{1542.8\sd{3.6}} & \mbox{1528.4\sd{9.8}} & \mbox{1476.4\sd{6.8}} & \mbox{1434.0\sd{6.3}} & \mbox{\textcolor{LossText}{\textbf{1579.8}}\sd{11.7}} & 3 & \textcolor{LossText}{\textbf{-1.8\%}} \\
AlpacaEval & 32 & \mbox{2058.1\sd{14.6}} & \mbox{2411.7\sd{13.0}} & \mbox{2541.0\sd{15.9}} & \cellcolor{StaticBestCell}\mbox{\textbf{2641.6}\sd{5.8}} & \mbox{2333.4\sd{19.8}} & \mbox{2296.3\sd{11.7}} & \mbox{2212.4\sd{3.4}} & \mbox{2126.1\sd{8.9}} & \cellcolor{CurvekGainA}\mbox{\textbf{2657.2}\sd{30.3}} & 3 & \textcolor{GainText}{\textbf{+0.6\%}} \\
AlpacaEval & 64 & \mbox{3191.0\sd{11.4}} & \mbox{3565.7\sd{10.1}} & \cellcolor{StaticBestCell}\mbox{\textbf{3578.6}\sd{3.2}} & \mbox{3529.0\sd{33.8}} & \mbox{3160.9\sd{40.1}} & \mbox{3002.0\sd{33.6}} & \mbox{2681.0\sd{18.9}} & \mbox{2507.7\sd{22.3}} & \cellcolor{CurvekGainA}\mbox{\textbf{3596.4}\sd{7.4}} & 2 & \textcolor{GainText}{\textbf{+0.5\%}} \\
AlpacaEval & 80 & \mbox{3530.4\sd{24.4}} & \mbox{3700.8\sd{17.7}} & \cellcolor{StaticBestCell}\mbox{\textbf{3874.0}\sd{53.5}} & \mbox{3647.6\sd{17.2}} & \mbox{3222.2\sd{23.0}} & \mbox{3147.5\sd{8.2}} & \mbox{2696.0\sd{23.6}} & \mbox{2625.0\sd{40.4}} & \mbox{\textcolor{LossText}{\textbf{3786.8}}\sd{47.8}} & 2 & \textcolor{LossText}{\textbf{-2.3\%}} \\
\bottomrule
\end{tabular}

\end{table}

\begin{table}[tbp]
\centering
\caption{\textbf{Full LLaMA-3.1-8B + EAGLE-3 sampling (\(T=1.0\)) throughput across fixed \(k\in\{1,\ldots,7\}\) and CurveK.} Single A100 GPU, \(K=7\), \(c_r=0.08\), mean\(\pm\)std over three seeds (tok/s). Formatting and \(\Delta\%\) match \cref{tab:main-t0}.}
\label{tab:main-t1}
\fontsize{7.8}{9.8}\selectfont
\setlength{\tabcolsep}{2.2pt}
\renewcommand{\arraystretch}{1.16}
\renewcommand{\sd}[1]{\textcolor{SDGray}{\raisebox{-0.5pt}{\fontsize{5.6}{6}\selectfont\(\pm\)#1}}}
\begin{tabular}{@{}l|lrrrrrrrrrcl@{}}
\toprule
 &  & \multicolumn{9}{c}{Throughput (tokens/sec, $T{=}1.0$)} & \multicolumn{2}{c}{}\\
\cmidrule(lr){3-11}
\multicolumn{1}{c}{Workload} & \multicolumn{1}{c}{$B$} & \multicolumn{1}{c}{Vanilla} & \multicolumn{1}{c}{$k{=}1$} & \multicolumn{1}{c}{$k{=}2$} & \multicolumn{1}{c}{$k{=}3$} & \multicolumn{1}{c}{$k{=}4$} & \multicolumn{1}{c}{$k{=}5$} & \multicolumn{1}{c}{$k{=}6$} & \multicolumn{1}{c}{$k{=}7$} & \multicolumn{1}{c}{\textbf{CurveK}} & \multicolumn{1}{c}{$k^{\star}$} & \multicolumn{1}{c}{{\mathversion{normal}$\Delta$}\%}\\
\midrule
GSM8K & 4 & \mbox{340.6\sd{0.9}} & \mbox{453.3\sd{9.4}} & \mbox{467.7\sd{6.5}} & \cellcolor{StaticBestCell}\mbox{\textbf{478.6}\sd{15.4}} & \mbox{452.5\sd{8.7}} & \mbox{445.1\sd{6.9}} & \mbox{425.6\sd{13.8}} & \mbox{405.8\sd{9.2}} & \mbox{\textcolor{LossText}{\textbf{469.3}}\sd{12.1}} & 3 & \textcolor{LossText}{\textbf{-1.9\%}} \\
GSM8K & 8 & \mbox{657.8\sd{0.9}} & \mbox{844.9\sd{19.6}} & \mbox{834.2\sd{6.3}} & \mbox{851.2\sd{25.8}} & \cellcolor{StaticBestCell}\mbox{\textbf{868.6}\sd{23.0}} & \mbox{789.3\sd{19.2}} & \mbox{746.1\sd{7.1}} & \mbox{703.6\sd{21.6}} & \mbox{\textcolor{LossText}{\textbf{860.7}}\sd{17.6}} & 4 & \textcolor{LossText}{\textbf{-0.9\%}} \\
GSM8K & 16 & \mbox{1199.7\sd{22.3}} & \mbox{1373.8\sd{51.7}} & \mbox{1388.0\sd{58.8}} & \cellcolor{StaticBestCell}\mbox{\textbf{1435.2}\sd{68.6}} & \mbox{1349.1\sd{71.7}} & \mbox{1342.5\sd{50.7}} & \mbox{1294.5\sd{53.8}} & \mbox{1219.0\sd{70.8}} & \cellcolor{CurvekGainA}\mbox{\textbf{1474.9}\sd{19.0}} & 3 & \textcolor{GainText}{\textbf{+2.8\%}} \\
GSM8K & 32 & \mbox{1886.9\sd{28.8}} & \mbox{2177.0\sd{91.4}} & \cellcolor{StaticBestCell}\mbox{\textbf{2336.5}\sd{61.6}} & \mbox{2315.1\sd{70.4}} & \mbox{1921.9\sd{63.3}} & \mbox{1949.4\sd{65.6}} & \mbox{1770.7\sd{43.7}} & \mbox{1729.7\sd{17.6}} & \mbox{\textcolor{LossText}{\textbf{2275.3}}\sd{72.8}} & 2 & \textcolor{LossText}{\textbf{-2.6\%}} \\
GSM8K & 64 & \mbox{2808.6\sd{26.0}} & \mbox{2915.0\sd{26.1}} & \cellcolor{StaticBestCell}\mbox{\textbf{2944.7}\sd{254.6}} & \mbox{2799.6\sd{79.8}} & \mbox{2483.1\sd{64.0}} & \mbox{2448.6\sd{185.4}} & \mbox{2074.3\sd{42.5}} & \mbox{1975.3\sd{79.1}} & \cellcolor{CurvekGainA}\mbox{\textbf{2984.8}\sd{5.6}} & 2 & \textcolor{GainText}{\textbf{+1.4\%}} \\
GSM8K & 80 & \mbox{3079.4\sd{82.4}} & \cellcolor{StaticBestCell}\mbox{\textbf{3207.0}\sd{219.4}} & \mbox{2987.8\sd{79.0}} & \mbox{2893.8\sd{243.6}} & \mbox{2487.2\sd{66.1}} & \mbox{2335.4\sd{62.8}} & \mbox{2095.1\sd{74.2}} & \mbox{2050.8\sd{110.9}} & \mbox{\textcolor{LossText}{\textbf{3105.1}}\sd{89.7}} & 1 & \textcolor{LossText}{\textbf{-3.2\%}} \\
\addlinespace[2pt]
HumanEval & 4 & \mbox{337.8\sd{0.7}} & \mbox{472.1\sd{4.2}} & \mbox{521.3\sd{4.5}} & \cellcolor{StaticBestCell}\mbox{\textbf{547.1}\sd{5.0}} & \mbox{528.3\sd{10.1}} & \mbox{520.7\sd{7.4}} & \mbox{505.8\sd{6.9}} & \mbox{490.8\sd{10.4}} & \mbox{\textcolor{LossText}{\textbf{535.7}}\sd{4.9}} & 3 & \textcolor{LossText}{\textbf{-2.1\%}} \\
HumanEval & 8 & \mbox{636.6\sd{2.8}} & \mbox{855.0\sd{19.1}} & \mbox{908.0\sd{6.3}} & \mbox{957.0\sd{24.4}} & \cellcolor{StaticBestCell}\mbox{\textbf{1000.6}\sd{27.4}} & \mbox{912.7\sd{22.0}} & \mbox{885.5\sd{22.9}} & \mbox{860.5\sd{16.3}} & \cellcolor{CurvekGainB}\mbox{\textbf{1053.2}\sd{23.7}} & 4 & \textcolor{GainText}{\textbf{+5.3\%}} \\
HumanEval & 16 & \mbox{1102.1\sd{61.5}} & \mbox{1366.0\sd{47.3}} & \mbox{1512.7\sd{30.0}} & \cellcolor{StaticBestCell}\mbox{\textbf{1547.3}\sd{49.3}} & \mbox{1525.0\sd{31.6}} & \mbox{1544.7\sd{13.4}} & \mbox{1509.0\sd{42.7}} & \mbox{1393.1\sd{140.5}} & \cellcolor{CurvekGainA}\mbox{\textbf{1552.5}\sd{37.0}} & 3 & \textcolor{GainText}{\textbf{+0.3\%}} \\
HumanEval & 32 & \mbox{1743.2\sd{56.7}} & \mbox{2166.5\sd{45.2}} & \cellcolor{StaticBestCell}\mbox{\textbf{2180.2}\sd{96.5}} & \mbox{2138.4\sd{317.2}} & \mbox{2115.5\sd{174.6}} & \mbox{2046.1\sd{142.3}} & \mbox{2083.5\sd{10.7}} & \mbox{1971.5\sd{106.9}} & \cellcolor{CurvekGainB}\mbox{\textbf{2351.5}\sd{90.1}} & 2 & \textcolor{GainText}{\textbf{+7.9\%}} \\
HumanEval & 64 & \mbox{2295.1\sd{83.5}} & \mbox{2756.0\sd{94.1}} & \mbox{2843.6\sd{56.2}} & \cellcolor{StaticBestCell}\mbox{\textbf{2945.6}\sd{85.6}} & \mbox{2733.4\sd{197.7}} & \mbox{2594.4\sd{187.9}} & \mbox{2292.2\sd{75.9}} & \mbox{2069.3\sd{67.8}} & \mbox{\textcolor{LossText}{\textbf{2833.6}}\sd{257.6}} & 3 & \textcolor{LossText}{\textbf{-3.8\%}} \\
HumanEval & 80 & \mbox{2532.7\sd{137.0}} & \mbox{2835.0\sd{80.5}} & \cellcolor{StaticBestCell}\mbox{\textbf{3179.0}\sd{112.2}} & \mbox{2723.6\sd{343.1}} & \mbox{2864.7\sd{153.3}} & \mbox{2488.5\sd{496.3}} & \mbox{2440.9\sd{86.9}} & \mbox{2295.3\sd{54.0}} & \mbox{\textcolor{LossText}{\textbf{3051.8}}\sd{133.9}} & 2 & \textcolor{LossText}{\textbf{-4.0\%}} \\
\addlinespace[2pt]
SpecBench-Mix & 4 & \mbox{333.9\sd{0.3}} & \mbox{422.2\sd{5.4}} & \mbox{434.3\sd{5.9}} & \cellcolor{StaticBestCell}\mbox{\textbf{438.3}\sd{4.5}} & \mbox{413.6\sd{14.8}} & \mbox{406.0\sd{3.3}} & \mbox{396.7\sd{10.5}} & \mbox{379.3\sd{3.1}} & \mbox{\textcolor{LossText}{\textbf{435.2}}\sd{9.6}} & 3 & \textcolor{LossText}{\textbf{-0.7\%}} \\
SpecBench-Mix & 8 & \mbox{629.1\sd{3.9}} & \mbox{781.5\sd{10.3}} & \mbox{760.5\sd{9.1}} & \cellcolor{StaticBestCell}\mbox{\textbf{783.8}\sd{13.8}} & \mbox{783.8\sd{25.2}} & \mbox{717.1\sd{11.2}} & \mbox{679.9\sd{9.1}} & \mbox{672.4\sd{24.1}} & \mbox{\textcolor{LossText}{\textbf{769.6}}\sd{14.8}} & 3 & \textcolor{LossText}{\textbf{-1.8\%}} \\
SpecBench-Mix & 16 & \mbox{1112.5\sd{14.3}} & \mbox{1238.3\sd{6.2}} & \mbox{1241.3\sd{28.1}} & \cellcolor{StaticBestCell}\mbox{\textbf{1271.3}\sd{31.7}} & \mbox{1207.5\sd{26.4}} & \mbox{1208.2\sd{26.6}} & \mbox{1115.6\sd{24.3}} & \mbox{1125.5\sd{31.5}} & \cellcolor{CurvekGainA}\mbox{\textbf{1285.4}\sd{14.3}} & 3 & \textcolor{GainText}{\textbf{+1.1\%}} \\
SpecBench-Mix & 32 & \mbox{1751.0\sd{11.2}} & \mbox{1849.2\sd{50.4}} & \cellcolor{StaticBestCell}\mbox{\textbf{1881.3}\sd{40.8}} & \mbox{1865.0\sd{75.2}} & \mbox{1719.8\sd{84.7}} & \mbox{1639.3\sd{77.1}} & \mbox{1645.4\sd{69.8}} & \mbox{1534.0\sd{76.8}} & \mbox{\textcolor{LossText}{\textbf{1863.2}}\sd{17.6}} & 2 & \textcolor{LossText}{\textbf{-1.0\%}} \\
SpecBench-Mix & 64 & \mbox{2468.3\sd{49.4}} & \cellcolor{StaticBestCell}\mbox{\textbf{2429.9}\sd{76.7}} & \mbox{2331.3\sd{36.1}} & \mbox{2305.5\sd{57.0}} & \mbox{2165.8\sd{128.6}} & \mbox{2007.7\sd{26.6}} & \mbox{1818.2\sd{34.1}} & \mbox{1733.8\sd{69.2}} & \cellcolor{CurvekGainA}\mbox{\textbf{2455.3}\sd{81.1}} & 1 & \textcolor{GainText}{\textbf{+1.0\%}} \\
\addlinespace[2pt]
AlpacaEval & 16 & \mbox{1211.4\sd{2.5}} & \cellcolor{StaticBestCell}\mbox{\textbf{1267.7}\sd{19.7}} & \mbox{1218.4\sd{27.4}} & \mbox{1224.3\sd{26.7}} & \mbox{1147.8\sd{37.8}} & \mbox{1116.6\sd{42.8}} & \mbox{1077.0\sd{26.8}} & \mbox{1040.9\sd{27.2}} & \mbox{\textcolor{LossText}{\textbf{1216.0}}\sd{33.3}} & 1 & \textcolor{LossText}{\textbf{-4.1\%}} \\
AlpacaEval & 32 & \mbox{2003.2\sd{6.2}} & \cellcolor{StaticBestCell}\mbox{\textbf{2000.5}\sd{49.3}} & \mbox{1971.8\sd{54.7}} & \mbox{1955.0\sd{53.1}} & \mbox{1724.3\sd{14.9}} & \mbox{1659.3\sd{48.4}} & \mbox{1567.1\sd{60.8}} & \mbox{1516.3\sd{32.6}} & \mbox{\textcolor{LossText}{\textbf{1969.4}}\sd{36.8}} & 1 & \textcolor{LossText}{\textbf{-1.6\%}} \\
AlpacaEval & 64 & \mbox{3056.2\sd{17.4}} & \cellcolor{StaticBestCell}\mbox{\textbf{2885.0}\sd{51.5}} & \mbox{2710.2\sd{52.1}} & \mbox{2580.6\sd{25.6}} & \mbox{2301.0\sd{18.4}} & \mbox{2166.6\sd{31.2}} & \mbox{1885.8\sd{64.9}} & \mbox{1792.1\sd{41.8}} & \mbox{\textcolor{LossText}{\textbf{2793.1}}\sd{41.8}} & 1 & \textcolor{LossText}{\textbf{-3.2\%}} \\
AlpacaEval & 80 & \mbox{3394.6\sd{14.3}} & \cellcolor{StaticBestCell}\mbox{\textbf{2994.8}\sd{63.7}} & \mbox{2939.0\sd{74.0}} & \mbox{2685.2\sd{73.1}} & \mbox{2316.0\sd{89.3}} & \mbox{2237.6\sd{57.7}} & \mbox{1898.5\sd{50.0}} & \mbox{1832.6\sd{66.2}} & \cellcolor{CurvekGainA}\mbox{\textbf{2995.4}\sd{74.4}} & 1 & \textcolor{GainText}{\textbf{0.0\%}} \\
\bottomrule
\end{tabular}

\end{table}

\subsection{Accepted-Depth Estimator Design}
\label{app:estimator-form-ablation}
\label{app:censored-estimator}

We examine two choices in CurveK's estimator: keeping one smoothed depth per request and accounting for possible continuation when a draft is fully accepted. The first comparison replaces the depth state or removes the continuation update. The second compares CurveK with a geometric model that explicitly fits the unobserved continuation.

\paragraph{Depth history and continuation update.}
\Cref{tab:estimator-form-main} tests two variants of the accepted-depth estimator while keeping the same throughput-curve scoring rule, candidate set, and serving path as CurveK. \emph{History seq.} maintains a smoothed acceptance probability at each draft position for each request, instead of using a single smoothed depth to estimate the throughput curve. \emph{w/o continuation} keeps CurveK's depth smoothing and throughput scoring unchanged. When all \(k\) draft tokens are accepted and \(k<K\), it records \(k\) instead of \(k+1\).

\begin{center}
\begin{minipage}{\linewidth}
\centering
\captionsetup{type=table}
\caption{\textbf{Estimator-form ablation on LLaMA-3.1-8B and Qwen3-8B.} Throughput (mean\(\pm\)std over three seeds, tok/s). L-/Q- denote the two targets with their EAGLE-3 drafters on A100 at \(B=32\), greedy decoding (\(T=0\)), \(K=7\), \(\smash{c_r=0.08}\), and \(\beta=0.5\). Gain compares CurveK with the variant without the continuation update; Avg. is the mean across settings. \textbf{Bold} (blue) marks the highest mean; \underline{underline} marks the second highest.}
\label{tab:estimator-form-main}
\small
\setlength{\tabcolsep}{5.0pt}
\begin{tabular}{@{}l*{4}{c}@{}}
\toprule
Setting & History seq. & w/o continuation & CurveK & Gain\\
\midrule
L-GSM8K & \mbox{2478.1\sd{7.0}} & \mbox{\underline{2573.6}\sd{83.1}} & \cellcolor{DynBest}\mbox{\textbf{2821.5}\sd{122.6}} & \(+9.6\%\)\\
L-HumanEval & \mbox{2378.0\sd{62.7}} & \mbox{\underline{2403.9}\sd{170.2}} & \cellcolor{DynBest}\mbox{\textbf{2656.0}\sd{135.5}} & \(+10.5\%\)\\
L-SpecMix & \mbox{2075.0\sd{7.3}} & \mbox{\underline{2080.2}\sd{73.5}} & \cellcolor{DynBest}\mbox{\textbf{2275.1}\sd{11.8}} & \(+9.4\%\)\\
Q-GSM8K & \mbox{2679.8\sd{10.2}} & \mbox{\underline{2839.2}\sd{96.8}} & \cellcolor{DynBest}\mbox{\textbf{3107.5}\sd{17.1}} & \(+9.4\%\)\\
Q-HumanEval & \mbox{2380.1\sd{7.6}} & \mbox{\underline{2427.3}\sd{19.7}} & \cellcolor{DynBest}\mbox{\textbf{2672.0}\sd{12.5}} & \(+10.1\%\)\\
Q-SpecMix & \mbox{2341.0\sd{3.5}} & \mbox{\underline{2379.9}\sd{12.9}} & \cellcolor{DynBest}\mbox{\textbf{2600.8}\sd{8.7}} & \(+9.3\%\)\\
\midrule
Avg. & 2388.7 & \underline{2450.7} & \cellcolor{DynBest}\textbf{2688.8} & \(+9.7\%\)\\
\bottomrule
\end{tabular}
\end{minipage}
\end{center}

CurveK achieves higher mean throughput than both variants in all six settings, improving over the variant without the continuation update by \(9.7\%\) on average. This supports the scalar EWMA estimator with the one-step continuation update used in CurveK.

\FloatBarrier
\paragraph{Censored geometric alternative.}

We compare CurveK with a per-request censored geometric estimator that models the unobserved continuation after a fully accepted draft. For each request, the estimator keeps its most recent 32 accepted-depth observations. Let \(\smash{A_i}\) be the sum of accepted depths and \(\smash{D_i}\) the number of observations ending in rejection. The fitted acceptance parameter and batch position-wise estimate are
\[
a_i=\frac{A_i}{A_i+D_i},
\qquad
\widehat p_j=\frac{1}{B}\sum_{i=1}^{B}a_i^j.
\]
Fully accepted drafts contribute to \(\smash{A_i}\) without adding a rejection to \(\smash{D_i}\). The estimator sums \(\smash{\widehat p_j}\) to obtain the accepted-token benefit and selects the highest-scoring length in \(\{1,\ldots,K\}\) under the same throughput objective as CurveK.

\begin{center}
\begin{minipage}{\linewidth}
\centering
\captionsetup{type=table}
\caption{\textbf{Censored geometric estimation versus CurveK.} LLaMA-3.1-8B + EAGLE-3 on A100 at \(B=32\), \(K=7\), greedy decoding (\(T=0\)), and \(c_r=0.08\). Values are mean\(\pm\)std throughput over three seeds (tok/s); \textbf{bold} (blue) marks the highest mean.}
\label{tab:censored-estimator}
\small
\setlength{\tabcolsep}{6pt}
\begin{tabular}{l*{2}{c}}
\toprule
Workload & Censored geometric MLE & CurveK\\
\midrule
GSM8K & \mbox{2511.39\sd{34.91}} & \cellcolor{DynBest}\mbox{\textbf{2821.5}\sd{122.6}}\\
HumanEval & \mbox{2354.70\sd{133.42}} & \cellcolor{DynBest}\mbox{\textbf{2656.0}\sd{135.5}}\\
SpecMix & \mbox{2092.39\sd{23.03}} & \cellcolor{DynBest}\mbox{\textbf{2275.1}\sd{11.8}}\\
\bottomrule
\end{tabular}
\end{minipage}
\end{center}

\Cref{tab:censored-estimator} reports the comparison using the CurveK results from \cref{tab:dynamic-main}. CurveK achieves higher mean throughput on all three workloads. Together, the comparisons show that the history-based sequence and geometric model do not improve average throughput over CurveK in these settings, while the simple continuation update improves average throughput over omitting it.

\FloatBarrier
\subsection{Direct Depth-Based Length Selection}
\label{app:direct-depth}

We test whether selecting a draft length from the average accepted depth is sufficient, or whether throughput scoring improves the choice. DirectDepth uses the same depth updates as CurveK, but selects the next draft length directly from the mean of the per-request depth estimates. CurveK instead uses these estimates to construct a throughput curve and selects the draft length at its peak. The results in \Cref{tab:direct-depth} show that CurveK achieves higher mean throughput in all eight comparisons, supporting the benefit of throughput-based selection.

\begin{center}
\begin{minipage}{\linewidth}
\centering
\captionsetup{type=table}
\caption{\textbf{Direct depth-based selection versus CurveK.} LLaMA-3.1-8B and Qwen3-8B with EAGLE-3 drafters on A100 at \(B=32\), \(K=7\), greedy decoding (\(T=0\)), and \(c_r=0.08\). Values are mean\(\pm\)std throughput over three seeds (tok/s); \textbf{bold} (blue) marks the highest mean.}
\label{tab:direct-depth}
\small
\setlength{\tabcolsep}{5pt}
\begin{tabular}{ll*{2}{l}}
\toprule
\multicolumn{1}{c}{Model} & \multicolumn{1}{c}{Workload} & \multicolumn{1}{c}{DirectDepth} & \multicolumn{1}{c}{CurveK}\\
\midrule
\multirow{4}{*}{LLaMA-3.1-8B} & GSM8K & \mbox{2627.2\sd{20.8}} & \cellcolor{DynBest}\mbox{\textbf{2821.5}\sd{122.6}}\\
 & HumanEval & \mbox{2416.6\sd{76.9}} & \cellcolor{DynBest}\mbox{\textbf{2656.0}\sd{135.5}}\\
 & SpecMix & \mbox{2109.3\sd{29.6}} & \cellcolor{DynBest}\mbox{\textbf{2275.1}\sd{11.8}}\\
 & AlpacaEval & \mbox{2381.1\sd{7.6}} & \cellcolor{DynBest}\mbox{\textbf{2657.2}\sd{30.3}}\\
\midrule
\multirow{4}{*}{Qwen3-8B} & GSM8K & \mbox{2836.6\sd{7.2}} & \cellcolor{DynBest}\mbox{\textbf{3107.5}\sd{17.1}}\\
 & HumanEval & \mbox{2538.0\sd{10.1}} & \cellcolor{DynBest}\mbox{\textbf{2672.0}\sd{12.5}}\\
 & SpecMix & \mbox{2430.4\sd{7.1}} & \cellcolor{DynBest}\mbox{\textbf{2600.8}\sd{8.7}}\\
 & AlpacaEval & \mbox{2571.8\sd{2.2}} & \cellcolor{DynBest}\mbox{\textbf{2623.9}\sd{64.2}}\\
\bottomrule
\end{tabular}
\end{minipage}
\end{center}

\FloatBarrier
\subsection{Acceptance Estimation and Aggregation Ablation}
\label{app:adaspec}

The acceptance-estimator ablation in \cref{sec:experiments} keeps the same throughput-scoring rule
\[
R(k)=\frac{1+L(k)}{1+k c_r}
\]
and changes how \(L(k)\) is estimated. We compare two ways of estimating acceptance under the same cost model and length-selection rule: draft-confidence products \citep{huang2026adaspec} and verifier-returned accepted depths. Let \(\smash{\mathcal B_t}\) be the active batch and \(\smash{B_t=|\mathcal B_t|}\). MeanDepth-K uses the same accepted-depth EWMA update rule as CurveK, but averages the request depths before candidate-specific truncation:
\[
\bar\mu_t=\frac{1}{B_t}\sum_{i\in\mathcal B_t}\mu_{t,i},
\qquad
\widehat L_{\mathrm{mean}}(k)=\min(k,\bar\mu_t).
\]
CurveK instead uses \(\smash{\widehat L_{\mathrm{CurveK}}(k)=B_t^{-1}\sum_{i\in\mathcal B_t}\min(k,\mu_{t,i})}\). This comparison tests whether truncating each request's depth before averaging improves draft-length selection.

AdaSpec \citep{huang2026adaspec} writes the per-position acceptance probability as a cumulative product of drafter softmax confidences. For request \(i\), let
\[
c_{i,l}=\max_v \mathrm{softmax}(\mathrm{logits}_{i,l})_v
\]
be the drafter's maximum softmax confidence at draft position \(l\). We compute
\[
\widehat p_j^{(i)}=\prod_{l=1}^{j}c_{i,l},
\qquad
\widehat p_j=\frac{1}{B_t}\sum_{i\in\mathcal B_t}\widehat p_j^{(i)}.
\]
This follows the original estimator form: multiply along each request first, then average over the batch. We then form the cumulative acceptance estimate and use the same \(R(k)\) scoring formula as CurveK. Before the first observed draft, unobserved per-position estimates are initialized to \(1.0\). From the second step onward, we apply EMA smoothing
\[
\widehat p_j^{(t+1)}
\leftarrow
(1-\alpha)\widehat p_j^{(t)}
+
\alpha\,\widehat p_j^{\mathrm{batch},(t)},
\]
with \(\alpha=0.5\), matching the CurveK setting in the primary evaluation. The selection formula is unchanged:
\[
k_{t+1}=\argmax_{k\in\{0,\ldots,K\}}R(k).
\]
This controlled estimator ablation fixes \(\smash{c_r=0.08}\) and uses the same candidate lengths and throughput-scoring rule as \CurveKName. It isolates the effect of the acceptance estimator itself rather than performing a full system comparison with AdaSpec (which stops during drafting from current-step confidences and couples that decision to SLO-aware scheduling, making it complementary to CurveK's pre-draft shared-length selection); MeanDepth-K separately tests the effect of averaging request depths before evaluating candidate lengths.

AdaSpec estimates acceptance from draft-side confidence and searches a quasi-concave objective. For this estimator ablation, we feed the confidence-derived estimates into the same explicit argmax over \(\{0,\ldots,K\}\) used by \CurveKName. This keeps the search rule fixed across the compared estimators.

In the vLLM batched speculative-decoding path, the drafter proposes \(k\) tokens for all requests in the batch at the same step. After computing drafter logits, we record the maximum softmax value at each draft position. For each position \(j\), the values \(\smash{\{c_{i,j}\}_{i=1}^{B}}\) are stored during drafting to form one confidence sequence per request. The confidence-product estimator uses these sequences over the same draft-length action space as the other methods; \CurveKName and the four primary baselines use accepted-depth feedback. If no draft token is proposed in a step, the estimator leaves the confidence sequence unchanged until the next completed draft.

We use the following estimator settings. The EMA coefficient is \(\alpha=0.5\), matching \CurveKName in the main table. Max-softmax values are computed in fp32. If the recorded confidence sequence is shorter than \(k\), the cumulative product is truncated to the available length; missing positions keep the previous EMA value. The EMA variables persist across batch-size changes. This estimator comparison uses the same batched speculative-decoding path as the other evaluated methods.

\textbf{Results.} \Cref{tab:adaspec-ablation} gives the full results for the three estimators summarized in \cref{tab:estimator-input-main}. All settings use \(B=32\), \(K=7\), greedy decoding, and \(\smash{c_r=0.08}\).

\begin{center}
\begin{minipage}{\linewidth}
\centering
\captionsetup{type=table}
\caption{\textbf{Controlled acceptance-estimator ablation.} LLaMA-3.1-8B (L-) and Qwen3-8B (Q-) with EAGLE-3 on A100 at \(B=32\), \(K=7\), greedy decoding (\(T=0\)), and \(c_r=0.08\); mean\(\pm\)std throughput over three seeds (tok/s). \textbf{Bold} (blue) marks the highest mean; \underline{underline} marks the second highest.}
\label{tab:adaspec-ablation}
\small
{%
\begin{tabular}{l|*{3}{l}}
\toprule
\multicolumn{1}{c}{Setting} & \multicolumn{1}{c}{Confidence} & \multicolumn{1}{c}{MeanDepth-K} & \multicolumn{1}{c}{CurveK}\\
\midrule
L-GSM8K & \mbox{2445.7\sd{123.8}} & \mbox{\underline{2674.2}\sd{53.7}} & \cellcolor{DynBest}\mbox{\textbf{2821.5}\sd{122.6}}\\
L-HumanEval & \mbox{2118.1\sd{63.2}} & \mbox{\underline{2483.8}\sd{68.0}} & \cellcolor{DynBest}\mbox{\textbf{2656.0}\sd{135.5}}\\
L-SpecMix & \mbox{1964.0\sd{99.5}} & \mbox{\underline{2139.1}\sd{31.3}} & \cellcolor{DynBest}\mbox{\textbf{2275.1}\sd{11.8}}\\
Q-GSM8K & \mbox{2735.5\sd{97.9}} & \mbox{\underline{2820.3}\sd{9.4}} & \cellcolor{DynBest}\mbox{\textbf{3107.5}\sd{17.1}}\\
Q-HumanEval & \mbox{2345.3\sd{54.2}} & \mbox{\underline{2521.1}\sd{33.6}} & \cellcolor{DynBest}\mbox{\textbf{2672.0}\sd{12.5}}\\
Q-SpecMix & \mbox{2347.3\sd{11.4}} & \mbox{\underline{2456.4}\sd{23.5}} & \cellcolor{DynBest}\mbox{\textbf{2600.8}\sd{8.7}}\\
\midrule
Avg. & 2326.0 & \underline{2515.8} & \cellcolor{DynBest}\textbf{2688.8}\\
\bottomrule
\end{tabular}
}
\end{minipage}
\end{center}

In \cref{tab:adaspec-ablation}, MeanDepth-K achieves higher mean throughput than the confidence variant in all six settings, and CurveK improves further in every setting.

\FloatBarrier
\subsection{Next-Step Accepted-Depth Prediction}
\label{app:next-step-prediction}

We evaluate predictions formed before each verification step against the batch-average accepted depth observed in that step. The analysis uses LLaMA-3.3-70B on A100 with \(B=32\), \(\smash{c_r=0.1}\), and \(\beta=0.5\). We evaluate decode steps for which all active requests have earlier verifier feedback. CurveK predicts the accepted-token count at the chosen length using \(\smash{\widehat L_t(k_t)}\). The batch-mean alternative first averages the depth states and then truncates this mean at \(\smash{k_t}\).

\begin{center}
\begin{minipage}{\linewidth}
\centering
\captionsetup{type=table}
\caption{\textbf{Next-step accepted-depth prediction.} LLaMA-3.3-70B + EAGLE-3 on A100 at \(B=32\), greedy decoding (\(T=0\)), \(c_r=0.1\), and \(\beta=0.5\). Correlation is measured against the observed batch-average accepted depth; MAE is in tokens (lower is better). \textbf{Bold} (blue) marks the lower MAE.}
\label{tab:next-step-prediction}
\small
\setlength{\tabcolsep}{5pt}
\begin{tabular}{l*{3}{c}}
\toprule
Workload & CurveK correlation & CurveK MAE & Batch-mean MAE\\
\midrule
GSM8K & 0.422 & \cellcolor{DynBest}\textbf{0.350} & 0.420\\
HumanEval & 0.406 & \cellcolor{DynBest}\textbf{0.404} & 0.488\\
SpecMix & 0.419 & \cellcolor{DynBest}\textbf{0.377} & 0.435\\
AlpacaEval & 0.300 & \cellcolor{DynBest}\textbf{0.312} & 0.393\\
\bottomrule
\end{tabular}
\end{minipage}
\end{center}

The positive correlations in \cref{tab:next-step-prediction} show that recent history carries information about the next verification step. CurveK's predictions have lower mean absolute error than the batch-mean alternative on all four workloads. This analysis evaluates the predictive signal, while the phase traces in \cref{app:mixed-phase-diagnostic} show how selected lengths change with the workload.

\FloatBarrier
\subsection{EWMA Coefficient Sensitivity}
\label{app:beta-sensitivity}

\Cref{tab:beta-sensitivity} reports the EWMA sensitivity results shown in \cref{tab:prediction-smoothing-main}. The highest-throughput coefficient varies across settings, while the default \(\beta=0.5\) remains competitive with nearby values.

\begin{center}
\begin{minipage}{\linewidth}
\centering
\captionsetup{type=table}
\caption{\textbf{EWMA \(\beta\) sensitivity.} LLaMA-3.1-8B and Qwen3-8B with EAGLE-3 on A100 at \(B=32\), \(K=7\), greedy decoding (\(T=0\)), and \(c_r=0.08\); mean\(\pm\)std throughput over three seeds (tok/s). \textbf{Bold} (shaded) marks the highest mean per row.}
\label{tab:beta-sensitivity}
\scriptsize
{
\begin{tabular}{l*{6}{l}}
\toprule
\multicolumn{1}{c}{Setting} & \multicolumn{1}{c}{\(\beta=0.1\)} & \multicolumn{1}{c}{\(\beta=0.3\)} & \multicolumn{1}{c}{\(\beta=0.5\)} & \multicolumn{1}{c}{\(\beta=0.7\)} & \multicolumn{1}{c}{\(\beta=0.9\)} & \multicolumn{1}{c}{Best}\\
\midrule
LLaMA-GSM8K & \mbox{2794.41\sd{72.5}} & \mbox{2846.13\sd{78.7}} & \mbox{2821.5\sd{122.6}} & \cellcolor{DiagCellB}\mbox{\textbf{2923.30}\sd{118.51}} & \mbox{2721.04\sd{124.1}} & 0.7\\
LLaMA-HumanEval & \mbox{2315.92\sd{109.7}} & \cellcolor{DiagCellB}\mbox{\textbf{2698.75}\sd{89.2}} & \mbox{2656.0\sd{135.5}} & \mbox{2662.25\sd{98.6}} & \mbox{2535.30\sd{100.9}} & 0.3\\
LLaMA-SpecMix & \mbox{2108.46\sd{27.6}} & \mbox{2136.58\sd{16.1}} & \cellcolor{DiagCellB}\mbox{\textbf{2275.1}\sd{11.8}} & \mbox{2154.99\sd{21.3}} & \mbox{2093.43\sd{16.1}} & 0.5\\
Qwen3-GSM8K & \mbox{2914.53\sd{17.2}} & \mbox{3009.56\sd{15.0}} & \cellcolor{DiagCellB}\mbox{\textbf{3107.5}\sd{17.1}} & \mbox{3048.92\sd{21.3}} & \mbox{2867.97\sd{19.8}} & 0.5\\
Qwen3-HumanEval & \mbox{2620.71\sd{21.6}} & \mbox{2656.47\sd{53.1}} & \mbox{2672.0\sd{12.5}} & \cellcolor{DiagCellB}\mbox{\textbf{2710.16}\sd{57.8}} & \mbox{2561.98\sd{36.5}} & 0.7\\
Qwen3-SpecMix & \mbox{2450.93\sd{22.2}} & \mbox{2491.81\sd{10.1}} & \cellcolor{DiagCellB}\mbox{\textbf{2600.8}\sd{8.7}} & \mbox{2581.38\sd{14.2}} & \mbox{2426.82\sd{36.1}} & 0.5\\
\bottomrule
\end{tabular}}
\end{minipage}
\end{center}

\subsection{Dialogue Workload Results}
\label{app:lmsys-dialogue}

LMSYS-Chat-1M \citep{zheng2023lmsys} adds a real-world dialogue workload to the evaluation. Under the same LLaMA-3.1-8B serving setup, CurveK achieves the highest mean throughput at both evaluated batch sizes (\cref{tab:lmsys-dialogue}).

\begin{table}[tbp]
\centering
\caption{\textbf{LMSYS-Chat-1M dialogue workload results.} LLaMA-3.1-8B + EAGLE-3 on A100 under greedy decoding (\(T=0\)), \(K=7\), and \(c_r=0.08\) (tok/s), using the same dynamic-\(k\) baseline set and serving path as the main comparison. \textbf{Bold} (blue) marks the highest throughput; \underline{underline} marks the second highest.}
\label{tab:lmsys-dialogue}
\small
\setlength{\tabcolsep}{4.0pt}
\begin{tabular}{l*{6}{l}}
\toprule
\multicolumn{1}{c}{\(B\)} & \multicolumn{1}{c}{OTF} & \multicolumn{1}{c}{Turbo} & \multicolumn{1}{c}{Bandit} & \multicolumn{1}{c}{Nightjar} & \multicolumn{1}{c}{CurveK} & \multicolumn{1}{c}{vs. best prior}\\
\midrule
64 & 3262.11 & \underline{3287.89} & 2948.59 & 3195.52 & \cellcolor{DynBest}\textbf{3375.17} & \(+2.65\%\)\\
80 & 3371.87 & \underline{3475.10} & 3044.36 & 3364.13 & \cellcolor{DynBest}\textbf{3611.88} & \(+3.94\%\)\\
\bottomrule
\end{tabular}
\end{table}

\subsection{Mixed-Trace Phase Analysis}
\label{app:mixed-phase-diagnostic}

\begin{figure}[!t]
\centering
  \includegraphics[width=0.92\linewidth]{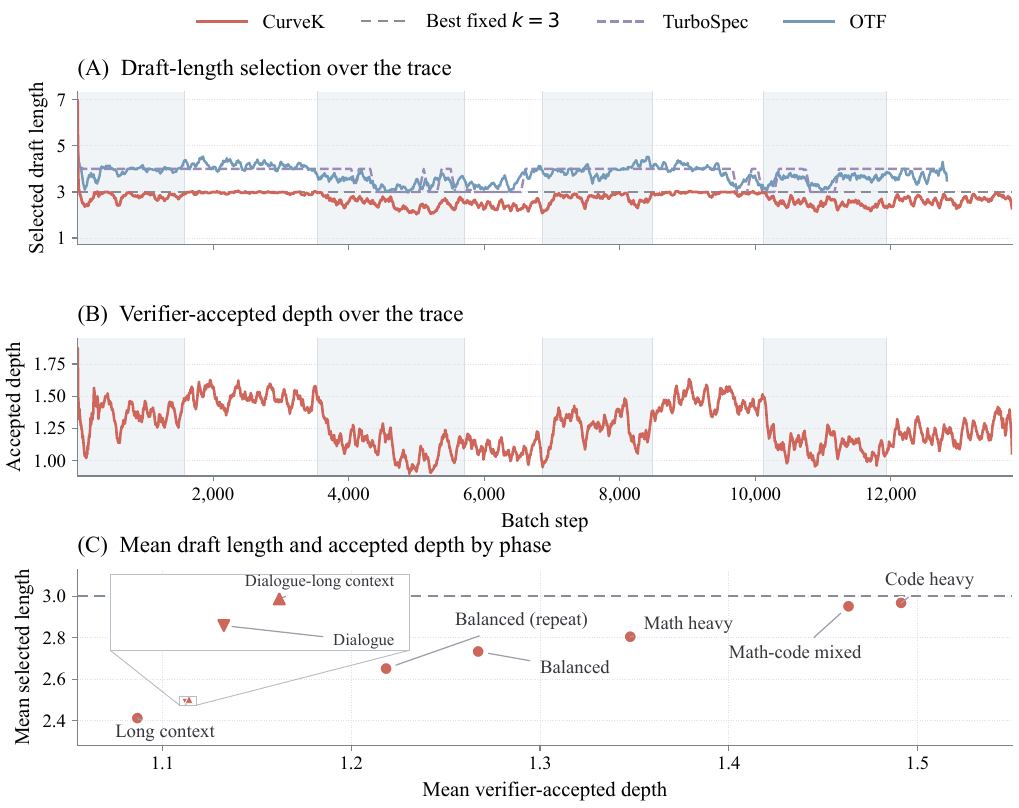}
  \caption{\textbf{Mixed-workload trace phase analysis.} LLaMA-3.1-8B + EAGLE-3 on the mixed-workload trace at \(B=32,T=0\). (A) Rolling selected draft length over batch steps; the best fixed depth \(k=3\) is shown as a reference, with TurboSpec and OTF traces from the same setting. (B) Rolling accepted depth returned by the verifier under CurveK. (C) Per-phase mean CurveK selected length versus per-phase mean accepted depth returned by the verifier.}
  \label{fig:mixed-phase-boundary}
\end{figure}

\Cref{fig:mixed-phase-boundary} examines the \(B=32,T=0\) mixed-workload trace at the batch-step level. For each step, requests are grouped by workload phase, and CurveK's selected draft length is compared with the accepted depth returned by the verifier. The selected length increases in phases with higher accepted depths, such as code-heavy and math-code mixed phases, and decreases in dialogue-heavy and long-context-heavy phases. This analysis is consistent with the aggregate dynamic-method result in \cref{tab:mixed-workload}: CurveK adapts to changing batch composition using verifier feedback. Phase labels are applied after the run solely to aggregate the plotted statistics.

\subsection{Online Arrival-Rate and SLO Evaluation}
\label{app:slo-evaluation}

\Cref{tab:slo-full-sweep} reports the complete nine-rate online arrival sweep summarized in \cref{tab:slo-summary}. Requests from the mixed-workload serving trace arrive at random intervals using the same request sequence, arrival seed, and generation settings across all seven methods on LLaMA-3.1-8B + EAGLE-3 (one A100 GPU per method, maximum concurrency 128). Failed requests count as violating the SLO. Under low load (\(3\)--\(7.5\)\,req/s), all methods achieve high attainment; as arrival rate increases (\(9\)--\(14\)\,req/s), the tighter latency bound separates the methods more sharply, with CurveK achieving the highest Tight-SLO attainment at \(12\)\,req/s (\(61.7\%\)) while sustaining \(\ge 90\%\) attainment up to \(10\)\,req/s (Tight) and \(12\)\,req/s (Loose).

\begin{table}[!htbp]
\centering
\caption{\textbf{Full online arrival-rate sweep under Tight / Loose SLOs.} LLaMA-3.1-8B + EAGLE-3 on one A100 GPU, mixed-workload serving trace with up to 128 concurrent requests. Each cell reports Tight / Loose SLO attainment (\%) across all submitted requests (failed requests count as violating the SLO). Tight: \(\text{TTFT}\le 1\text{\,s}\), \(\text{TPOT}\le 2t_0\) (\(\approx 22.8\text{\,ms}\)); Loose: \(\text{TTFT}\le 2\text{\,s}\), \(\text{TPOT}\le 4t_0\) (\(\approx 45.5\text{\,ms}\)).}
\label{tab:slo-full-sweep}
\footnotesize
\setlength{\tabcolsep}{3.6pt}
\renewcommand{\arraystretch}{1.12}
\resizebox{\linewidth}{!}{%
\begin{tabular}{@{}rccccccc@{}}
\toprule
Arrival rate (req/s) & Vanilla & Fixed \(k{=}5\) & OTF & TurboSpec & BanditSpec & Nightjar & CurveK\\
\midrule
3 & 100.0 / 100.0 & 99.9 / 100.0 & 100.0 / 100.0 & 100.0 / 100.0 & 100.0 / 100.0 & 99.9 / 100.0 & 100.0 / 100.0\\
6 & 99.6 / 100.0 & 99.1 / 100.0 & 99.4 / 100.0 & 99.4 / 100.0 & 99.5 / 100.0 & 99.4 / 100.0 & 99.6 / 100.0\\
7.5 & 95.7 / 100.0 & 97.0 / 100.0 & 98.7 / 100.0 & 98.5 / 100.0 & 99.3 / 100.0 & 98.4 / 100.0 & 99.0 / 100.0\\
9 & 82.8 / 99.9 & 84.4 / 99.6 & 95.8 / 100.0 & 95.1 / 99.9 & 95.8 / 100.0 & 93.9 / 100.0 & 96.0 / 100.0\\
10 & 59.4 / 99.5 & 65.5 / 93.8 & 89.1 / 99.9 & 87.0 / 99.7 & 92.7 / 99.9 & 81.7 / 98.3 & 91.0 / 99.9\\
11 & 46.1 / 97.6 & 43.5 / 80.8 & 73.7 / 97.8 & 70.8 / 97.6 & 79.6 / 98.4 & 63.7 / 95.8 & 78.6 / 98.8\\
12 & 27.5 / 92.2 & 17.5 / 47.8 & 53.7 / 89.3 & 48.9 / 86.3 & 32.6 / 76.8 & 18.6 / 64.9 & 61.7 / 91.4\\
13 & 18.9 / 85.6 & 14.4 / 23.8 & 29.2 / 74.3 & 26.6 / 70.5 & 46.9 / 82.1 & 25.8 / 72.4 & 40.2 / 82.9\\
14 & 12.7 / 60.4 & 11.5 / 21.0 & 15.9 / 25.5 & 16.4 / 24.7 & 14.1 / 24.4 & 2.5 / 18.9 & 18.2 / 51.3\\
\bottomrule
\end{tabular}}
\end{table}

\subsection{Medusa Drafter Analysis}
\label{app:medusa-drafter-analysis}

In addition to the EAGLE-family drafter used in the primary experiments, we evaluate a Medusa drafter \citep{cai2024medusa} with LLaMA-3.1-8B-Instruct. This evaluation uses the same verifier, batching policy, timing path, and dynamic-\(k\) baselines as the primary experiments.

\begin{table}[!htbp]
\centering
\caption{\textbf{Medusa-drafter dynamic-\(k\) throughput on single-benchmark sampling results.} LLaMA-3.1-8B-Instruct + Medusa on A100 under sampling (\(T=1.0\)) at \(B=32\); mean\(\pm\)std over three seeds (tok/s). Avg. averages the three workloads shown. \textbf{Bold} (blue) marks the highest mean; \underline{underline} marks the second highest.}
\label{tab:medusa-single-benchmark}
\footnotesize
\setlength{\tabcolsep}{4.0pt}
{%
\begin{tabular}{l*{5}{l}}
\toprule
\multicolumn{1}{c}{Setting} & \multicolumn{1}{c}{OTF} & \multicolumn{1}{c}{Turbo} & \multicolumn{1}{c}{Bandit} & \multicolumn{1}{c}{Nightjar} & \multicolumn{1}{c}{CurveK}\\
\midrule
GSM8K & \mbox{\underline{1798.50}\sd{86.5}} & \mbox{1741.04\sd{121.3}} & \mbox{1724.31\sd{100.1}} & \mbox{1587.38\sd{96.2}} & \cellcolor{DynBest}\mbox{\textbf{1944.67}\sd{93.9}}\\
HumanEval & \mbox{1877.48\sd{72.7}} & \mbox{1833.57\sd{64.7}} & \mbox{\underline{1913.66}\sd{25.5}} & \mbox{1852.09\sd{32.4}} & \cellcolor{DynBest}\mbox{\textbf{1977.12}\sd{74.7}}\\
SpecBench-Mix & \mbox{1467.02\sd{73.6}} & \mbox{1562.17\sd{86.0}} & \mbox{\underline{1592.13}\sd{49.9}} & \mbox{1519.57\sd{71.8}} & \cellcolor{DynBest}\mbox{\textbf{1608.94}\sd{20.2}}\\
\midrule
Avg. & 1714.33 & 1712.26 & \underline{1743.37} & 1653.01 & \cellcolor{DynBest}\textbf{1843.58}\\
\bottomrule
\end{tabular}}
\end{table}

\begin{table}[tbp]
\centering
\caption{\textbf{Medusa-drafter dynamic-\(k\) throughput on the mixed-workload trace.} LLaMA-3.1-8B-Instruct + Medusa on A100 (tok/s). Left: greedy decoding (\(T=0\)); right: sampling (\(T=1.0\)). Avg. averages the four batch sizes shown. \textbf{Bold} (blue) marks the highest value; \underline{underline} marks the second highest.}
\label{tab:medusa-mixed-arrival}
\footnotesize
\setlength{\tabcolsep}{1.5pt}
\begin{minipage}[t]{0.49\linewidth}
\centering
\textbf{Greedy decoding \((T=0)\)}
\resizebox{\linewidth}{!}{\begin{tabular}{l*{5}{c}}
\toprule
\(B\) & OTF & Turbo & Bandit & Nightjar & CurveK\\
\midrule
16 & \underline{1261.40} & \cellcolor{DynBest}\textbf{1264.15} & 1206.76 & 1235.24 & 1233.80\\
32 & 1955.84 & 1963.48 & \underline{1973.74} & 1906.84 & \cellcolor{DynBest}\textbf{1986.98}\\
64 & \underline{2683.10} & 2632.50 & 2677.10 & 2672.17 & \cellcolor{DynBest}\textbf{2686.31}\\
128 & 3033.77 & 3020.47 & 3106.13 & \underline{3194.13} & \cellcolor{DynBest}\textbf{3234.75}\\
\midrule
Avg. & 2233.53 & 2220.15 & 2240.93 & \underline{2252.10} & \cellcolor{DynBest}\textbf{2285.46}\\
\bottomrule
\end{tabular}}
\end{minipage}\hfill
\begin{minipage}[t]{0.49\linewidth}
\centering
\textbf{Sampling \((T=1.0)\)}
\resizebox{\linewidth}{!}{\begin{tabular}{l*{5}{c}}
\toprule
\(B\) & OTF & Turbo & Bandit & Nightjar & CurveK\\
\midrule
16 & \underline{1053.40} & 1049.10 & 1046.31 & 1012.05 & \cellcolor{DynBest}\textbf{1059.00}\\
32 & 1673.83 & \cellcolor{DynBest}\textbf{1687.71} & 1666.49 & 1665.85 & \underline{1686.21}\\
64 & \underline{2310.34} & 2290.43 & 2290.80 & 2289.11 & \cellcolor{DynBest}\textbf{2385.88}\\
128 & 2737.85 & 2726.78 & 2764.01 & \underline{2772.68} & \cellcolor{DynBest}\textbf{2790.99}\\
\midrule
Avg. & \underline{1943.86} & 1938.51 & 1941.90 & 1934.92 & \cellcolor{DynBest}\textbf{1980.52}\\
\bottomrule
\end{tabular}}
\end{minipage}
\end{table}

Across the Medusa-drafter results in \cref{tab:medusa-single-benchmark,tab:medusa-mixed-arrival}, CurveK has the highest average throughput among the dynamic-\(k\) methods in the single-benchmark sampling results and in both mixed-arrival panels. This suggests that the accepted-depth throughput-curve mechanism also carries over to a Medusa-style drafter.

\subsection{Pareto Method Comparison}
\label{app:additional-method-evidence}

\begin{figure}[tbp]
  \centering
  \includegraphics[width=\linewidth]{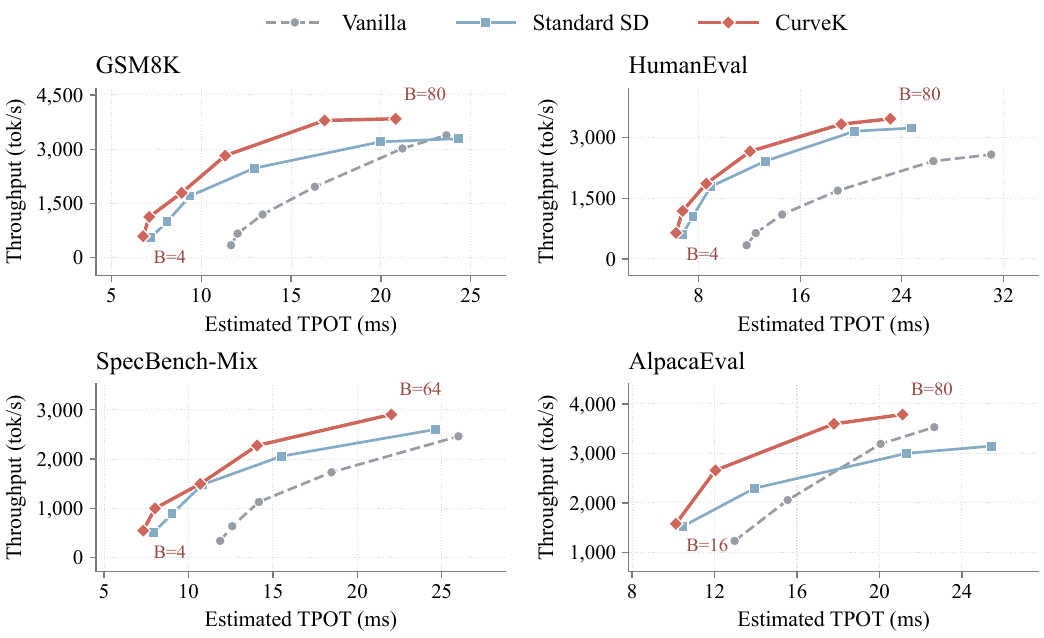}
  \caption{Throughput--TPOT Pareto frontier under greedy decoding. Vanilla is no speculative decoding; Standard SD is speculative decoding with fixed draft length \(k=5\); CurveK is the proposed dynamic-\(k\) method. Each point is a batch size; TPOT is approximated as \(B\) divided by throughput.}
  \label{fig:pareto-t0}
\end{figure}

\begin{figure}[tbp]
  \centering
  \includegraphics[width=\linewidth]{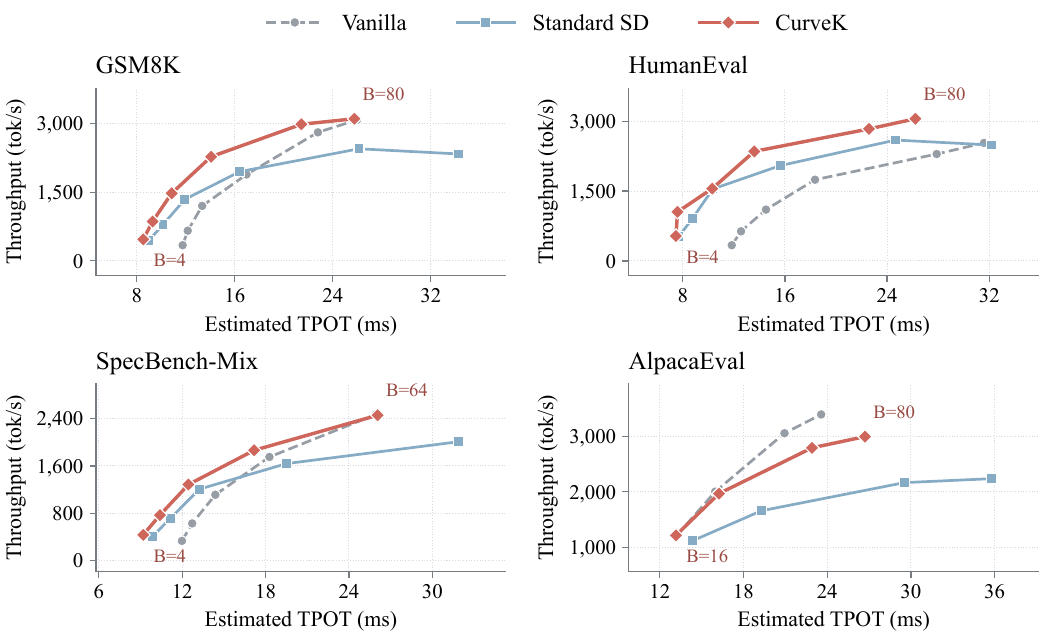}
  \caption{Throughput--TPOT Pareto frontier under sampling \((T=1.0)\). The layout matches \cref{fig:pareto-t0}.}
  \label{fig:pareto-t1}
\end{figure}

To assess throughput and latency together, we compare throughput and estimated time per output token (TPOT) across batch sizes in \cref{fig:pareto-t0,fig:pareto-t1}. CurveK achieves higher throughput than fixed-length speculative decoding at most evaluated batch sizes under both greedy decoding and sampling. The AlpacaEval panels use the same 805-prompt workload as the throughput tables.

\FloatBarrier

\subsection{Draft-Length Decision Overhead}
\label{app:decision-overhead}

\Cref{tab:overhead-appendix} reports the per-call draft-length decision cost used to compare the decision logic with target verification.

\begin{center}
\begin{minipage}{\linewidth}
\centering
\captionsetup{type=table}
\caption{\textbf{Draft-length decision overhead.} Per-call scheduler CPU time (mean \(\pm\) std in \(\mu\)s) for \(K=7\); shaded row highlights CurveK.}
\label{tab:overhead-appendix}
\small
\setlength{\tabcolsep}{7pt}
\begin{tabular}{l*{3}{l}}
\toprule
\multicolumn{1}{c}{Method} & \multicolumn{1}{c}{\(B=8\)} & \multicolumn{1}{c}{\(B=32\)} & \multicolumn{1}{c}{\(B=128\)}\\
\midrule
\textbf{CurveK} & \cellcolor{OverheadCell}\mbox{48.9\sd{1.5}} & \cellcolor{OverheadCell}\mbox{53.7\sd{0.9}} & \cellcolor{OverheadCell}\mbox{75.8\sd{1.3}}\\
BanditSpec & \mbox{8.2\sd{0.3}} & \mbox{8.0\sd{0.4}} & \mbox{8.0\sd{0.3}}\\
TurboSpec & \mbox{3.3\sd{0.2}} & \mbox{3.3\sd{0.1}} & \mbox{3.3\sd{0.3}}\\
OTF & \mbox{4.2\sd{0.1}} & \mbox{4.1\sd{0.2}} & \mbox{4.2\sd{0.3}}\\
Nightjar & \mbox{2.0\sd{0.4}} & \mbox{2.0\sd{0.4}} & \mbox{2.0\sd{0.4}}\\
\bottomrule
\end{tabular}
\end{minipage}
\end{center}

\Cref{tab:overhead-appendix} shows that CurveK's decision cost is small relative to target verification. Its main computation is batch reduction and argmax, with complexity \(O(BK)\). At \(B=128\), one draft-length decision takes about \(76\,\mu\mathrm{s}\). Scalar baselines are \(O(K)\) and independent of \(B\), taking about \(2\)--\(8\,\mu\mathrm{s}\). At \(B=32\), the measured \(53.7\,\mu\mathrm{s}\) decision overhead is approximately \(0.18\%\) of a \(30\,\mathrm{ms}\) A100 decode step.

\subsection{Sensitivity to the Maximum Draft Length}
\label{app:kmax-sensitivity}

\Cref{tab:kmax-sensitivity} evaluates sensitivity to the maximum candidate draft length \(K\in\{3,4,5,6,7\}\). We set \(K=7\) following the speculation depth used in EAGLE-3 drafter training. This convention fixes the candidate range before workload-level evaluation. The default achieves the highest reported throughput on all four workloads. Overall, the standard EAGLE-3 candidate range is a strong default for CurveK, and throughput remains stable across nearby caps.

\begin{center}
\begin{minipage}{\linewidth}
\centering
\captionsetup{type=table}
\caption{\textbf{Maximum-draft-length sensitivity.} Throughput (tok/s) for CurveK on LLaMA-3.1-8B + EAGLE-3 on A100 at \(B=32\), greedy decoding (\(T=0\)), and \(\smash{c_r=0.08}\). \textbf{Bold} (blue) marks the highest value per row.}
\label{tab:kmax-sensitivity}
\small
\setlength{\tabcolsep}{5.5pt}
\begin{tabular}{l*{6}{l}}
\toprule
\multicolumn{1}{c}{Workload} & \multicolumn{1}{c}{\(K=3\)} & \multicolumn{1}{c}{\(K=4\)} & \multicolumn{1}{c}{\(K=5\)} & \multicolumn{1}{c}{\(K=6\)} & \multicolumn{1}{c}{\(K=7\)} & \multicolumn{1}{c}{Best}\\
\midrule
GSM8K & 2531.6 & 2698.9 & 2552.6 & 2736.6 & \cellcolor{DynBest}\mbox{\textbf{2821.5}\sd{122.6}} & 7\\
HumanEval & 2541.2 & 2549.8 & 2563.2 & 2577.3 & \cellcolor{DynBest}\mbox{\textbf{2656.0}\sd{135.5}} & 7\\
SpecBench-Mix & 2159.7 & 2205.6 & 2093.7 & 2190.1 & \cellcolor{DynBest}\mbox{\textbf{2275.1}\sd{11.8}} & 7\\
AlpacaEval & 2509.7 & 2534.7 & 2462.8 & 2430.9 & \cellcolor{DynBest}\mbox{\textbf{2657.2}\sd{30.3}} & 7\\
\bottomrule
\end{tabular}
\end{minipage}
\end{center}

We further expand the candidate range to \(K=8,\ldots,12\), keeping the controller hyperparameters fixed. On GSM8K, CurveK achieves the highest mean throughput among all compared dynamic methods at every tested maximum draft length (\cref{tab:larger-k-comparison}). These experiments use LLaMA-3.1-8B with EAGLE-3, \(B=32\), greedy decoding, and \(\smash{c_r=0.08}\).

\begin{center}
\begin{minipage}{\linewidth}
\centering
\captionsetup{type=table}
\caption{\textbf{Throughput with larger maximum draft lengths on GSM8K.} LLaMA-3.1-8B + EAGLE-3 on A100 at \(B=32\), greedy decoding (\(T=0\)), and \(c_r=0.08\), with controller hyperparameters held fixed across \(K\). Values are mean\(\pm\)std over three seeds (tok/s). \textbf{Bold} (blue) marks the highest mean; \underline{underline} marks the second highest.}
\label{tab:larger-k-comparison}
\small
\setlength{\tabcolsep}{5pt}
\begin{tabular}{l*{5}{l}}
\toprule
\multicolumn{1}{c}{\(K\)} & \multicolumn{1}{c}{OTF} & \multicolumn{1}{c}{TurboSpec} & \multicolumn{1}{c}{BanditSpec} & \multicolumn{1}{c}{Nightjar} & \multicolumn{1}{c}{CurveK}\\
\midrule
8 & \mbox{\underline{2668.2}\sd{46.1}} & \mbox{2614.1\sd{66.9}} & \mbox{2629.0\sd{277.1}} & \mbox{2360.6\sd{212.1}} & \cellcolor{DynBest}\mbox{\textbf{2815.4}\sd{79.2}}\\
9 & \mbox{2652.3\sd{44.1}} & \mbox{2624.0\sd{45.5}} & \mbox{\underline{2805.0}\sd{102.7}} & \mbox{2340.1\sd{269.7}} & \cellcolor{DynBest}\mbox{\textbf{2844.5}\sd{52.1}}\\
10 & \mbox{\underline{2643.3}\sd{44.0}} & \mbox{2617.9\sd{67.2}} & \mbox{2636.8\sd{258.9}} & \mbox{2382.0\sd{379.4}} & \cellcolor{DynBest}\mbox{\textbf{2826.8}\sd{47.8}}\\
11 & \mbox{\underline{2649.1}\sd{54.7}} & \mbox{2621.1\sd{61.1}} & \mbox{2625.2\sd{214.2}} & \mbox{2366.6\sd{317.0}} & \cellcolor{DynBest}\mbox{\textbf{2835.7}\sd{48.6}}\\
12 & \mbox{\underline{2653.9}\sd{60.7}} & \mbox{2604.9\sd{70.8}} & \mbox{2541.0\sd{206.6}} & \mbox{2571.3\sd{191.3}} & \cellcolor{DynBest}\mbox{\textbf{2786.6}\sd{67.6}}\\
\bottomrule
\end{tabular}
\end{minipage}
\end{center}

\FloatBarrier

\section{Proofs and Details for the Acceptance-Probability Sequence and Throughput Curve}
\label{app:curve-proofs}

\subsection{Proof of \texorpdfstring{\cref{lem:unimodal}}{the unimodality property}}
\label{app:subsec_proof_unimodality_property}
For adjacent draft lengths,
\begin{equation}
R(k)-R(k-1)
=
\frac{p_k-c_r R(k-1)}{1+k c_r}.
\label{eq:adjacent-diff}
\end{equation}
Rewrite \(R(k)\) as
\[
R(k)=
\frac{(1+(k-1)c_r)R(k-1)+c_r(p_k/c_r)}
{1+k c_r}.
\]
Thus \(R(k)\) is a convex combination of \(R(k-1)\) and \(\smash{p_k/c_r}\):
\[
\min\!\big(R(k-1),p_k/c_r\big)
\le R(k)\le
\max\!\big(R(k-1),p_k/c_r\big).
\tag{\(*\)}
\]
If \(R(k)\) is nondecreasing for every \(k\), the result is immediate. Otherwise, let \(k_0\) be the first step where \(R(k_0)<R(k_0-1)\). By \((*)\), \(p_{k_0}/c_r\le R(k_0)<R(k_0-1)\); equality \(p_{k_0}/c_r=R(k_0)\) would force \(R(k_0)=R(k_0-1)\) in the convex-combination representation, so in fact \(p_{k_0}/c_r<R(k_0)\). Since the sequence \(p_k\) is nonincreasing, \(p_{k_0+1}/c_r\le p_{k_0}/c_r<R(k_0)\), and \cref{eq:adjacent-diff} gives \(R(k_0+1)<R(k_0)\). Repeating the same argument inductively shows that once the throughput decreases, it decreases strictly thereafter. Hence the sequence is unimodal, and the last nondecreasing step is a maximizer.

\subsection{Details on Summary Collisions}
\label{app:summary-collisions}
This appendix gives the collision calculation used by \cref{prop:summary-collision} and two concrete construction families.
Let \(\smash{\mathcal P_K=\{p\in[0,1]^K: 1\ge p_1\ge\cdots\ge p_K\ge0\}}\) denote the set of valid acceptance-probability sequences.

\paragraph{Collision gap.}
For two regimes \(p\) and \(q\), the throughput gap is the difference between the oracle value that chooses the best draft length separately for each regime and the best value achievable by a method that must use the same draft-length distribution for both regimes.
If \(S(p)=S(q)=z\), an \(S\)-only method uses one draft-length distribution \(\pi(\cdot\mid z)\) for both regimes. Under an equal mixture over \(p\) and \(q\), its expected value is
\[
\sum_{k=0}^{K}\pi(k\mid z)\frac{R_p(k)+R_q(k)}{2}
\le
\max_{k\in\{0,\ldots,K\}}\frac{R_p(k)+R_q(k)}{2}.
\]
This upper bound is attainable by choosing the best common draft length. A regime-aware oracle chooses the best \(k\) separately after observing the regime, giving
\[
\frac{\max_k R_p(k)+\max_k R_q(k)}{2}.
\]
This difference is therefore the unavoidable throughput gap from merging the two regimes. If the maximizer sets of \(\smash{R_p}\) and \(\smash{R_q}\) are disjoint, every common draft length is suboptimal for at least one regime, so the gap is strictly positive.

\paragraph{\(\smash{p_1}\)-only collision.}
Assume \(\smash{c_r<a\le1}\). Define
\[
p^{\mathrm{front}}=(a,0,\ldots,0),
\qquad
p^{\mathrm{tail}}=(a,a,\ldots,a).
\]
Both sequences are valid elements of \(\smash{\mathcal P_K}\), and both have the same next-token acceptance probability \(\smash{p_1=a}\). For the front-loaded sequence,
\[
R_{p^{\mathrm{front}}}(k)=\frac{1+a}{1+kc_r},\qquad k\ge1,
\]
so the maximizer is \(k=1\). For the tail-persistent sequence,
\[
R_{p^{\mathrm{tail}}}(k)=\frac{1+ka}{1+kc_r},
\]
which increases with \(k\) when \(\smash{a>c_r}\), so the maximizer is \(K\). Under an equal mixture, every \(\smash{p_1}\)-only method incurs a throughput gap of at least
\[
\Delta_{p_1}
=
\frac12\left(
\frac{1+a}{1+c_r}
+
\frac{1+Ka}{1+Kc_r}
\right)
-
\max_{k\in\{1,\ldots,K\}}
\frac{2+a(1+k)}{2(1+kc_r)}.
\]
For \(K=7\), \(\smash{c_r=0.08}\), and \(a=0.5\), the oracle value is \(2.1368\), the best same-action value is \(1.9231\), and the oracle-relative gap is \(10.0\%\).
The gap is positive on an open range of \(a\) values. For the same \(K\) and \(\smash{c_r}\), maximizing this expression over \(\smash{a\in(c_r,1]}\) gives a \(13.3\%\) relative gap at \(a\approx0.174\).

\paragraph{Mean-depth-only collision.}
Choose an integer \(m\in\{3,\ldots,K\}\) and
\[
\max\left\{mc_r,\frac{1+3c_r}{1+c_r}\right\}<\ell\le2 .
\]
Define
\[
p^{\mathrm{front}}=(1,\ell-1,0,\ldots,0),
\qquad
p^{\mathrm{spread}}=(\underbrace{\ell/m,\ldots,\ell/m}_{m\ \mathrm{positions}},0,\ldots,0).
\]
Both sequences have the same maximum-depth mean \(L(K)=\ell\). For \(\smash{p^{\mathrm{front}}}\), the condition \(\ell>(1+3c_r)/(1+c_r)\) gives \(R(2)>R(1)\), and the throughput decreases after \(k=2\); hence \(k=2\) is optimal. For \(\smash{p^{\mathrm{spread}}}\), the condition \(\smash{\ell>mc_r}\) makes
\[
R_{p^{\mathrm{spread}}}(k)=\frac{1+k\ell/m}{1+kc_r},
\qquad k\le m,
\]
increase with \(k\); for \(k>m\), the numerator remains \(1+\ell\) while the denominator increases. Thus \(m\) is optimal. Under an equal mixture, every \(L(K)\)-only method incurs a throughput gap of at least
\[
\Delta_L
=
\frac12\left(
\frac{1+\ell}{1+2c_r}
+
\frac{1+\ell}{1+mc_r}
\right)
-
\max_{k\in\{1,\ldots,K\}}
\frac{R_{p^{\mathrm{front}}}(k)+R_{p^{\mathrm{spread}}}(k)}{2}.
\]
For \(K=m=7\), \(\smash{c_r=0.08}\), and \(\ell=1.5\), the oracle value is \(1.8789\), the best same-action value is \(1.6934\), and the oracle-relative gap is approximately \(9.9\%\).
This value is one representative point in the feasible interval \(\smash{\ell\in(\max\{mc_r,(1+3c_r)/(1+c_r)\},2]}\); throughout this interval the two regimes have the same mean depth and different optimal draft lengths.

\section{Further Discussion of Related Work}
\label{app:related-details}

\paragraph{Online feedback and length selection.}
BanditSpec \citep{hou2025banditspec} and Nightjar \citep{li2026nightjardynamicadaptivespeculative} learn from the performance of executed draft lengths, maintaining rewards or losses for the candidate arms. TurboSpec \citep{liu2024turbospec} and OTF \citep{liu2025drop} instead use recent verification outcomes to estimate acceptance and combine these estimates with execution costs. CurveK also adapts from verification feedback, but maintains accepted-depth states for the active requests and uses them to construct a throughput curve over candidate lengths. Our comparison therefore concerns how runtime feedback is represented and used for the next decision. The baseline decision rules and evaluation configurations are described in \cref{app:baselines}.

\paragraph{Acceptance prediction and verification scheduling.}
Acceptance can also be predicted before target verification. DISCO \citep{mamou2024dynamic} and AdaEDL \citep{agrawal2024adaedl} use draft-model statistics to decide when to stop drafting, while PACER \citep{zhang2026pacer} uses a trained layer to pre-verify draft blocks. SpecDec++ \citep{huang2025specdecpp} and Speculative Verification \citep{kim2025speculative} obtain predictive signals from an acceptance head and a companion model, respectively.

AdaSpec \citep{huang2026adaspec} and DSpark \citep{cheng2026dspark} are particularly relevant because they connect predicted acceptance with throughput-based decisions. AdaSpec updates confidence-based acceptance estimates during drafting. DSpark uses a trained confidence head and hardware throughput profiles to select a verification prefix for each request. CurveK uses accepted depths from earlier verification steps to select the next shared draft length. The confidence-based ablation in \cref{app:adaspec} compares draft-confidence and accepted-depth estimates under the same cost model and length-selection rule, isolating how the source of acceptance information affects throughput.

\paragraph{Draft generation and serving optimizations.}
A separate line of work changes how draft candidates are generated \citep{miao2024specinfer}. Medusa \citep{cai2024medusa} uses multiple prediction heads, DFlash \citep{chen2026dflash} generates draft blocks with a lightweight diffusion model, and Sequoia \citep{chen2024sequoia} and EAGLE-2 \citep{li2024eagle2} organize candidates into trees. Kangaroo \citep{liu2024kangaroo} and LayerSkip \citep{elhoushi2024layerskip} explore self-speculation through early exiting.

Serving methods address how speculative work is allocated and executed \citep{qian2024bass,zhang2026learning}: HeteroSpec \citep{liu2025heterospec} assigns request-specific lengths, TETRIS \citep{wu2025tetris} selects tokens for verification, and AdaServe \citep{li2026adaserve} accounts for latency constraints. DSDE \citep{yang2025dsde} mitigates per-sequence stragglers, while PEARL \citep{liu2025pearl} overlaps drafting and verification. These designs change the available candidates or their execution costs. CurveK studies the shared draft-length decision within a given serving configuration.

\section{Additional Theory Details for CurveK}
\label{app:theory-details}

This appendix gives the proof details for the estimator-error decomposition in \cref{sec:theory}.

\subsection{Estimator-Error Decomposition}
\label{app:estimator-error-decomposition}
The decomposition separates three effects: finite-sample error, Jensen gap, and online mismatch.

Fix a decision step \(t\), after the verifier feedback used to update \(\smash{\mu_{t,i}}\) has been incorporated. Let \(\smash{\mathcal B_t}\) be the active batch and \(\smash{B_t=|\mathcal B_t|}\). For this reference analysis, fix the batch and its current acceptance distributions; all expectations use this same reference setting. For proof bookkeeping, cap the latent accepted depth at the maximum candidate length: \(\smash{X_{t,i}:=\min(Z_{t,i},K)}\), and write \(\smash{m_{t,i}=\mathbb{E}[X_{t,i}]}\). This cap leaves all candidate-depth terms unchanged, since every candidate satisfies \(k\le K\) and hence \(\smash{\min(k,X_{t,i})=\min(k,Z_{t,i})}\). The target curve over the active batch is
\[
R_t(k)=
\frac{1+\frac{1}{B_t}\sum_{i\in\mathcal B_t}\mathbb{E}\min(k,X_{t,i})}{1+kc_r},
\qquad k=0,\ldots,K .
\]
The decomposition stated in \cref{sec:theory} is
\[
\max_k |\widehat R_t(k)-R_t(k)|
\le
\Delta_t
=
\varepsilon_t(\delta)+J_t+\Omega_t
\]
with probability at least \(1-\delta\) under the reference concentration condition below.

\paragraph{Finite-sample error.}
Assume that the actual estimated accepted-token benefit satisfies, for every candidate \(k\) and \(u>0\),
\[
\Pr\!\left(\left|\widehat L_t(k)-\mathbb E\widehat L_t(k)\right|>u\right)
\le 2\exp\!\left(-\frac{2N_t^{\mathrm{eff}}u^2}{K^2}\right).
\]
Here \(\smash{N_t^{\mathrm{eff}}}\) specifies the strength of the assumed concentration. This condition applies to the actual estimator, which smooths each request's depth before truncating it at a candidate length.
Define
\[
\varepsilon_t(\delta)
=
K\sqrt{\frac{\log(2(K+1)/\delta)}{2N_t^{\mathrm{eff}}}} .
\]

\paragraph{Approximation terms.}
The Jensen-gap term is
\[
J_t=
\max_k
\frac{1}{1+kc_r}
\frac{1}{B_t}\sum_{i\in\mathcal B_t} b_{t,i}(k),
\quad
b_{t,i}(k)=\min(k,m_{t,i})-\mathbb{E}\min(k,X_{t,i}).
\]
The online mismatch term is
\[
\Omega_t=
\max_k
\frac{1}{1+kc_r}
\frac{1}{B_t}\sum_{i\in\mathcal B_t}
\left|\mathbb{E}\min(k,\mu_{t,i})-\min(k,m_{t,i})\right|.
\]
This term measures the remaining mismatch between the maintained depth states and the current acceptance distributions, including the effects of smoothing, censored feedback, and changing requests. The bound does not assume that this mismatch vanishes over time.

The Jensen term has a useful exact form:
\[
b_{t,i}(k)
=
\frac{1}{2}
\left(\mathbb{E}|X_{t,i}-k|-|m_{t,i}-k|\right)
\ge 0.
\]
If \(\smash{\sigma_{t,i}^2=\mathrm{Var}(X_{t,i})}\), then
\[
b_{t,i}(k)
\le
\min\left\{
\frac{\sqrt{(m_{t,i}-k)^2+\sigma_{t,i}^2}-|m_{t,i}-k|}{2},
\;
\min(m_{t,i},k)\left(1-\frac{\max(m_{t,i},k)}{K}\right)
\right\}.
\]

\paragraph{Proof.}
Define the mean-depth curve
\[
R_t^m(k)=
\frac{1+\frac{1}{B_t}\sum_{i\in\mathcal B_t}\min(k,m_{t,i})}{1+kc_r}.
\]
For every candidate \(k\),
\[
\begin{aligned}
|\widehat R_t(k)-R_t(k)|
\le\;&
|\widehat R_t(k)-\mathbb{E}\widehat R_t(k)|
\\
&+|\mathbb{E}\widehat R_t(k)-R_t^m(k)|
+|R_t^m(k)-R_t(k)|.
\end{aligned}
\]
We bound these three terms separately.

\emph{Jensen gap.}
The last term is exactly the Jensen gap averaged over requests:
\[
R_t^m(k)-R_t(k)
=
\frac{1}{1+kc_r}
\frac{1}{B_t}\sum_{i\in\mathcal B_t} b_{t,i}(k).
\]
Thus \(\smash{\max_k |R_t^m(k)-R_t(k)|\le J_t}\). The identity for \(\smash{b_{t,i}(k)}\) follows from
\[
\min(k,x)=\frac{x+k-|x-k|}{2}.
\]
Substituting \(\smash{x=m_{t,i}}\) and subtracting the expectation of the same identity with \(\smash{x=X_{t,i}}\) gives the exact form above. Jensen's inequality gives \(\smash{b_{t,i}(k)\ge0}\). Cauchy--Schwarz gives the variance-sensitive bound. For the support-only bound, the chord inequality \(\min(k,x)\ge kx/K\) for \(x\in[0,K]\) implies \(\smash{\mathbb{E}\min(k,X_{t,i})\ge k m_{t,i}/K}\), yielding the two cases \(\smash{m_{t,i}\le k}\) and \(\smash{m_{t,i}\ge k}\).

\[
\begin{aligned}
\frac{1}{B_t}\sum_{i\in\mathcal B_t}\mathbb{E}[\min(k,X_{t,i})]
&\le \frac{1}{B_t}\sum_{i\in\mathcal B_t}\min(k,m_{t,i})\\
&\le \min\!\left(k,\frac{1}{B_t}\sum_{i\in\mathcal B_t}m_{t,i}\right).
\end{aligned}
\]
With the reference means \(\smash{m_{t,i}}\), the first inequality captures compression within each request, while the second captures the additional effect of averaging requests before truncation. Request-level aggregation avoids the second gap in this reference setting. The online estimator's fluctuations and mismatch are accounted for separately in the error decomposition.

\emph{Online mismatch.}
For the fixed active batch, linearity of expectation gives
\[
\mathbb E\widehat R_t(k)
=\frac{1+B_t^{-1}\sum_{i\in\mathcal B_t}\mathbb E\min(k,\mu_{t,i})}{1+kc_r}.
\]
The triangle inequality therefore bounds the second term by \(\smash{\Omega_t}\). Together with the Jensen term,
\[
\max_k |\mathbb{E}\widehat R_t(k)-R_t(k)|
\le J_t+\Omega_t.
\]

\emph{Finite-sample error.}
The reference concentration condition and a union bound over \(k=0,\ldots,K\) give
\[
\max_k |\widehat L_t(k)-\mathbb{E}\widehat L_t(k)|
\le
\varepsilon_t(\delta)
\]
with probability at least \(1-\delta\). Since \(\smash{1+kc_r\ge1}\), the same term bounds the stochastic fluctuation of the throughput curve:
\[
\max_k |\widehat R_t(k)-\mathbb{E}\widehat R_t(k)|
\le
\varepsilon_t(\delta).
\]
Combining these terms proves the uniform curve-error bound. To obtain the selection-loss bound, use \(\smash{\widehat R_t(\widehat k_t)\ge\widehat R_t(k_t^*)}\):
\[
\begin{aligned}
R_t(k_t^*)-R_t(\widehat k_t)
&\le |R_t(k_t^*)-\widehat R_t(k_t^*)|
+|\widehat R_t(\widehat k_t)-R_t(\widehat k_t)|\\
&\le 2\max_k|\widehat R_t(k)-R_t(k)|.
\end{aligned}
\]
Thus selecting the peak of the estimated curve loses at most twice the maximum curve error.

The reference bound isolates the finite-sample error term under a concentration model. The oracle diagnostics in \cref{sec:oracle-evidence} examine how the estimated curves guide length selection, while the serving experiments measure end-to-end throughput.

\section{CurveK Algorithm and Implementation Details}
\label{app:algorithm}

\begin{algorithm}[!ht]
\caption{CurveK decision loop}
\label{alg:curvek-loop}
\begin{algorithmic}[1]
\Require Active batch \(\mathcal B_t\), accepted-depth estimates \(\{\mu_i\}\), previous draft length \(k_{t-1}\), verifier feedback \(\{Y_{t,i}\}\), maximum draft length \(K\), cost ratio \(c_r\) (or optional cost table \(C(k)\)), smoothing coefficient \(\beta\), default draft length \(k_{\mathrm{default}}\), probe interval \(P\), probe length \(k_{\mathrm{probe}}\), consecutive-zero counter \(d\) (initially 0)
\If{\(k_{t-1}>0\)}
\ForAll{\(i\in\mathcal B_t\) with verifier feedback}
  \State Apply the one-step continuation update
  \[
  \widetilde Y_{t,i}
  =
  \begin{cases}
  Y_{t,i}, & Y_{t,i}<k_{t-1} \ \text{or}\ k_{t-1}=K,\\
  k_{t-1}+1, & Y_{t,i}=k_{t-1}<K .
  \end{cases}
  \]
  \If{\(\mu_i\) is undefined}
    \State \(\mu_i\gets \widetilde Y_{t,i}\)
  \Else
    \State \(\mu_i\gets (1-\beta)\mu_i+\beta\widetilde Y_{t,i}\)
  \EndIf
\EndFor
\EndIf
\State Let \(\mathcal B_t^{\mathrm{warm}}=\{i\in\mathcal B_t : \mu_i\ \text{is defined}\}\)
\If{\(\mathcal B_t^{\mathrm{warm}}=\emptyset\)}
  \State \(d\gets 0\); \Return \(k_{\mathrm{default}}\)
\EndIf
\For{\(k=0,1,\ldots,K\)}
  \State \(\widehat L_t(k)\gets |\mathcal B_t^{\mathrm{warm}}|^{-1}\sum_{i\in\mathcal B_t^{\mathrm{warm}}}\min(k,\mu_i)\)
  \State \(\widehat R_t(k)\gets (1+\widehat L_t(k))/C(k)\) \Comment{default \(C(k)=1+k c_r\)}
\EndFor
\State \(\widehat k_t\gets\argmax_{0\le k\le K}\widehat R_t(k)\)
\State \(k_t\gets\widehat k_t\)
\If{\(\widehat k_t=0\)}
  \State \(d\gets d+1\)
  \If{\(d\ge P\)}
    \State \(k_t\gets k_{\mathrm{probe}}\), \(d\gets0\)
  \EndIf
\Else
  \State \(d\gets0\)
\EndIf
\State Delete estimates for requests that leave the current batch
\State \Return \(k_t\)
\end{algorithmic}
\end{algorithm}

\Cref{alg:curvek-loop} gives the draft-length selection algorithm matching our released vLLM V1 implementation. First, each new request initializes its state \(\mu_i\) directly from its first verified observation \(\widetilde Y_{t,i}\), and subsequent steps apply EWMA smoothing; when no active request has prior feedback yet (cold start), the controller returns the configured default depth, \(\smash{k_{\mathrm{default}}=7}\) in our experiments. Second, the one-step continuation update is applied only when a request fully accepts a nonmaximum draft, because the previous chosen length \(\smash{k_{t-1}}\) only reveals that the observed prefix was accepted. Third, accepted-depth estimates are stored per active request and evicted as soon as a request finishes or aborts, so CurveK uses \(\smash{O(|\mathcal B_t|)}\) state and \(\smash{O(|\mathcal B_t|K)}\) arithmetic per step.

If the curve repeatedly recommends zero, the serving controller periodically executes a short draft to obtain fresh acceptance feedback. After \(P=10\) consecutive zero recommendations, it drafts \(\smash{k_{\mathrm{probe}}=1}\) token and resets the counter. The resulting feedback updates the same depth estimates, allowing speculation to resume when acceptance improves. The curve-error bound concerns the maximizing recommendation \(\smash{\widehat k_t}\); probe steps use \(\smash{k_t=k_{\mathrm{probe}}}\) to refresh feedback.

\section{Additional Deployment Details}
\label{app:deployment-details}

\subsection{Scope and Portability}
\CurveKName selects a shared draft length from a configured candidate set in batched serving systems that return each request's accepted prefix length after verification. It reuses this feedback without an auxiliary predictor or offline training stage. The one-step continuation update accounts for the possible benefit of extending a fully accepted draft.

\paragraph{Cost calibration.}
The cost ratio \(\smash{c_r}\) is profiled per serving configuration. When the hardware, target--drafter pair, or batch-size range changes, the calibration is repeated using the procedure in \cref{app:cr}.

\paragraph{Operating conditions.}
Short requests provide less feedback, while abrupt changes in acceptance can make earlier observations less informative. Our next-step predictions have lower mean absolute error than the batch-mean alternative (\cref{app:next-step-prediction}), and the mixed-workload experiments show that selected lengths change with workload composition (\cref{app:mixed-phase-diagnostic}).

\paragraph{Baseline details.}
We evaluate the dynamic controllers in \cref{tab:dynamic-main} within the same vLLM batched speculative-decoding path. Model execution, verification, batching, and throughput measurement are shared. We follow the baseline decision rules in the original papers, as summarized in \cref{app:baselines}.

\paragraph{Possible extensions.}
To account explicitly for estimation uncertainty, a future controller could attach uncertainty estimates to the throughput curve and compare candidate lengths using lower confidence bounds. When the candidates are difficult to distinguish, it could retain the previous length; when no speculative length offers a sufficiently reliable benefit over standard decoding, it could temporarily disable speculation and periodically probe to refresh feedback.

Another extension is to choose a separate draft length for each request. This would allow longer drafts for requests with higher acceptance, but efficient execution would require variable-length batching, padding, or regrouping requests. The throughput objective would also need to account for the resulting batch execution costs. We leave these extensions to future work.

\section{\texorpdfstring{Use of \(\smash{c_r}\) in the Implementation}{Use of cr in the Implementation}}
\label{app:cr}

The ratio \(\smash{c_r}\) expresses the cost of one draft token in units of one target verification pass \citep{yan-etal-2025-decoding}. It determines the additional cost \(\smash{kc_r}\) used to compare candidate draft lengths.

When moving to a new GPU or a new target/drafter pair, \(\smash{c_r}\) is determined in advance by the same rule. We first fix the dtype, tensor-parallel setting, GPU memory configuration, batch-size range, and context-length range used by the serving setup; if these settings change, we profile again. We then run a short calibration through the same vLLM speculative-decoding path: build KV cache from warmup prompts, discard warmup steps, and record CUDA-event timings over a stable window. For each calibration step \(t\), let \(\smash{T_{\mathrm{verify},t}}\) be the time of one target verify pass and \(\smash{T_{\mathrm{draft},t}}\) be the total time for the drafter to generate \(\smash{k_{\mathrm{cal}}}\) tokens. The step gives
\[
r_t
=
\frac{T_{\mathrm{draft},t}/k_{\mathrm{cal}}}{T_{\mathrm{verify},t}}.
\]
This is the cost of one draft token in units of one target verify pass. We take the median of \(\smash{r_t}\) over a stable window at representative batch sizes and context lengths. If a deployment spends most of its time in several distinct batch-size ranges, the same procedure can be repeated per range and the value for the dominant serving range can be used. CurveK receives \(\smash{c_r}\) as a configuration value. In the main A100 setup, this profiling protocol gives a ratio close to \(0.08\), and we use the rounded value \(\smash{c_r=0.08}\).

At runtime, CurveK estimates \(L(k)\) from the current batch's accepted-depth estimates and then computes
\[
\widehat R(k)
=
\frac{1+\widehat L(k)}{1+k c_r},
\qquad
\widehat k=\argmax_k \widehat R(k).
\]
The profiled ratio \(\smash{c_r}\) sets the cost of extending the draft, while verifier feedback updates the expected accepted-token benefit.

\subsection{Sensitivity to Cost-Ratio Variation}

The selected draft length changes only when the profiled cost crosses a throughput-curve margin. For a given acceptance curve \(L(k)\), adjacent draft lengths switch order when \(\smash{p_k=c_r R_{c_r}(k-1)}\); equivalently, the sign of \(\smash{p_k-c_rR_{c_r}(k-1)}\) determines whether \(\smash{R_{c_r}(k)}\) exceeds \(\smash{R_{c_r}(k-1)}\). \Cref{fig:cr-sensitivity} evaluates these margins using the verifier-revealed full-depth acceptance curves at \(B=80\). For each workload, we vary \(\smash{c_r}\) around the nominal \(0.08\) and measure the modeled throughput obtained when \(k\) is selected with the perturbed cost value. In the evaluated traces, selecting draft lengths with a cost ratio perturbed by up to \(25\%\) retains at least \(99.1\%\) of the score obtained with the nominal ratio.

\begin{center}
\begin{minipage}{\linewidth}
\centering
\captionsetup{type=figure}
\centering
\includegraphics[width=0.65\linewidth]{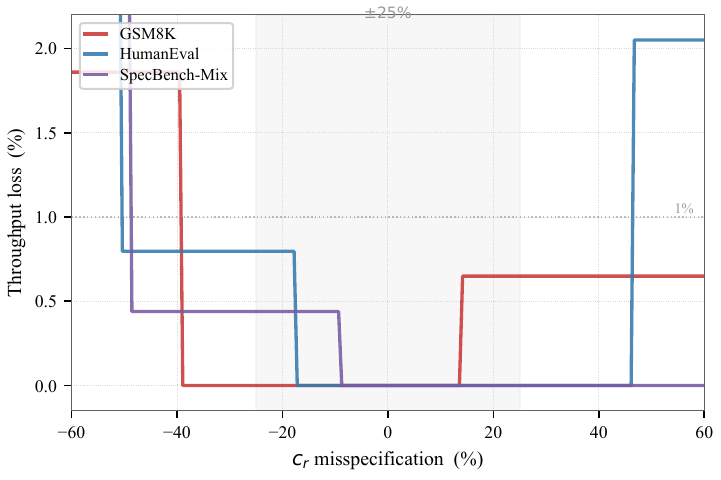}
\caption{\textbf{Throughput under \(\smash{c_r}\) variation.} For each workload, we compute the mean verifier-revealed full-depth acceptance curve at \(B=80\) (LLaMA-3.1-8B + EAGLE-3 on A100), then measure modeled throughput when \(k\) is selected using a perturbed \(\smash{c_r}\) relative to the nominal \(0.08\). The gray band marks \(\pm25\%\); the dotted line marks a \(1\%\) change from the nominal-cost selection.}
\label{fig:cr-sensitivity}
\end{minipage}
\end{center}

\subsection{Measured Step-Cost Validation}
\label{app:measured-cost}

To directly test how accurately the linear cost surrogate \(1+kc_r\) preserves candidate rankings against actual GPU step times, we timed drafting and verification with CUDA events in the same vLLM V1 path for every \(k\in\{0,\ldots,7\}\) across \(B\in\{8,32,80\}\) on short-context GSM8K and long-context CNN/DailyMail, plus a 96-prompt LMSYS dialogue subset at \(B=8\). \Cref{tab:measured-step-cost} compares the fixed length selected by each cost model (applied to the same full-depth acceptance curve) against the length achieving the highest measured end-to-end throughput.

\begin{table}[!htbp]
\centering
\caption{\textbf{Measured step cost by draft length versus the profiled cost model.} LLaMA-3.1-8B + EAGLE-3 on one A100 GPU under greedy decoding, timed with CUDA events in the same vLLM V1 path across \(k\in\{0,\ldots,7\}\) on short-context GSM8K, long-context CNN/DailyMail, and a 96-prompt LMSYS dialogue subset. Step costs are sums of median drafting and verification times on full-batch decode steps, normalized by verification time at \(k=0\); implied \(c_r=(\mathrm{cost}(7)-1)/7\). Each cost model is applied to the same full-depth acceptance curve and compared against the length maximizing measured end-to-end throughput.}
\label{tab:measured-step-cost}
\footnotesize
\setlength{\tabcolsep}{4pt}
\renewcommand{\arraystretch}{1.12}
\resizebox{\linewidth}{!}{%
\begin{tabular}{@{}lccccc@{}}
\toprule
Setting & Step cost at \(k=2/4/7\) & Implied \(c_r\) & Best \(k\): profiled cost & Best \(k\): measured cost & Best \(k\): measured throughput\\
\midrule
\textit{Profiled model} & \textit{1.16 / 1.32 / 1.56} & \textit{0.08} & -- & -- & --\\
\(B=8\), short (GSM8K) & 1.34 / 1.44 / 1.89 & 0.13 & 4 & 4 & 4\\
\(B=8\), long (CNN/DM) & 1.44 / 1.53 / 1.97 & 0.14 & 3 & 4 & 4\\
\(B=8\), LMSYS dialogue & 1.35 / 1.45 / 1.87 & 0.12 & 3 & 4 & 3\\
\(B=32\), short (GSM8K) & 1.52 / 1.98 / 2.30 & 0.19 & 4 & 3 & 3\\
\(B=32\), long (CNN/DM) & 1.63 / 2.02 / 2.30 & 0.19 & 3 & 3 & 3\\
\(B=80\), short (GSM8K) & 1.72 / 2.70 / 3.62 & 0.37 & 4 & 2 & 2\\
\(B=80\), long (CNN/DM) & 2.09 / 2.86 / 3.59 & 0.37 & 3 & 0 & 2\\
\bottomrule
\end{tabular}}
\end{table}

At \(B=8\) and \(B=32\), for both short and long contexts, the profiled linear formula selects a length within one of the measured best. Batch size has a stronger effect than context length: the implied cost ratio \((\mathrm{cost}(7)-1)/7\) is similar across short and long contexts at each batch size, increasing from \(0.12\)--\(0.14\) at \(B=8\) to \(0.19\) at \(B=32\) and \(0.37\) at \(B=80\). At \(B=80\), the linear formula understates cost growth because target verification time itself increases with \(k\) as the target verifies \(B(k+1)\) tokens (verification grows from \(17.1\text{\,ms}\) at \(k=0\) to \(53.0\text{\,ms}\) at \(k=7\), while drafting \(k=7\) tokens takes \(9.0\text{\,ms}\)). Substituting the measured per-length step costs into \(R(k)\) raises agreement with the measured-best fixed length from \(3/7\) to \(5/7\) settings and reduces the average throughput loss of the static choice from \(4.0\%\) to \(0.8\%\). In online serving, where CurveK re-estimates acceptance at every step, measured end-to-end throughput at \(B=64\) and \(B=80\) remains between \(-2.3\%\) and \(+0.6\%\) of the per-setting best fixed length (\cref{tab:main-t0}). When a deployment operates predominantly at large batch sizes, CurveK's selection routine directly accepts a measured per-length cost table \(C(k)\) in place of \(1+kc_r\).

\section{Baseline Controllers and Evaluation Protocol}
\label{app:baselines}

This section documents the implementations of BanditSpec \citep{hou2025banditspec}, TurboSpec \citep{liu2024turbospec}, OTF \citep{liu2025drop}, and Nightjar \citep{li2026nightjardynamicadaptivespeculative} evaluated in the common vLLM V1 runtime.

\textbf{Common setup and shared cost model.} All four baselines and CurveK choose from \(\gamma\in\{0,1,\ldots,K\}\), with \(K=7\) unless a larger candidate range is specified, and share the same \texttt{next\_k} / \texttt{update} / \texttt{evict} scheduler interface. At each step, each method receives the preceding verifier feedback (observed per-request accepted depths \(\{Y_i\}\), the previous draft length, and the active batch size), updates its internal statistics, and outputs the next shared draft length (\(\gamma=0\) disables speculation). Crucially, in all reported comparisons, \textbf{every controller uses the same profiled step-cost model \(\smash{1+kc_r}\)} rather than a per-arm wall-clock latency estimate, so differences isolate how each controller estimates acceptance or arm quality within the shared serving runtime.

\textbf{Tuning protocol and port verification.} \Cref{tab:tuning-protocol} summarizes each controller's estimator, shared cost model, and tuning space. Each baseline was tuned on the mixed-workload serving trace by measured end-to-end throughput (BanditSpec exploration coefficient \(c\in\{0.5,1.0,2.0\}\), TurboSpec acceptance window \(\{50,100,200,400\}\) steps, OTF window \(h\in\{5,6,7\}\); Nightjar follows its original block/bin schedule), and each selected configuration was then held fixed across all single-benchmark evaluations. For 70B evaluations, one configuration per hardware platform is held fixed across all workloads. To verify runtime port fidelity, we confirmed that the requested controller and parameters are loaded, state is cleared between runs, the scheduler drafts the exact length returned by the controller, and generated tokens are counted independently of the controller.

\begin{table}[!htbp]
\centering
\caption{\textbf{Controller configuration and tuning protocol.} All adaptive controllers share the same vLLM V1 serving path and the profiled step-cost model \(1+k c_r\) (\(c_r=0.08\) for 8B on A100), so differences reflect how each controller estimates acceptance or arm quality. Baselines are tuned on the mixed-workload serving trace by measured end-to-end throughput, and each selected configuration is held fixed across all single-benchmark evaluations.}
\label{tab:tuning-protocol}
\footnotesize
\setlength{\tabcolsep}{4.5pt}
\renewcommand{\arraystretch}{1.14}
\resizebox{\linewidth}{!}{%
\begin{tabular}{@{}>{\raggedright\arraybackslash}p{0.15\linewidth}>{\raggedright\arraybackslash}p{0.26\linewidth}>{\raggedright\arraybackslash}p{0.26\linewidth}>{\raggedright\arraybackslash}p{0.28\linewidth}@{}}
\toprule
Controller & Acceptance / reward estimator & Cost model used in serving & Tuning space / fixed setting\\
\midrule
BanditSpec (UCBSpec) & Per-arm empirical mean of realized batch score + UCB bonus & Shared profiled cost \(1+k c_r\) & Exploration coeff. \(c\in\{0.5, 1.0, 2.0\}\)\\
TurboSpec & Right-censored geometric MLE \(\alpha\) over sliding window & Shared profiled cost \(1+k c_r\) & Window \(\{50, 100, 200, 400\}\) steps; reset interval 10\\
OTF & Right-censored geometric MLE \(\beta_{\mathrm{OTF}}\) over last \(h\) steps & Shared profiled cost \(1+\gamma c_r\) & \(h\in\{5, 6, 7\}\), cap \(\mathrm{Acc}_{\max}=0.98\)\\
Nightjar & Per-\(B\) empirical arm loss in blocks \(H_B=2^{j_B-1}\), bins \(\sqrt{H_B}\) & Shared profiled cost \(1+k c_r\) & Original block/bin schedule, explore prob. \(1/b_B\)\\
CurveK & Per-request EWMA depth \(\mu_i\) with continuation update & Shared profiled cost \(1+k c_r\) (optional cost table) & Default \(\beta=0.5\) (\cref{tab:prediction-smoothing-main} varies \(\beta\))\\
\bottomrule
\end{tabular}}
\end{table}

\subsection{BanditSpec / UCBSpec}
BanditSpec \citep{hou2025banditspec} treats each candidate draft length as a bandit arm. We use UCBSpec, following the speculation-length serving experiment in the original paper. After trying each candidate once, UCBSpec selects
\[
\gamma_{t+1}=\argmax_{\gamma\in\{0,\ldots,K\}}
\bigl(\widehat r_{\gamma,t}+b_{\gamma,t}\bigr),
\]
where \(\smash{\widehat r_{\gamma,t}}\) is the empirical mean reward of arm \(\gamma\) and \(\smash{b_{\gamma,t}}\) is the UCB confidence bonus. In our shared-cost evaluation, the per-step arm reward is the realized batch throughput score \((1+\bar Y_t)/(1+\gamma c_r)\) under the profiled cost \(1+\gamma c_r\). After execution, only the selected arm's statistics and observation count are updated; \(\gamma=0\) corresponds to vanilla decoding.

\subsection{TurboSpec}
TurboSpec selects the draft length maximizing a truncated-geometric throughput estimate:
\[
G(k)=\frac{\mathrm{accept\_len}(k)}{1+k c_r},
\qquad
\mathrm{accept\_len}(k)=\frac{1-\alpha^{k+1}}{1-\alpha},
\qquad
k^*=\argmax_k G(k).
\]
The acceptance parameter \(\alpha\) is estimated via a sliding-window right-censored geometric maximum-likelihood estimate (accumulating accepted-depth totals and termination counts over the configured window, tuned over \(\{50,100,200,400\}\) steps, selecting 200 steps on the main 8B trace), and the denominator uses the shared profiled cost \(1+kc_r\). When \(\smash{k^*=0}\) is selected, speculation is disabled and re-evaluated after a reset interval of 10 steps.

\subsection{OTF}
With \(\gamma\) denoting the candidate draft length, OTF \citep{liu2025drop} maximizes the closed-form truncated-geometric objective with the shared profiled cost \(1+\gamma c_r\):
\[
\gamma^*
=
\argmax_\gamma
\frac{1-\beta_{\mathrm{OTF}}^{\gamma+1}}
     {(1-\beta_{\mathrm{OTF}})\,(1+\gamma c_r)}.
\]
The acceptance parameter \(\smash{\beta_{\mathrm{OTF}}}\) follows the paper's right-censored geometric MLE over the latest \(h\) verification steps (tuned over \(h\in\{5,6,7\}\), selecting \(h=5\)), capped at \(\smash{\mathrm{Acc}_{\max}=0.98}\) to avoid degeneracy.

\subsection{Nightjar}
We follow Nightjar's draft-length bandit structure \citep{li2026nightjardynamicadaptivespeculative}. It maintains a separate bandit state per batch size and organizes decisions into blocks of length \(\smash{H_B=2^{j_B-1}}\), divided into bins of duration \(\smash{\sqrt{H_B}}\). At the start of bin \(\smash{b_B}\), it explores with probability \(\smash{1/b_B}\) by sampling a draft length uniformly; otherwise, it selects the length maximizing the arm's empirical mean realized batch score (equivalently minimizing empirical per-token normalized cost \((1+\gamma c_r)/(1+\bar Y_t)\)) under the shared profiled cost model, without an extra switching penalty. The chosen length is held fixed throughout each bin, and after each step Nightjar updates the selected arm's statistics and advances the counters for the current batch size.

\section{Full Setup for Throughput-Curve Oracle Evaluation}
\label{app:verifier-throughput-curve-evaluation}

The verifier-defined oracle in \cref{fig:verifier-throughput-curve-evidence,tab:true-l-bscale-full} is obtained from full-depth diagnostic runs with \(K=7\). Before each verification step, CurveK records its estimated curve and recommended length \(\smash{\widehat k_t}\) using feedback from preceding steps. The diagnostic execution then drafts and verifies all \(K\) tokens, independently of that recommendation, exposing the accepted prefix depth \(\smash{z_{t,i}^{(K)}=\min(Z_{t,i},K)}\) for each observed request. This observation determines the accepted prefix for every candidate \(k\le K\), including when all \(K\) tokens are accepted.

For the \(\smash{B_t}\) requests observed at step \(t\), we compute the empirical position-wise acceptance and oracle curve as
\[
\begin{aligned}
p_{t,j}^{\mathrm{oracle}}&=\frac{1}{B_t}\sum_{i=1}^{B_t}\mathbf{1}\{z_{t,i}^{(K)}\ge j\},\\
L_t^{\mathrm{oracle}}(k)&=\sum_{j=1}^{k}p_{t,j}^{\mathrm{oracle}}
=\frac{1}{B_t}\sum_{i=1}^{B_t}\min(k,z_{t,i}^{(K)}),\\
R_t^{\mathrm{oracle}}(k)&=\frac{1+L_t^{\mathrm{oracle}}(k)}{1+kc_r},
\qquad k=0,\ldots,K.
\end{aligned}
\]
We evaluate the previously recorded recommendation on this newly observed curve, retaining steps with both an estimated curve and a full-depth observation. The retained throughput is \(R_t^{\mathrm{oracle}}(\widehat k_t)\allowbreak/\allowbreak\max_k R_t^{\mathrm{oracle}}(k)\), averaged over steps within each setting. This measures decision quality on the full-depth diagnostic trajectory under the profiled cost model, with \(\smash{c_r=0.08}\). Because this diagnostic updates CurveK from full-depth verification feedback, \cref{app:censored-oracle-replay} separately runs a paired replay restricting updates strictly to CurveK's own chosen draft length. The oracle curves compare candidate lengths on a shared full-depth verification trace, whereas the end-to-end serving experiments in \cref{tab:dynamic-main,tab:mixed-workload} execute CurveK's chosen length and update solely from its revealed feedback.

\subsection{Full-Depth Verifier Comparison}

\begin{center}
\begin{minipage}{\linewidth}
\centering
\captionsetup{type=table}
\begin{minipage}{\linewidth}
\caption{\textbf{Per-setting throughput-curve oracle evaluations used by \cref{fig:verifier-throughput-curve-evidence}.} LLaMA-3.1-8B + EAGLE-3 on A100 (\(T=0\), \(K=7\), \(c_r=0.08\), \(\beta=0.5\)). Each bar in \cref{fig:verifier-throughput-curve-evidence} corresponds to one workload--batch pair in this table; mean throughput loss is one minus the retained oracle-best throughput. Sequence agreement is the per-step correlation between CurveK's estimated \(L(k)\) and the oracle \(L(k)\).}
\label{tab:true-l-bscale-full}
\resizebox{\linewidth}{!}{
\begin{tabular}{lcc*{3}{C{8em}}}
\toprule
Workload & \(B\) & Records & Sequence agreement & Within 3\% best throughput & Retained oracle-best throughput\\
\midrule
GSM8K & 16 & 4220 & 0.955 & 60.6\% & 96.7\%\\
GSM8K & 32 & 2385 & 0.961 & 66.7\% & 96.8\%\\
GSM8K & 64 & 1189 & 0.967 & 81.4\% & 97.9\%\\
GSM8K & 80 & 999 & 0.966 & 84.3\% & 98.1\%\\
HumanEval & 16 & 1311 & 0.960 & 61.1\% & 96.5\%\\
HumanEval & 32 & 852 & 0.960 & 62.3\% & 95.6\%\\
HumanEval & 64 & 603 & 0.956 & 61.5\% & 95.5\%\\
HumanEval & 80 & 531 & 0.957 & 62.7\% & 94.7\%\\
SpecBench-Mix & 16 & 4316 & 0.952 & 59.9\% & 96.4\%\\
SpecBench-Mix & 32 & 2371 & 0.962 & 67.9\% & 96.7\%\\
SpecBench-Mix & 64 & 1314 & 0.966 & 72.8\% & 97.1\%\\
SpecBench-Mix & 80 & 1163 & 0.960 & 73.3\% & 96.8\%\\
\bottomrule
\end{tabular}}
\end{minipage}
\end{minipage}
\end{center}

\begin{center}
\begin{minipage}{\linewidth}
\centering
\captionsetup{type=figure}
\centering
  \includegraphics[width=\linewidth]{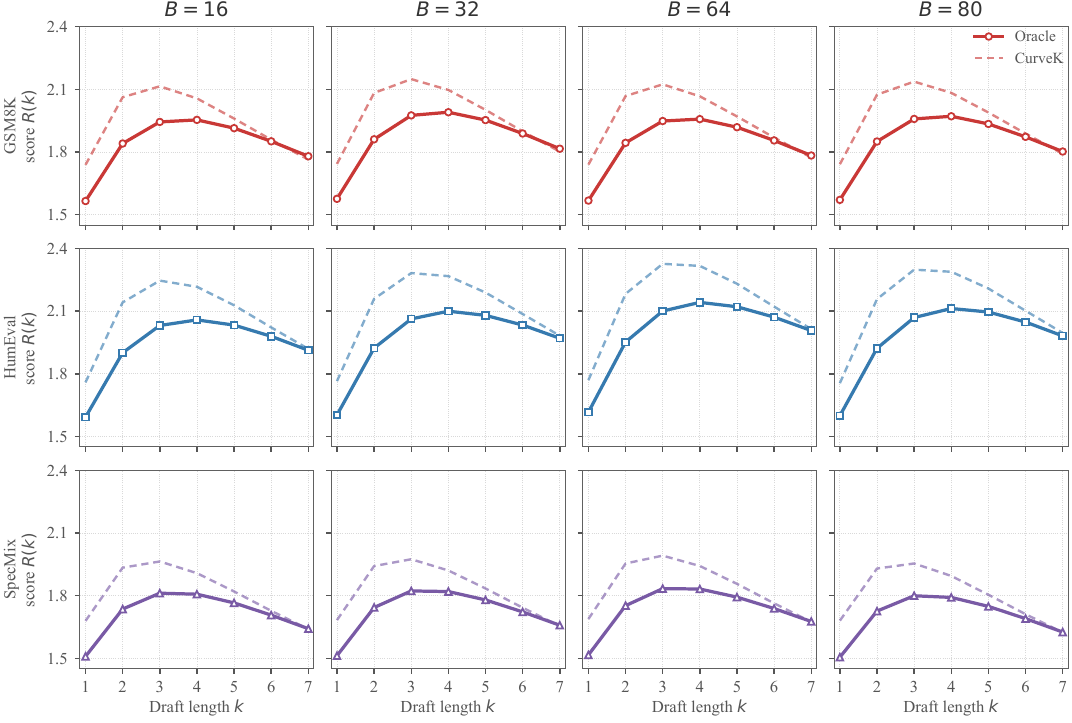}
  \caption{\textbf{Per-setting throughput-curve oracle evaluations} for all twelve workload--batch pairs in \cref{tab:true-l-bscale-full}. Solid lines are oracle throughput curves and dashed lines are CurveK's online estimates.}
  \label{fig:verifier-curve-grid}
\end{minipage}
\end{center}

\begin{center}
\begin{minipage}{\linewidth}
\centering
\captionsetup{type=figure}
\centering
  \includegraphics[width=\linewidth]{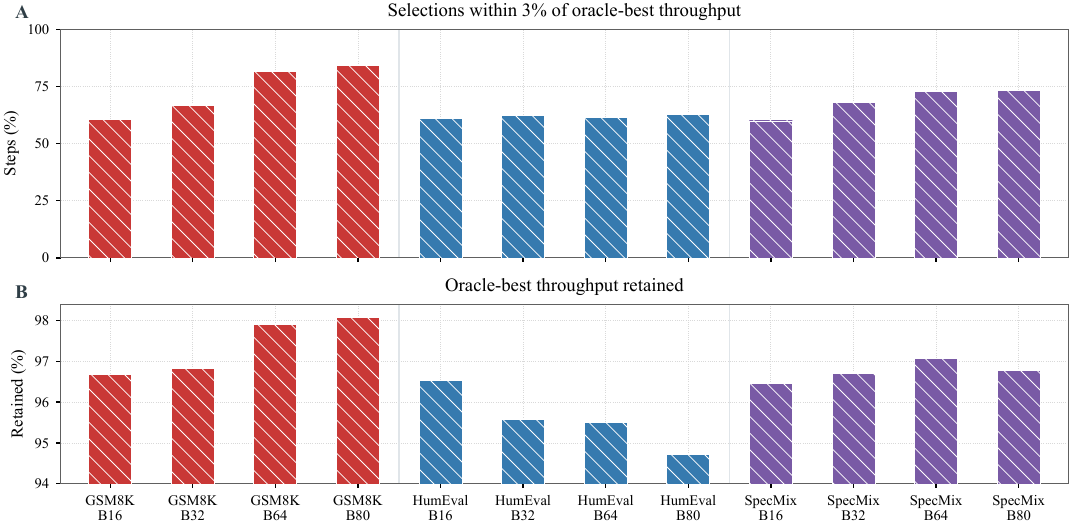}
  \caption{\textbf{Per-setting selection metrics} for the same twelve oracle-evaluation settings in \cref{tab:true-l-bscale-full}. A shows the fraction of steps within \(3\%\) of the oracle-best throughput; B shows the retained oracle-best throughput.}
  \label{fig:verifier-metric-grid}
\end{minipage}
\end{center}

\FloatBarrier
\subsection{Draft-Length Selection with Separated Oracle Peaks}
\label{app:oracle-peak-margin}

To assess how much draft-length selection matters on these traces, we first compare the best and worst throughputs among positive draft lengths \(k=1,\ldots,7\). Their median relative gap is \(20.51\%\). We then examine the gap between the best and second-best candidates to assess selection when deviations from the optimum are more costly. For each full-depth verifier record, let \(\smash{R_{t,(1)}^{\mathrm{oracle}}}\) and \(\smash{R_{t,(2)}^{\mathrm{oracle}}}\) be the largest and second-largest candidate throughput values. We group steps by the relative gap
\[
g_t=\frac{R_{t,(1)}^{\mathrm{oracle}}-R_{t,(2)}^{\mathrm{oracle}}}{R_{t,(1)}^{\mathrm{oracle}}}.
\]
\Cref{tab:oracle-peak-margin} reports all steps and the subsets with \(\smash{g_t\ge1\%}\) and \(\smash{g_t\ge2\%}\). Each retained-throughput value is the mean ratio of the selected-length score to the oracle-best score within that subset.

The scalar rule uses the observed first-position acceptance rate to construct a geometric acceptance curve and select its throughput-maximizing length. Specifically, it sets \(\smash{p_{t,j}^{\mathrm{scalar}}=(p_{t,1}^{\mathrm{oracle}})^j}\) and uses the same cost model and candidate range as CurveK. This reference tests what a single acceptance rate captures about the full curve.

\begin{center}
\begin{minipage}{\linewidth}
\centering
\captionsetup{type=table}
\caption{\textbf{Retained oracle throughput on steps with separated peaks.} LLaMA-3.1-8B + EAGLE-3 on A100 (\(T=0\), \(K=7\), \(c_r=0.08\)) across the twelve full-depth diagnostic traces. Gap compares the best and second-best candidate lengths; step share is relative to all evaluated steps, and retention is averaged within each subset. \textbf{Bold} (blue) marks the higher retention.}
\label{tab:oracle-peak-margin}
\small
\setlength{\tabcolsep}{5pt}
\begin{tabular}{l*{3}{c}}
\toprule
Step subset & Step share & CurveK retention & Scalar-rule retention\\
\midrule
All steps & 100\% & \cellcolor{DynBest}\textbf{96.68\%} & 96.25\%\\
Gap \(\ge1\%\) & 51.62\% & \cellcolor{DynBest}\textbf{95.62\%} & 94.80\%\\
Gap \(\ge2\%\) & 23.56\% & \cellcolor{DynBest}\textbf{93.74\%} & 92.50\%\\
\bottomrule
\end{tabular}
\end{minipage}
\end{center}

CurveK's advantage over the scalar rule is larger in the subsets with more separated peaks. These results complement the aggregate retained-throughput results by evaluating decisions when the top candidate lengths are less interchangeable.

\FloatBarrier
\subsection{Tracking Changes in the Preferred Length}
\label{app:oracle-tracking}

We further examine steps where the oracle-best draft length changes from the preceding step in the same full-depth diagnostic trace. CurveK retains \(96.21\%\) of oracle throughput on these steps, compared with \(97.68\%\) when the best length remains unchanged. The lower retention around changes is consistent with a delay in tracking new acceptance patterns, although this comparison does not isolate tracking lag from other sources of estimation error.

\paragraph{Fixed-offset diagnostic.}
We also test whether simply recommending a longer draft improves selection, by adding one or two tokens to each recorded recommendation and evaluating it on the oracle curve. Retained oracle throughput rises from \(96.68\%\) to \(97.55\%\) with a one-token shift, but falls to \(95.84\%\) with a two-token shift. Thus, a small offset helps on these traces, while a larger shift worsens selection.

\FloatBarrier
\subsection{Sub-batch Sensitivity of the Throughput-Curve Estimate}
\label{app:subbatch-sensitivity}

To isolate the finite-sample term \(\varepsilon_t\) in \cref{prop:estimator-error-decomposition}, we test sensitivity to the number of request states by sampling \(b\) requests from each recorded \(B=64\) step and recomputing the throughput curve. The reference uses all request states from that step, with the cost model and stored depth estimates unchanged. \Cref{tab:bootstrap-full} reports curve discrepancies, draft-length changes, score loss, and the reference-curve margin over 200 repeated subsamples. When several lengths have similar throughput, the selected length may change with little loss.

\begin{table}[!htbp]
\centering
\caption{\textbf{Sub-batch sensitivity of the throughput-curve estimate.} LLaMA-3.1-8B + EAGLE-3 on A100 (\(B=64\), \(T=0\), \(K=7\), \(c_r=0.08\)), averaged over 200 subsamples of \(b\) request states per step. Curve gaps, score loss, and Margin use the full-batch estimated curve as the reference.}
\label{tab:bootstrap-full}
\footnotesize
\renewcommand{\arraystretch}{0.95}
\resizebox{\linewidth}{!}{
\begin{tabular}{lcc*{5}{C{5.5em}}}
\toprule
Workload & \(b\) & Steps & Max \(L\) gap & Max \(R\) gap & \(k\) change & Score loss & Margin\\
\midrule
GSM8K & 4 & 1278 & 0.4058 & 0.3160 & 45.17\% & 0.03921 & 0.0585\\
GSM8K & 8 & 1259 & 0.2746 & 0.2140 & 31.18\% & 0.01901 & 0.0586\\
GSM8K & 16 & 1210 & 0.1817 & 0.1417 & 17.50\% & 0.00852 & 0.0590\\
GSM8K & 32 & 1142 & 0.1048 & 0.0818 & 6.99\% & 0.00227 & 0.0591\\
GSM8K & 48 & 1121 & 0.0599 & 0.0467 & 2.61\% & 0.00048 & 0.0590\\
HumanEval & 4 & 577 & 0.3967 & 0.3072 & 39.68\% & 0.03444 & 0.0591\\
HumanEval & 8 & 508 & 0.2582 & 0.2002 & 24.47\% & 0.01644 & 0.0598\\
HumanEval & 16 & 381 & 0.1810 & 0.1404 & 11.35\% & 0.00632 & 0.0605\\
HumanEval & 32 & 309 & 0.1052 & 0.0816 & 3.44\% & 0.00105 & 0.0620\\
HumanEval & 48 & 276 & 0.0617 & 0.0479 & 1.17\% & 0.00019 & 0.0621\\
SpecBench-Mix & 4 & 1396 & 0.4069 & 0.3184 & 48.37\% & 0.03802 & 0.0416\\
SpecBench-Mix & 8 & 1290 & 0.2742 & 0.2150 & 37.29\% & 0.01700 & 0.0408\\
SpecBench-Mix & 16 & 1180 & 0.1830 & 0.1436 & 26.30\% & 0.00818 & 0.0400\\
SpecBench-Mix & 32 & 1127 & 0.1051 & 0.0825 & 15.51\% & 0.00314 & 0.0398\\
SpecBench-Mix & 48 & 1084 & 0.0608 & 0.0477 & 8.84\% & 0.00102 & 0.0397\\
\bottomrule
\end{tabular}}
\end{table}

Across all three workloads, using more request states reduces both the curve discrepancy and the selection-score loss relative to the full-batch estimate.

\subsection{Selected-Draft-Length Alignment}
\label{app:selected-depth-alignment}

We compare CurveK's selected lengths during standard end-to-end serving with the hindsight-best fixed draft lengths from the complete static-\(k\) grid under the same workload, batch size, and decoding temperature. \Cref{tab:selected-depth-standard} summarizes this comparison; the per-step verifier-oracle comparison is reported in \cref{tab:true-l-bscale-full}.

\begin{table}[!htbp]
\centering
\caption{\textbf{Selected-depth alignment on standard end-to-end throughput evaluations.} LLaMA-3.1-8B + EAGLE-3 on A100 (\(K=7\), \(c_r=0.08\)). The final column counts settings where CurveK selects \(k\le2\) for most steps while the hindsight-best static depth is \(k\ge5\) in the same setting.}
\label{tab:selected-depth-standard}
\scriptsize
\setlength{\tabcolsep}{4.0pt}
\renewcommand{\arraystretch}{0.98}
\begin{tabular}{lc*{4}{C{7em}}}
\toprule
Setting group & Settings & Median low-\(k\) rate & Best static \(k\le3\) & Best static \(k\ge5\) & High-depth cases\\
\midrule
LMSYS-Chat-1M & 6 & 55.2\% & 4 & 1 & 1\\
Mixed-arrival trace & 2 & 14.7\% & 2 & 0 & 0\\
\bottomrule
\end{tabular}
\end{table}

\Cref{tab:selected-depth-standard} shows that four of the six dialogue settings and both mixed-arrival settings favor fixed lengths of \(k\le3\). In the dialogue setting at \(B=8\), the hindsight-best fixed length across the full run is \(k=5\), whereas CurveK selects \(k\le2\) on \(58.5\%\) of recorded steps. As confirmed by the step-cost validation in \cref{tab:measured-step-cost}, this difference does not arise from cost-model error: applied to the same \(B=8\) LMSYS acceptance curve, the profiled cost selects \(k=3\) and the measured cost selects \(k=4\) (neither selects \(k\le 2\), and on the 96-prompt timing subset throughput peaks at \(k=3\) with \(k=4\) within \(0.6\%\)). Rather, it reflects per-step dynamic adaptation on the acceptance side: CurveK chooses short drafts on steps where the current requests' depth estimates indicate that additional draft tokens would not repay their cost, so the \(k\le 2\) share counts step-level adaptation rather than a throughput loss.

\subsection{Paired Censored-Feedback Oracle Replay}
\label{app:censored-oracle-replay}

In the twelve-setting diagnostic above (\cref{tab:true-l-bscale-full}), CurveK updates its state from the full-depth verification feedback \(z_{t,i}^{(K)}\) revealed when \(K=7\) is executed. To verify how restricting updates strictly to CurveK's own chosen draft length affects oracle decision quality, we run a paired replay on full-depth traces with a second CurveK controller that selects \(a_t\in\{0,\ldots,K\}\) and updates exclusively from the censored feedback \(\smash{y_{t,i}=\min(a_t,z_{t,i}^{(K)})}\): for \(a_t>0\),
\[
\widetilde y_{t,i}=
\begin{cases}
a_t+1, & a_t<K\ \text{and}\ y_{t,i}=a_t,\\
y_{t,i}, & \text{otherwise},
\end{cases}
\qquad
\mu_i\gets (1-\beta)\mu_i+\beta\widetilde y_{t,i}
\]
(initializing \(\mu_i\gets\widetilde y_{t,i}\) on a request's first verified observation). No update is made when \(a_t=0\), and after \(P=10\) consecutive zero recommendations the controller drafts \(k_{\mathrm{probe}}=1\) token to refresh feedback (\cref{app:algorithm}). Both controllers are scored on the same full-depth oracle curve \(R_t^{\mathrm{oracle}}(k)\) under the profiled cost model (\(c_r=0.08\)).

\begin{table}[!htbp]
\centering
\caption{\textbf{Retained oracle-best score in the paired full- versus censored-feedback replay.} LLaMA-3.1-8B + EAGLE-3 on A100 under greedy decoding (\(T=0\)), \(K=7\), \(\beta=0.5\), and \(c_r=0.08\). Both controllers are evaluated on the same full-depth verifier traces under the profiled cost model: \emph{Full feedback} updates from \(z_{t,i}^{(K)}\), whereas \emph{Censored feedback} chooses its own draft length \(a_t\) and updates strictly from \(\min(a_t, z_{t,i}^{(K)})\) with the one-step continuation rule.}
\label{tab:censored-oracle}
\small
\setlength{\tabcolsep}{7pt}
\renewcommand{\arraystretch}{1.12}
\begin{tabular}{@{}lcccc@{}}
\toprule
Workload & \(B\) & Full feedback & Censored feedback & Gap\\
\midrule
GSM8K & 16 & 96.5\% & 96.0\% & \(-0.5\)\,pp\\
GSM8K & 64 & 97.1\% & 96.7\% & \(-0.4\)\,pp\\
HumanEval & 16 & 95.8\% & 95.1\% & \(-0.7\)\,pp\\
HumanEval & 64 & 94.2\% & 93.9\% & \(-0.3\)\,pp\\
SpecBench-Mix & 16 & 96.3\% & 95.7\% & \(-0.6\)\,pp\\
SpecBench-Mix & 64 & 97.4\% & 96.5\% & \(-0.9\)\,pp\\
\midrule
\textbf{Mean} & -- & \textbf{96.2\%} & \textbf{95.6\%} & \textbf{\(-0.6\)\,pp}\\
\bottomrule
\end{tabular}
\end{table}

\Cref{tab:censored-oracle} reports the paired comparison across GSM8K, HumanEval, and SpecBench-Mix at \(B\in\{16,64\}\). Updating strictly from its own censored feedback, CurveK retains \(93.9\%\)--\(96.7\%\) of the oracle-best score (\(95.6\%\) mean), within \(0.3\)--\(0.9\) percentage points (\(-0.6\)\,pp mean) of the full-feedback controller. Under the one-step continuation rule, a fully accepted short draft pulls \(\mu_i\) toward \(a_t+1\), enabling the controller to recover toward longer drafts without access to full-depth verification.

\end{document}